\documentclass[a4paper,fleqn]{cas-sc}

\usepackage[numbers,sort&compress]{natbib}

\usepackage[expansion=false]{microtype}
\usepackage{graphicx}
\usepackage{tikz}
\usetikzlibrary{arrows.meta}
\usepackage{placeins}
\usepackage{comment}
\usepackage{booktabs}
\usepackage{adjustbox}
\newcommand{\PTHead}{\bfseries\boldmath}
\newcommand{\PTableStyle}{\normalsize\setlength{\tabcolsep}{2pt}\renewcommand{\arraystretch}{1.02}\setlength{\aboverulesep}{2pt}\setlength{\belowrulesep}{2pt}}
\newcommand{\PTableRule}{\specialrule{1pt}{2pt}{2pt}}
\usepackage{longtable}
\usepackage{pdflscape}
\usepackage{multirow}
\usepackage{makecell}
\usepackage{array}
\usepackage{amsmath,amssymb,amsfonts,amsthm,mathtools}
\usepackage{bm}
\usepackage{xcolor}
\usepackage{url}
\usepackage{hyperref}
\usepackage{algorithm}
\usepackage{algorithmic}
\usepackage{paralist}
\usepackage[capitalize,noabbrev]{cleveref}

\hypersetup{hypertexnames=false}
\allowdisplaybreaks
\newcommand{\R}{\mathbb{R}}
\newcommand{\N}{\mathbb{N}}
\newcommand{\E}{\mathbb{E}}

\newcommand{\Tcal}{\mathcal{T}}
\newcommand{\Dcal}{\mathcal{D}}
\newcommand{\Mcal}{\mathcal{M}}
\newcommand{\Rcal}{\mathcal{R}}
\newcommand{\Acal}{\mathcal{A}}

\newcommand{\Lcal}{\mathcal{L}}

\newcommand{\Jcal}{\mathcal{J}}
\newcommand{\Ncal}{\mathcal{N}}

\newcommand{\sg}{\operatorname{SG}}
\newcommand{\sgx}{\operatorname{SG}_{x}}

\newcommand{\supp}{\operatorname{supp}}
\newcommand{\norm}[1]{\left\lVert #1\right\rVert}
\newcommand{\abs}[1]{\left\lvert #1\right\rvert}
\newcommand{\inner}[2]{\left\langle #1,#2\right\rangle}

\theoremstyle{plain}
\newtheorem{theorem}{Theorem}[section]
\newtheorem{proposition}[theorem]{Proposition}

\theoremstyle{definition}

\theoremstyle{remark}

\begin{document}
\let\WriteBookmarks\relax
\def\floatpagepagefraction{1}
\def\textpagefraction{.001}

\shorttitle{P$^3$INNs: One model across dimensions and parameters}
\shortauthors{Z. Liang et~al.}
\title[mode=title]{Parameterized Physics-Informed Learning with a Unified Set-Based Representation Across Physical Parameters and Dimensions}
\author[1]{Zhangyong Liang}
\credit{Conceptualization, Methodology, Software, Validation, Formal analysis, Investigation, Visualization, Writing -- original draft}
\affiliation[1]{organization={National Center for Applied Mathematics, Tianjin University},
                city={Tianjin},
                postcode={300072},
                country={PR China}}

\author[2]{Huanhuan Gao}
\cormark[1]
\ead{gao_huanhuan@jlu.edu.cn}
\credit{Conceptualization, Methodology, Supervision, Project administration, Funding acquisition, Writing -- review \& editing}

\affiliation[2]{organization={School of Mechanical and Aerospace Engineering, Jilin University},
                city={Changchun},
                postcode={130025},
                country={PR China}}

\cortext[1]{Corresponding author.}
\begin{abstract}
The design of physical systems can require repeated solutions of partial differential equations (PDEs) across physical parameters and system sizes. Changes in system size can alter the number of state variables and the dimension of the solution domain. However, existing parameterized methods typically assume a fixed state dimension, limiting generalization when both the dimension and parameter values are unseen. To address this issue, we propose \textbf{P}oly-dimensional \textbf{P}arameterized \textbf{P}hysics-\textbf{I}nformed \textbf{N}eural \textbf{N}etworks (\textbf{P$^3$INNs}), which learn a shared solution map across physical parameters and dimensions. We represent states of varying dimensions as sets of local groups of variables that reflect interactions in the governing equations. A shared encoder maps these groups into a common feature space, and pooling yields a fixed-length representation. Since normalized pooling can obscure the state dimension, we encode the dimension and physical parameters separately and combine their representations with the pooled state features in a shared decoder. During training, we sample dimension--parameter pairs from a prescribed task distribution. P$^3$INNs retain the full state for prediction while evaluating derivatives over randomly sampled operator terms. To avoid the bias introduced by squaring a stochastic residual estimate, we multiply two conditionally independent residual estimates and establish conditions for an unbiased gradient. We analyze how training task coverage in the shared representation space affects generalization. Benchmark experiments show that P$^3$INNs generalize to unseen physical parameters and dimensions simultaneously without retraining. When both lie outside their training ranges, P$^3$INNs achieve lower mean relative errors than baselines provided with the same physical information.
\end{abstract}

\ExplSyntaxOn
\bool_gset_true:N \g_stm_nologo_bool
\cs_set:Npn \__first_footerline: { \small\sffamily \__short_authors: }
\seq_if_empty:NT \g_stm_orcid_seq
  { \cs_set_eq:NN \printorcid \prg_do_nothing: }
\ExplSyntaxOff
\renewcommand{\lastpage}{\PreviousTotalPages}
\maketitle

\section{Introduction}
\label{sec:introduction}

Many problems in computational mechanics require repeated solutions of partial differential equations (PDEs) for systems of different sizes and physical properties~\citep{samaniego2020energy,haghighat2021solid}. Varying a physical parameter can change the coefficients of a PDE while leaving its state space unchanged. Increasing the system size can change the state space itself: adding a variable extends the input to the solution map and may introduce new terms in the differential operator. Can a single network trained on systems of different sizes and physical properties predict solutions when both the state dimension and the physical parameters lie outside their training ranges?

\begin{figure}[pos=!htbp,abovecap=2pt]
\centering
\includegraphics[trim=0.6bp 3.2bp 0.6bp 2.9bp,clip,width=\linewidth]{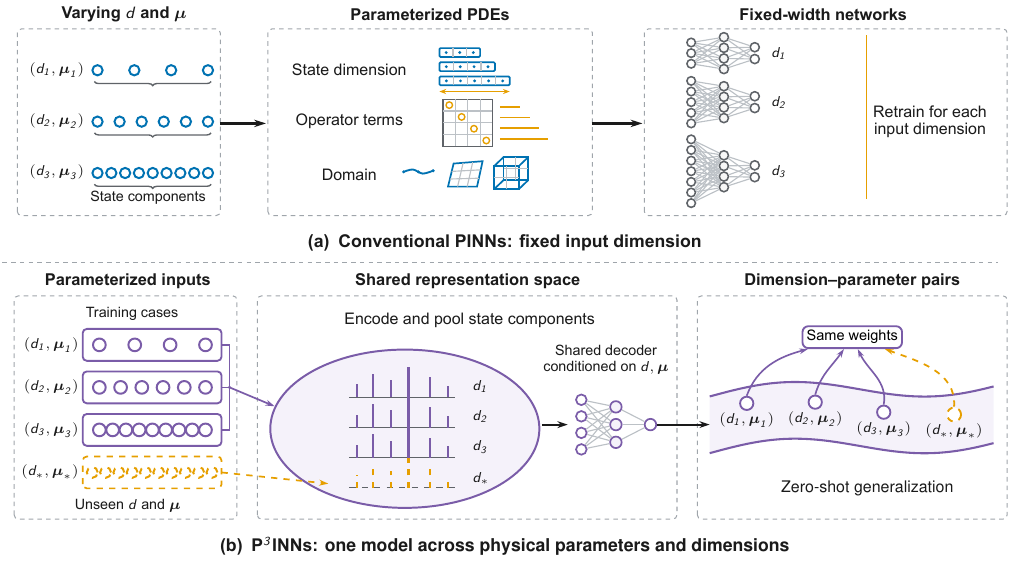}
\caption{(a) Conventional PINNs require separate networks for different values of $d$. (b) P$^3$INNs share one network across $d$ and physical parameters $\bm\mu$. Orange dashes mark a test case $(d_*,\bm\mu_*)$ in which both lie outside their training ranges.}
\label{fig:p3inn-schematic}
\end{figure}

Solving a PDE in high dimensions and generalizing to a new dimension pose distinct problems. For certain classes of PDEs, neural and Monte Carlo methods~\citep{beck2019machine,weinan2021algorithms} can avoid exponential growth in computational cost with dimension~\citep{grohs2023proof}. Randomized differentiation methods such as SDGD and STDE reduce the cost of evaluating differential operators at a given dimension~\citep{hu2024tackling,shi2024stochastic}. The input layer of a conventional physics-informed neural network (PINN)~\citep{raissi2019physics,karniadakis2021physics}, however, still expects a fixed number of state variables. A larger system supplies more inputs than this layer can accept (Fig.~\ref{fig:p3inn-schematic}a).

At a fixed dimension, reduced-order models and variational neural networks offer alternatives to repeated numerical solves~\citep{hesthaven2016certified,kharazmi2021hpvpinns}. Physics-informed neural operators such as PINO~\citep{Li_2024} and PI-DeepONet~\citep{wang2021pideeponet} learn solution maps over families of input functions. In standard PI-DeepONet, the input determines the coefficients of a shared linear basis, which may need many terms to resolve moving discontinuities~\citep{LMHM2022}. Parameterized PINNs (P$^2$INNs)~\citep{cho2024parameterized} combine learned representations of the state and physical parameters nonlinearly. The parameter encoder accommodates new parameter values, but the state encoder still expects inputs of the training dimension.

Recent supervised models learn physical fields across spatial dimensions~\citep{phan2025coordinatedimensionagnosticmachinelearning,kim2025axial}. Here the dimension of interest is the number of variables needed to describe a system. This number can grow even when the physical space in which the system evolves stays the same. Our aim is to learn from the governing equations across both system sizes and parameter values and to predict solutions for new values of both with the trained weights fixed.

Varying one factor at a time can obscure how they interact. For example, a solver may remain accurate as the dimension increases at a familiar parameter value, yet accumulate larger errors over the same dimensions at an unseen value. A parameter test confined to the training dimensions would also miss this trend. To distinguish these effects, we compare how the error varies with dimension for parameter values inside and outside the training range.

A natural way to accommodate varying dimensions is to represent states as sets. Architectures such as Deep Sets~\citep{zaheer2017deep} and Set Transformers~\citep{lee2019set} can process sets of different sizes, but the choice of set elements and pooling rule matters for PDEs. Treating individual values as interchangeable discards information about which variables interact. Averaging their features can also give identical representations to systems of different sizes. A shared solver must retain both the local interactions and the dimension on which the solution depends.

To address these challenges, we propose \textbf{P}oly-dimensional \textbf{P}arameterized \textbf{P}hysics-\textbf{I}nformed \textbf{N}eural \textbf{N}etworks (\textbf{P$^3$INNs}). For a given PDE family, we approximate the solution with one network across state dimensions $d$ and physical parameters $\bm\mu$:
\begin{equation}
\label{eq:intro_goal}
 \hat u_\Theta(x^{(d)},t;d,\bm\mu)\approx u_{d,\bm\mu}(x^{(d)},t),
 \qquad x^{(d)}\in\Omega_d\subset\R^d,
\end{equation}
where $t$ denotes time and the same network weights are used for every task. As Fig.~\ref{fig:p3inn-schematic}b illustrates, the number of groups presented to the encoder varies with the state dimension. For equations with local interactions, we group interacting variables in their prescribed order. A shared encoder processes the groups individually before pooling, so the decoder receives a state representation of fixed length. Separate encoders supply the dimension and physical parameters to the decoder, which can distinguish tasks even when their pooled state features coincide.

Training involves sampling at two levels. We sample dimension--parameter pairs to train the shared network on different PDE instances. For a given instance, we retain the full state for prediction but sample terms of the differential operator to limit the cost of differentiation. When groups overlap, automatic differentiation (AD)~\citep{baydin2018automatic} must account for every occurrence of a sampled variable. At inference, the network processes the groups of the new state together with the target dimension and parameter values. Zero-shot prediction requires only a forward evaluation, even when both inputs describing the task lie outside their training ranges.

Our main contributions are as follows:
\begin{itemize}
\item We introduce a unified set-based representation for parameterized PDEs in varying state dimensions. Encoding ordered groups before aggregation preserves the local ordering needed to represent interactions. Explicit dimension and parameter encodings separate the dependence on system size and physical properties from the pooled state features.

\item We combine sampling across PDE instances with random differentiation within a given instance. We establish when differentiation through overlapping groups recovers the exact partial derivatives of the full prediction and when two independent residual estimates yield an unbiased gradient of the residual loss.

\item We show how normalized pooling can obscure system size and analyze prediction errors across dimensions in a common representation space. Under the stated regularity assumptions, we bound the error at an unseen dimension--parameter pair in terms of training error and the coverage of this space by the training tasks.

\item We evaluate zero-shot generalization with physical parameters, state dimensions or both outside their training ranges. Comparisons with variable-input baselines under matched physical inputs and ablations of the encoders and readout assess which features support simultaneous extrapolation. The periodic pair problem illustrates how an unseen parameter value can change the dependence of error on dimension.
\end{itemize}

Sections~\ref{sec:related_work} and~\ref{sec:methods} review related approaches and introduce P$^3$INNs. Section~\ref{sec:analysis} analyzes the method, Section~\ref{sec:experiments} examines zero-shot generalization across dimensions and parameters, and Section~\ref{sec:conclusion} summarizes the findings.

\section{Related work}
\label{sec:related_work}

\textbf{Physics-informed neural solvers.} PINNs enforce PDEs and initial or boundary conditions through residual losses~\citep{raissi2019physics,karniadakis2021physics}. Alternatives include variational formulations~\citep{kharazmi2021hpvpinns}, energy-based models for solid mechanics~\citep{samaniego2020energy,haghighat2021solid} and trial functions that satisfy boundary conditions exactly~\citep{lagaris1998artificial,sukumar2022exact}. These formulations differ in how they impose physical constraints~\citep{cuomo2022scientific}. Studies of gradient stiffness~\citep{krishnapriyan2021characterizing,wang2021understanding}, spectral bias~\citep{wang2021eigenvector} and loss dynamics~\citep{wang2022ntk,wang2022respecting} motivate adaptive sampling and activation functions~\citep{wu2023comprehensive,jagtap2020adaptive}. Relating residuals to solution errors~\citep{shin2020convergence,mishra2023estimates} requires stability estimates~\citep{deryck2022error,doumeche2024convergence}, while stochastic optimization theory addresses gradient noise~\citep{ghadimi2013stochastic}. Section~\ref{sec:analysis} examines how operator sampling and task coverage affect these estimates.

\textbf{High-dimensional PDEs.} Deep Galerkin~\citep{sirignano2018dgm} and Deep Ritz~\citep{eyu2018deepritz} methods minimize residuals and energy, respectively. DeepBSDE~\citep{han2018deepbsde} and deep Kolmogorov solvers~\citep{beck2021kolmogorov} rely on probabilistic representations, also studied for fully nonlinear PDEs~\citep{beck2019machine,weinan2021algorithms}. For some semilinear parabolic equations, approximation costs avoid exponential growth in dimension~\citep{hutzenthaler2020overcoming,grohs2023proof}. Evaluating derivatives remains costly: a full Hessian from automatic differentiation (AD)~\citep{baydin2018automatic} contains $d^2$ entries, whereas the Laplacian uses only its diagonal. Stochastic dimension gradient descent (SDGD) samples contributions to the residual gradient~\citep{hu2024tackling}, Hutchinson trace estimation (HTE) combines random probes~\citep{hutchinson1989stochastic} with Hessian--vector products~\citep{hu2024hte}, and stochastic Taylor derivative estimation (STDE) estimates higher-order contractions using Taylor AD~\citep{shi2024stochastic}. These methods reduce differentiation costs at a given dimension. Reusing weights across dimensions also requires a representation that accepts inputs of varying length.

\textbf{Parametric PDEs.} Reduced basis methods approximate parameterized solutions in low-dimensional spaces~\citep{hesthaven2016certified}. DeepONet~\citep{lu2021learning} and the Fourier neural operator~\citep{li2020fourier} learn maps between functions. PI-DeepONet~\citep{wang2021pideeponet} and PINO~\citep{Li_2024} incorporate physical constraints into operator learning~\citep{kovachki2023neural}. At fixed state dimension, P$^2$INNs~\citep{cho2024parameterized} encode physical parameters through feature-wise linear modulation~\citep{perez2018film}. HyperPINN~\citep{belbuteperes2021hyperpinnlearningparameterizeddifferential} maps physical parameters to network weights, whereas Hyper-LR-PINNs~\citep{NEURIPS2023_24f8dd1b} predict diagonal factors of low-rank weight matrices. For new tasks, SVD-PINNs~\citep{gao2022svd} update singular values while keeping singular vectors fixed, and the meta-auto-decoder (MAD)~\citep{NEURIPS2022_94855277} optimizes a task-specific latent vector. Refining a mesh changes the number of points representing a field; increasing $d$ changes the number of variables per point.

\textbf{Variable input dimensions.} Deep Sets~\citep{zaheer2017deep} and Set Transformer~\citep{lee2019set} aggregate variable-size sets, with approximation guarantees under suitable conditions~\citep{wagstaff2022universal}. SetPINNs~\citep{nagda2026setpinns} group collocation points, while Anant-Net~\citep{menon2025anant} addresses high-dimensional PDEs. Spatially liberated PDE learning (SL-PDE)~\citep{phan2025coordinatedimensionagnosticmachinelearning} learns evolution laws from scalar invariants across spatial dimensions, and axial neural networks (XNNs)~\citep{kim2025axial} share weights across grid axes. P$^3$INNs instead group state variables at a given collocation point. A shared encoder pools these groups, and a fixed-width decoder combines the pooled features with embeddings of $d$ and $\bm\mu$ to predict solutions when both vary.

Table~\ref{tab:method_taxonomy} separates variable input dimensionality from transfer in $d$ and $\bm\mu$. Check marks indicate settings studied by direct prediction or target adaptation; dashes denote unreported settings.

\begin{table*}[pos=!htbp]
\centering
\caption{Variable input dimensions and transfer across physical parameters and dimensions in neural PDE solvers.}
\label{tab:method_taxonomy}
\PTableStyle
\renewcommand{\arraystretch}{1.05}
\scalebox{0.9}{%
\begin{tabular*}{\linewidth}{@{\extracolsep{\fill}}l*{4}{>{\centering\arraybackslash}m{0.144\linewidth}}@{}}
\PTableRule
\PTHead \multirow{2}*[-7.84pt]{\textbf{Method}} & \PTHead \multirow{2}*[-7.84pt]{\shortstack{\textbf{Variable input}\\\textbf{dimension}}} & \multicolumn{3}{c}{\PTHead \textbf{Transfer across tasks}} \\
\cmidrule(l){3-5}
 & & \PTHead \shortstack{Parameters\\$\bm\mu$ only} & \PTHead \shortstack{Physical\\dimension only} & \PTHead \shortstack{Both\\$d$ and $\bm\mu$} \\
\PTableRule
PINNs~\citep{raissi2019physics,karniadakis2021physics} & --- & --- & --- & --- \\
DGM / Deep Ritz~\citep{sirignano2018dgm,eyu2018deepritz} & --- & --- & --- & --- \\
DeepBSDE / Kolmogorov~\citep{han2018deepbsde,beck2021kolmogorov} & --- & --- & --- & --- \\
PI-DeepONet / FNO / PINO~\citep{wang2021pideeponet,li2020fourier,Li_2024} & --- & $\checkmark$ & --- & --- \\
HyperPINN / Hyper-LR-PINNs~\citep{belbuteperes2021hyperpinnlearningparameterizeddifferential,NEURIPS2023_24f8dd1b} & --- & $\checkmark$ & --- & --- \\
MAD~\citep{NEURIPS2022_94855277} & --- & $\checkmark$ & --- & --- \\
SVD-PINNs / P$^2$INNs~\citep{gao2022svd,cho2024parameterized} & --- & $\checkmark$ & --- & --- \\
SL-PDE~\citep{phan2025coordinatedimensionagnosticmachinelearning} & $\checkmark$ & --- & --- & --- \\
XNNs~\citep{kim2025axial} & $\checkmark$ & --- & --- & --- \\
P$^3$INNs & $\checkmark$ & $\checkmark$ & $\checkmark$ & $\checkmark$ \\
\PTableRule
\end{tabular*}}
\end{table*}

\section{P$^3$INNs: one neural PDE solver across dimensions and parameters}
\label{sec:methods}
\label{sec:background}
\subsection{Problem formulation}
\label{sec:crossdim-identifiability}

Let $\Dcal\subset\N_+$ be the admissible dimensions and $\Mcal\subset\R^p$ a compact set of physical parameters. For a task $\tau=(d,\bm\mu)\in\Tcal:=\Dcal\times\Mcal$, the target solves
\begin{equation}
 \Rcal_{d,\bm\mu}[u](x,t)=0,
 \qquad (x,t)\in\Omega_d\times(0,T],
\end{equation}
with prescribed initial or boundary data. Write $Y_d=\Omega_d\times(0,T]$ for evolution problems and $Y_d=\Omega_d$ for stationary problems. Within one PDE family, we seek a single map
\[
 \hat u_\Theta:\bigsqcup_{d\in\Dcal}(Y_d\times\Mcal)\longrightarrow\R,
 \qquad (y,\bm\mu)\longmapsto\hat u_\Theta(y;d,\bm\mu).
\]
Changing $\bm\mu$ changes the equation on a given domain. Changing $d$ also changes the length of the state and the number of terms in the differential operator. We share the weights $\Theta$ across tasks but evaluate residuals on their own domains. The population risk is
\begin{equation}
\label{eq:global_risk}
 \Jcal(\Theta)=
 \E_{\tau\sim P_\Tcal}\E_{y\sim\rho_\tau}
 \left[\frac12\abs{\Rcal_\tau[\hat u_\Theta](y)}^2\right],
\end{equation}
where $P_\Tcal$ is the task distribution and $\rho_\tau$ is the sampling distribution for a collocation point $y$ within it. We average the task gradients before updating the shared weights. A single random task also gives a stochastic estimate of Eq.~\eqref{eq:global_risk}.

Consider a chain of interacting components. Adding a component creates another local interaction, whereas changing a coupling coefficient alters the response of the existing interactions. A model trained on short chains learns how to apply a local rule at new positions and how that rule varies with the physical parameters. This example illustrates the architecture below. Appendices~G--I and tables prefixed by S refer to the supplementary material.

\subsection{Model architecture}
\label{sec:method}

\begin{figure}[pos=!htbp,abovecap=2pt]
\centering
\includegraphics[width=0.98\textwidth]{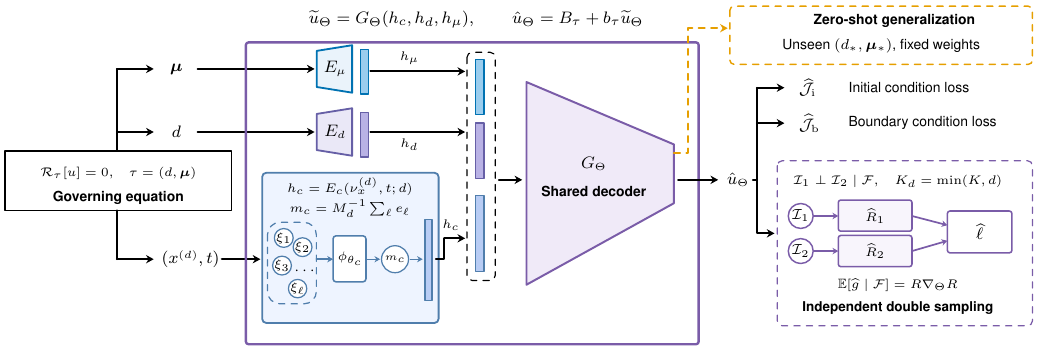}
\caption{P$^3$INN with mean pooling and independent operator samples. Training uses the constrained prediction $\hat u_\Theta$ and adds losses only for unenforced conditions. Zero-shot generalization uses the frozen weights $\Theta^*$.}
\label{fig:architecture}
\end{figure}

As in P$^2$INNs~\citep{cho2024parameterized}, we encode the state and the physical parameters separately. A fixed-width state encoder, however, cannot accept a longer chain. We instead apply the same local map to the groups of components and pool the resulting features. A third encoder supplies the system size, which averaging alone can obscure. The three branches in Fig.~\ref{fig:architecture} give
\begin{equation}
\label{eq:analysis_solution_map}
\begin{aligned}
 h_d&=E_d(s(d)),\qquad h_\mu=E_\mu(\widetilde{\bm\mu}),\\
 h_c&=E_c(\nu_x^{(d)},t;d,h_\mu),\qquad
 \widetilde u_\Theta=G_\Theta(h_c,h_d,h_\mu),
\end{aligned}
\end{equation}
where $\nu_x^{(d)}$ describes the local groups of one state, $s(d)$ encodes its dimension, and $\widetilde{\bm\mu}=\mathcal S_\mu(\bm\mu)$ scales the physical parameters. The state encoder uses $h_\mu$ only when the local response itself is parameterized. Otherwise the parameters enter through the decoder alone. All three embeddings have fixed widths, so the same weights $\Theta=(\theta_c,\theta_d,\theta_\mu,\theta_g)$ apply across dimensions.

\subsubsection{Set-based state representation}
The choice of what to pool depends on the equation. For example, $(1,2,3)$ and $(1,3,2)$ have the same empirical distribution of scalar components, yet $x_1x_2+x_2x_3$ takes the values 8 and 9, respectively. For equations with local interactions, we encode adjacent state variables together before pooling. Exchangeable components can serve as tokens.

For $x^{(d)}\in\R^d$, let $\mathcal W_\ell$ denote a local index set and $M_d$ the number of such sets. We form fixed-width tokens
\begin{equation}
\label{eq:token_normalization}
    \xi_\ell=T_{d,\ell}(x_{\mathcal W_\ell},a_\ell,c_\ell)\in\mathcal Z,
\end{equation}
where $\mathcal Z$ is the token space, $a_\ell$ contains known position or variable-type attributes, and $c_\ell$ contains known local equation parameters. Scalar tokens correspond to $\mathcal W_\ell=\{\ell\}$ and $M_d=d$. A group of $r$ consecutive variables uses $\mathcal W_\ell=\{\ell,\ldots,\ell+r-1\}$ and $M_d=d-r+1$ for $d\ge r$. The two-body implementation uses $(a_\ell,x_\ell,x_{\ell+1},c_\ell)$; triplet tokens additionally carry $x_{\ell+2}$.

The tokens of a single state define the empirical measure
\begin{equation}
\label{eq:empirical_measure}
    \nu_x^{(d)}=\frac1{M_d}\sum_{\ell=1}^{M_d}\delta_{\xi_\ell},
\end{equation}
where $\delta_{\xi_\ell}$ is a unit point mass. Reordering complete tokens leaves this measure unchanged, whereas exchanging two components before forming the groups can change it. We apply a shared map $\phi_{\theta_c}$ to the tokens. Depending on the equation, we retain the mean and variation of the features, their coefficient-weighted mean or a scaled sum for additive responses:
\begin{equation}
\label{eq:coord_embedding}
\begin{aligned}
    e_\ell&=\phi_{\theta_c}(\xi_\ell),\qquad
    m_c=\frac1{M_d}\sum_{\ell=1}^{M_d} e_\ell,\qquad
    v_c=\frac1{M_d}\sum_{\ell=1}^{M_d}(e_\ell-m_c)^{\odot 2},\\
    w_c&=\frac1{M_d}\sum_{\ell=1}^{M_d}c_\ell e_\ell,\qquad
    a_c=\frac1{\sqrt d}\sum_{\ell=1}^{M_d}e_\ell,\\
    h_c&=E_c(\nu_x^{(d)},t;d)=\rho_{\theta_c}(m_c,v_c,w_c,a_c,t),
\end{aligned}
\end{equation}
where $\odot$ denotes componentwise multiplication. The stationary form concatenates only the chosen statistics. The mean and scaled sum satisfy
\begin{equation}
 a_c=b(d)m_c,\qquad b(d)=\frac{M_d}{\sqrt d}.
\end{equation}
Repeating a multiset of tokens leaves its empirical measure and $m_c$ unchanged. The scaled sum can distinguish the two sizes when $m_c\ne0$, but vanishes for both when $m_c=0$. Encoding $d$ resolves this (Proposition~\ref{prop:cardinality_identifiability}).

\subsubsection{Dimension and parameter encoding}
To represent a wide range of integer dimensions on a bounded scale, we define
\begin{equation}
\label{eq:dimension_compactification}
    q_d=d^{-1/2}\in(0,1],
    \qquad d\to\infty\Longleftrightarrow q_d\to0.
\end{equation}
The practical feature vector supplements $q_d$ with its square and a logarithmic feature:
\begin{equation}
\label{eq:dimension_features}
    s(d)=\left[q_d,\;q_d^2,\;\frac{\log(d+1)}{\log(d_{\max}+1)}\right].
\end{equation}
We fix $d_{\max}$ before training and retain the same value at test time. The logarithmic term can exceed one when $d>d_{\max}$. For convection--diffusion, we bound the dimension features via $\bar s(d)=(d^{-1/2},d^{-1},(1+\log_{10}d)^{-1})$.

The parameter branch distinguishes equations on the same state space. For example, changing a convection speed changes the transport of a given initial profile at fixed dimension. We scale the parameters using fixed reference values and pass the resulting vector through $E_\mu$. For a parameterized chain we also modulate the local features with $h_\mu$ before aggregation. Parameter modulation captures changes in the pairwise coupling law, whereas increasing $d$ introduces additional interacting pairs.

\subsubsection{Shared decoder and physical constraints}
The decoder combines the three embeddings in Eq.~\eqref{eq:analysis_solution_map}. A decoder with bounded hidden activations and fixed weights has a bounded output. In contrast, local contributions to an additive solution can accumulate as the system grows. For the parameterized two-body problems, we combine a bounded correction with a linear readout of the learned pair features:
\[
 \widetilde u_\Theta
 =g_{\theta_g}(m_c,w_c,h_d,h_\mu)
 +\bigl[1+\gamma(h_d)\bigr]\sum_{\ell=1}^{d-1}c_\ell\,w^\top e_\ell,
\]
where the physical parameters modulate the local map $e_\ell=\phi_{\theta_c}(\xi_\ell;h_\mu)$ before pooling. The linear term acts solely on learned features. The learned affine map $\gamma$ adjusts the gain with system size, and $w$ is shared by all pairs. Since the sum equals $(d-1)w^\top w_c$, the decoder preserves both its fixed input width and the scale of the response. Table~\ref{tab:arch_specializations} lists the pooling and output choices for other families.

When analytic lifting functions are available~\citep{lagaris1998artificial,sukumar2022exact}, we write
\begin{equation}
\label{eq:hard_ansatz_general}
    \hat u_\Theta(x,t;\tau)
    =B_\tau(x,t)+b_\tau(x,t)\widetilde u_\Theta(x,t;\tau),
\end{equation}
where $B_\tau$ satisfies the prescribed initial or boundary values and $b_\tau$ vanishes on the constrained sets. When no suitable lifting is available, initial and boundary losses are added. The ball construction is given in Appendix~G.

\subsection{Pre-training across dimensions and parameters}
\label{sec:selective_ad}

Training involves three draws. We first sample a task $(d,\bm\mu)$ and sample collocation points in its domain. At a collocation point we retain the entire state for prediction and sample terms of the differential operator for differentiation. Thus the number of groups used to represent a state and the number of derivatives evaluated at that state can differ.

\paragraph{Dimension-dependent operators.}
\label{sec:admissible_structure}

The main construction uses a componentwise spatial operator,
\begin{equation}
\label{eq:main_unary_operator}
 \Acal^{(1)}_{d,\bm\mu}u=\alpha_d\sum_{i=1}^{d}\Lcal_{i,\bm\mu}u,\qquad \alpha_d>0,
\end{equation}
where $\Lcal_{i,\bm\mu}$ is the $i$th differential contribution. For component averages, $\alpha_d=d^{-1}$; for raw sums, $\alpha_d=1$. Pairwise contributions are treated in Appendix~I.
The residual is
\begin{equation}
\label{eq:cross_dim_residual}
    \Rcal_\tau[u]
    =\partial_t u+\Acal_{d,\bm\mu}u
     +\Ncal_\tau(u,\nabla u,x,t)-f_\tau(x,t),
\end{equation}
where $\Ncal_\tau$ contains the remaining nonlinear terms and $f_\tau$ is the source. Stationary equations omit $\partial_tu$. The experiments specify the physical operator and its normalization; the two-body benchmark equations involve the raw Laplacian. Positive scalar residual preconditioning is described in Appendix~I.

\textbf{Automatic differentiation with random sampling.}
To differentiate the groups containing $x_i$, we sample components before forming groups. For $\mathcal I\subset[d]$, define
\begin{equation}
\label{eq:implemented_selective_graph}
    \widetilde x_i^{\mathcal I}=\sgx(x_i)+\mathbf{1}_{\{i\in\mathcal I\}}
      \bigl(x_i-\sgx(x_i)\bigr),
    \qquad
    \widetilde\xi_\ell^{\mathcal I}
      =T_{d,\ell}(\widetilde x_{\mathcal W_\ell}^{\mathcal I},a_\ell,c_\ell),
\end{equation}
where $\sgx$ returns its argument but blocks its state derivative. Thus, in the forward pass and under automatic differentiation, respectively,
\[
 \widetilde x_i^{\mathcal I}=x_i,\qquad
 \frac{\partial^{\rm AD}\widetilde x_i^{\mathcal I}}{\partial x_j}
 =\mathbf 1_{\{i\in\mathcal I\}}\delta_{ij}.
\]
All groups contribute to the prediction and to parameter gradients. The mask affects only spatial differentiation and acts consistently on overlapping groups and the boundary multiplier. Time remains active.

\textbf{Sampling differential operator terms.}
Let
\begin{equation}
    \ell_i(\Theta;x^{(d)},t,\tau)=\Lcal_{i,\bm\mu}\hat u_\Theta(x^{(d)},t;\tau).
\end{equation}
where $\ell_i$ is the $i$th operator contribution; the token attributes remain denoted by $a_i$. For a positive integer index sampling budget $K$ and $K_d=\min(K,d)$, sample $\mathcal I$ uniformly without replacement from $[d]=\{1,\ldots,d\}$. Define
\begin{equation}
\label{eq:unary_estimator}
    \widehat\Acal_{d,K}^{\mathcal I}\hat u_\Theta
    =\alpha_d\frac{d}{K_d}\sum_{i\in\mathcal I}\ell_i.
\end{equation}
At the same collocation point, the unary stochastic residual is
\begin{equation}
\label{eq:main_unary_residual}
 \widehat R_\tau^{\mathcal I}
 =\partial_t\hat u_\Theta+
   \widehat\Acal_{d,K}^{\mathcal I}\hat u_\Theta+
   \Ncal_\tau-f_\tau.
\end{equation}
We sample the linear operator and evaluate the remaining terms exactly or with separately unbiased estimators. Nonlinear functions of sampled derivatives require a separate bias analysis. Appendix~I treats mixed derivatives.

\textbf{Gradient estimation by double sampling.}
An unbiased residual estimate need not give an unbiased estimate of the squared residual:
\begin{equation}
    \E[\widehat\Rcal^2]=\Rcal^2+\operatorname{Var}(\widehat\Rcal).
\end{equation}
At fixed task, point and weights, draw two conditionally independent operator samples. For the unary operator set $\widehat R_j=\widehat R_\tau^{\mathcal I_j}$, $j=1,2$. For mixed derivatives, a draw also includes a pair sample (Appendix~I). The stop-gradient map $\sg(v)$ returns $v$ but has zero derivative with respect to $\Theta$. At a collocation point, the symmetric proxy for the squared residual is
\begin{equation}
\label{eq:double_sampling}
    \widehat{\ell}
    =\tfrac12\left[\widehat R_1\sg(\widehat R_2)+\widehat R_2\sg(\widehat R_1)\right].
\end{equation}
The forward value is $\widehat R_1\widehat R_2$. With $\mathcal F=\sigma(\tau,y,\Theta)$ and $R$ the exact residual, we obtain
\begin{equation}
\label{eq:product_value_gradient}
\begin{aligned}
 \E[\widehat{\ell}\mid\mathcal F]&=R^2,\\
 \widehat{g}:=\nabla_\Theta^{\rm AD}\widehat{\ell}
 &=\tfrac12(\widehat R_2\nabla_\Theta\widehat R_1
 +\widehat R_1\nabla_\Theta\widehat R_2),\\
 \E[\widehat{g}\mid\mathcal F]&=R\nabla_\Theta R
 =\nabla_\Theta(R^2/2).
\end{aligned}
\end{equation}
The forward product in Eq.~\eqref{eq:product_value_gradient} can be negative. Differentiating half the product through both factors gives the same update, as in the two-body experiments. Theorem~\ref{thm:double_sampling} establishes unbiasedness.

\textbf{Multi-task training objective.}
For a task-dependent scale fixed independently of $\Theta$, define
\begin{equation}
\label{eq:weighted_population_risk}
\begin{aligned}
 c_\tau&>0,\qquad \nabla_\Theta c_\tau=0,\\
 \Jcal_c(\Theta)&=\E_{\tau,y}\frac{\abs{\Rcal_\tau[\hat u_\Theta](y)}^2}{2c_\tau^2},
 \qquad \Jcal_1=\Jcal,\\
 \Rcal_\tau[u]=0&\iff c_\tau^{-1}\Rcal_\tau[u]=0.
\end{aligned}
\end{equation}
Matched comparisons share the same task law and scales; raw-loss runs set $c_\tau=1$.

For a batch of $B$ tasks, let $N_b$ be the number of collocation points for task $\tau_b$, and let $y_{bn}$ be point $n$ of that task. The batch average of the weighted residual products is
\begin{equation}
\label{eq:empirical_residual_product}
\widehat\Jcal_{\mathrm r}(\Theta)
    =\frac1B\sum_{b=1}^B\frac{1}{c_{\tau_b}^2N_b}
      \sum_{n=1}^{N_b}
      \widehat{\ell}(\Theta;y_{bn},\tau_b).
\end{equation}
The subscript $\mathrm r$ denotes the residual term. The factor $1/N_b$ prevents tasks with more points from receiving more weight. We set $c_{\tau_b}=1$ for the raw objective; a preconditioned run fixes its positive scales before training and reports the resulting task weighting. For constraints that the ansatz leaves unenforced, we add $\lambda_{\mathrm i}\widehat\Jcal_{\mathrm i}+\lambda_{\mathrm b}\widehat\Jcal_{\mathrm b}$, where the two losses are mean squared initial and boundary errors and their weights are nonnegative. Stationary tasks omit the initial-condition loss.
Algorithm~\ref{alg:p3inn} uses $N_b=N$ and $\widehat{\ell}_{bn}=\widehat{\ell}(\Theta;y_{bn},\tau_b)$. A batch gives one shared update (Adam~\citep{kingma2014adam} in Section~\ref{sec:experiments}). For the unlifted model, set $B_\tau=0$, $b_\tau=1$; omit absent or exactly enforced constraints.

\begin{algorithm}[!htbp]
\caption{Training P$^3$INNs across physical parameters and dimensions}
\label{alg:p3inn}
\begin{algorithmic}[1]
\REQUIRE $P_{\Tcal}$, $\{\rho_\tau,c_\tau\}_{\tau\in\Tcal}$, $B,N,K,\eta,S$, $\lambda_{\mathrm i},\lambda_{\mathrm b}$
\STATE Initialize $\Theta=(\theta_c,\theta_d,\theta_\mu,\theta_g)$
\FOR{$k=1,\ldots,S$}
  \STATE $\widehat\Jcal_{\mathrm r}\leftarrow 0$
  \STATE Sample $\tau_b=(d_b,\bm\mu_b)\sim P_{\Tcal}$ for $b=1,\ldots,B$
  \FOR{$b=1,\ldots,B$}
    \STATE $h_d\leftarrow E_d(s(d_b)),\quad h_\mu\leftarrow E_\mu(\mathcal S_\mu(\bm\mu_b))$
    \STATE $K_{d_b}\leftarrow\min(K,d_b)$
    \FOR{$n=1,\ldots,N$}
      \STATE Sample $y_{bn}=(x_{bn},t_{bn})\sim\rho_{\tau_b}$
      \STATE $\mathcal I_1,\mathcal I_2\overset{\rm iid}{\sim}\operatorname{Unif}\{I\subseteq[d_b]:|I|=K_{d_b}\}$
      \STATE Form $\widetilde x\leftarrow\widetilde x_{bn}^{\mathcal I_1\cup\mathcal I_2}$ by Eq.~\eqref{eq:implemented_selective_graph}
      \STATE $h_c\leftarrow E_c(\nu_{\widetilde x}^{(d_b)},t_{bn};d_b,h_\mu)$ using all $M_{d_b}$ tokens
      \STATE $\widetilde u_\Theta\leftarrow G_\Theta(h_c,h_d,h_\mu)$
      \STATE $\hat u_\Theta\leftarrow B_{\tau_b}+b_{\tau_b}\widetilde u_\Theta$ at $(\widetilde x,t_{bn})$
      \STATE $\widehat R_j\leftarrow \widehat R_{\tau_b}^{\mathcal I_j}$ for $j=1,2$ by Eq.~\eqref{eq:main_unary_residual}
      \STATE $\widehat\Jcal_{\mathrm r}\leftarrow\widehat\Jcal_{\mathrm r}+\widehat{\ell}_{bn}/(BNc_{\tau_b}^2)$ by Eq.~\eqref{eq:double_sampling}
    \ENDFOR
  \ENDFOR
  \STATE $\widehat\Jcal\leftarrow\widehat\Jcal_{\mathrm r}+\lambda_{\mathrm i}\widehat\Jcal_{\mathrm i}+\lambda_{\mathrm b}\widehat\Jcal_{\mathrm b}$
  \STATE $\Theta\leftarrow\Theta-\eta\nabla_\Theta^{\rm AD}\widehat\Jcal$
\ENDFOR
\RETURN $\Theta^*\leftarrow\Theta$
\end{algorithmic}
\end{algorithm}

\textbf{Computational complexity.}
For fixed group size $r$, network widths and precision, sampling reduces $d$ unary terms to $K_d$ and $d(d-1)$ ordered pairs to $L_d$. With $M_d=d-r+1$ groups, the unary update costs
\begin{equation}
 C(d,K_d)
 =O\bigl(M_dC_\phi+K_dC_D(d)
       +C_B(d,K_d)+C_0(d)\bigr),
\end{equation}
where $C_\phi$ is the cost per token, $C_D$ the AD cost per direction, $C_B$ the cost of backpropagation and $C_0$ the remaining residual cost, including unsampled nonlinear derivatives. Even for fixed $K_d$, the forward pass uses all groups and $C_B$ can grow with $d$.

\subsection{Zero-shot generalization and fine-tuning}
\label{sec:target-adaptation}

\textbf{Zero-shot generalization.}
We first evaluate the model with weights fixed before any target residuals are computed. A dimension absent from the training set but within its range tests interpolation. A dimension above the largest training value tests extrapolation. For continuously sampled parameters, we compare the target with the training range rather than with individual draws. Simultaneous extrapolation requires both the dimension and the parameter vector to lie outside their respective training ranges.
For a target $\tau_*=(d_*,\bm\mu_*)$ with both physical parameters and dimensions outside their training ranges, we evaluate
\[
 \hat u_{\Theta^*}(x,t;\tau_*)
 =B_{\tau_*}(x,t)+b_{\tau_*}(x,t)
 G_{\Theta^*}(h_c^*,h_d^*,h_\mu^*).
\]
At a new dimension, the encoder forms $M_{d_*}$ groups and recomputes the dimension features. At new physical parameters, it applies the same scaling $\mathcal S_\mu$ to $\bm\mu_*$. When both change, the same decoder combines the resulting embeddings in a single forward pass with frozen weights.

\textbf{Decoder fine-tuning.}
If the governing equation and initial or boundary data are available at the target, we can adapt a copy of the trained model to these data. Unlike zero-shot generalization, this step evaluates the target residual. Because the decoder acts on fixed-width embeddings, its weight matrices retain their shapes at unseen dimensions.

\begin{figure}[pos=!htbp,abovecap=2pt]
\centering
\includegraphics[width=0.84\textwidth]{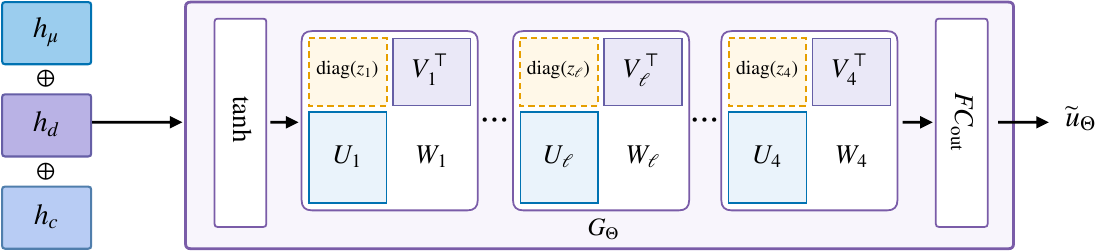}
\caption{SVD fine-tuning of the P$^3$INN decoder. Dashed boxes mark the trainable diagonal coefficients in the layers.}
\label{fig:decoder-svd}
\end{figure}

Following SVD-PINN~\citep{gao2022svd} and P$^2$INNs~\citep{cho2024parameterized}, we compute the singular value decomposition (SVD) of the pretrained hidden decoder matrices once. Figure~\ref{fig:decoder-svd} illustrates how we retain all singular directions and adapt their coefficients:
\begin{equation}
\label{eq:target-spectrum}
 W_\ell^*=U_\ell\operatorname{diag}(\sigma_\ell^*)V_\ell^\top,
 \qquad W_\ell(z_\ell)=U_\ell\operatorname{diag}(z_\ell)V_\ell^\top .
\end{equation}
We initialize $z_\ell=\sigma_\ell^*$ and optimize only these diagonal coefficients (\textit{SVD}). The singular vectors, encoders, biases and output layer remain fixed. This update changes the strength of the learned directions. In contrast, \textit{Shift} updates only the hidden decoder biases, changing the operating points of the nonlinearities. We compare \textit{SVD} and \textit{Shift} with \textit{All}, which fine-tunes all parameters, and \textit{Pretrained}, which leaves the checkpoint unchanged.

In the Gaussian-ridge convection experiment (Fig.~\ref{fig:p3inn-modulation}), an adapted model minimizes half the sum of the mean squared PDE residual and the mean squared initial-condition error. We evaluate the full transport derivative. For a given seed and target, the three updates start from the same checkpoint and share a collocation sequence. The four hidden layers have width 128, so both restricted updates train 512 scalars. Updates exclude interior solution values.

\section{Theoretical analysis}
\label{sec:analysis}

We analyze how pooling preserves dimension information, when sampled gradients are unbiased, and how training coverage affects transfer. Appendices~G--I provide derivations.

\subsection{Cross-dimensional representation}

For a task $\tau=(d,\bm\mu)$, the empirical token measure and task variables define a common state
\begin{equation}
\label{eq:analysis_lifted_state}
 \chi_{d,\bm\mu}(x,t)
 =(\nu_x^{(d)},t,s(d),\widetilde{\bm\mu}).
\end{equation}
In Section~\ref{sec:methods}, $h_\mu$ enters the local map only for parameter-dependent pooling:
\begin{equation}
\label{eq:analysis_tri_encoder}
 h_d=E_d(s(d)),\qquad
 h_\mu=E_\mu(\widetilde{\bm\mu}),\qquad
 h_c=E_c(\nu_x^{(d)},t;d,h_\mu).
\end{equation}
Normalized pooling can discard multiplicity.

\begin{proposition}[Cardinality loss under normalized pooling]
\label{prop:cardinality_identifiability}
Let $X^{(m)}$ repeat every complete token in $X=\{\xi_\ell\}_{\ell=1}^M$ exactly $m\ge2$ times. At fixed $(t,\bm\mu)$, a predictor of the form $G(E_c(\nu_X,t),E_\mu(\widetilde{\bm\mu}))$ assigns the same value to $X$ and $X^{(m)}$. If both are admissible and their target values differ, the predictor represents at most one of them.
\end{proposition}

\begin{proof}
A token retains its original mass:
\[
 \nu_{X^{(m)}}=\frac{1}{mM}\sum_{\ell=1}^{M}\sum_{j=1}^{m}\delta_{\xi_\ell}
 =\frac{1}{M}\sum_{\ell=1}^M\delta_{\xi_\ell}=\nu_X.
\]
Both arguments of $G$ coincide.
\end{proof}

The result concerns repeated tokens with unchanged attributes. Joining two chains creates a new interaction. Under repetition, the scaled sum in Eq.~\eqref{eq:coord_embedding} distinguishes sizes only when $m_c\ne0$, but $s(d)$ distinguishes sizes even for $m_c=0$.

\subsection{Unbiased gradient estimation}

\begin{theorem}[Exact derivatives on a subset of components]
\label{thm:selective_ad}
Fix $(x^0,t)$ in the interior and an index set $\mathcal I$, both independent of $\Theta$. Suppose $\hat u_\Theta$ is jointly $C^m$ in $(x,t,\Theta)$ near this point. Let $\hat u_{\Theta,\mathcal I}$ denote the graph obtained by applying Eq.~\eqref{eq:implemented_selective_graph} to all state inputs, including the lifting and multiplier, with time active. For
\[
 \alpha\in\mathbb N_0^d,\quad r\in\mathbb N_0,\quad
 \supp(\alpha)\subseteq\mathcal I,\quad |\alpha|+r+1\le m,
 \qquad D_x^\alpha=\prod_i\partial_{x_i}^{\alpha_i},
\]
the following identities hold at $(x^0,t)$:
\begin{equation}
    \partial_t^rD_x^\alpha\hat u_{\Theta,\mathcal I}
     =\partial_t^rD_x^\alpha\hat u_\Theta,
    \qquad
    \nabla_\Theta\partial_t^rD_x^\alpha\hat u_{\Theta,\mathcal I}
     =\nabla_\Theta\partial_t^rD_x^\alpha\hat u_\Theta.
\end{equation}
\end{theorem}

\begin{proof}
Let $P_{\mathcal I}$ be the orthogonal projector onto the active axes. At $x^0$, the stopped graph differentiates
\[
 z\longmapsto\hat u_\Theta\bigl(x^0+P_{\mathcal I}(z-x^0),t;\tau\bigr).
\]
Since $P_{\mathcal I}\mathbf e_i=\mathbf e_i$ for $i\in\mathcal I$, repeated differentiation in the active directions recovers $D_x^\alpha$ at $z=x^0$. The fixed restriction commutes with time and parameter differentiation.
\end{proof}

\begin{theorem}[Variance of sampling operator terms]
\label{thm:operator_variance}
At a fixed task and point, set $\ell_i=\mathcal L_{i,\bm\mu}u$ and $\bar\ell=d^{-1}\sum_i\ell_i$. For $d>1$, let $S_d^2=(d-1)^{-1}\sum_i\norm{\ell_i-\bar\ell}^2$ and set $S_1^2=0$. Draw a set $\mathcal I$ of $K_d=\min(K,d)$ components uniformly without replacement, with $K\ge1$. The estimator satisfies
\[
 \widehat{\mathcal A}^{\mathcal I}_{d,K}u=\alpha_d\frac{d}{K_d}\sum_{i\in\mathcal I}\ell_i,
 \qquad \E_{\mathcal I}[\widehat{\mathcal A}^{\mathcal I}_{d,K}u]
 =\mathcal A^{(1)}_{d,\bm\mu}u=\alpha_d\sum_{i=1}^d\ell_i,
\]
and the mean-square sampling error is
\begin{equation}
\label{eq:exact_variance}
    \E_{\mathcal I}\norm{\widehat{\mathcal A}^{\mathcal I}_{d,K}u
          -\mathcal A^{(1)}_{d,\bm\mu}u}^2
    =\alpha_d^2d^2\left(1-\frac{K_d}{d}\right)\frac{S_d^2}{K_d}.
\end{equation}
\end{theorem}

\begin{proof}
For $d=1$ the sample is exact. Otherwise let $Z_i=\mathbf 1_{\{i\in\mathcal I\}}$ and $v_i=\ell_i-\bar\ell$. Counting subsets gives
\[
 \E Z_i=\frac{K_d}{d},\qquad
 \E[Z_iZ_j]=\frac{K_d(K_d-1)}{d(d-1)}\quad(i\ne j).
\]
The first identity gives unbiasedness. Since $\sum_i v_i=0$, the off-diagonal inner products sum to $-\sum_i\norm{v_i}^2$. Hence
\[
 \E\norm{\sum_i Z_i v_i}^2
 =\left(\frac{K_d}{d}-\frac{K_d(K_d-1)}{d(d-1)}\right)
 \sum_i\norm{v_i}^2
 =K_d(1-K_d/d)S_d^2.
\]
Multiplication by $(\alpha_d d/K_d)^2$ gives Eq.~\eqref{eq:exact_variance}.
\end{proof}

For a prescribed mean-square tolerance $\eta^2$, solving Eq.~\eqref{eq:exact_variance} for $K_d$ gives
\[
 K_d\ge\frac{d(\alpha_d d)^2 S_d^2}{d\eta^2+(\alpha_d d)^2 S_d^2}.
\]
For averages over components ($\alpha_d=1/d$), a uniform bound on $S_d^2$ permits a fixed budget. For raw sums ($\alpha_d=1$) with $S_d^2$ bounded away from zero, the required fraction $K_d/d$ tends to one.

For mixed derivatives ($d\ge2$), set $Q_d=d(d-1)$ and sample $L_d$ distinct ordered pairs uniformly, activating both endpoints. With $S_{d,2}^2$ the finite-population variance of the pair contributions and $\alpha_d^{(2)}$ their scale, we obtain
\[
 \E\norm{\widehat{\mathcal A}^{(2)}u-\mathcal A^{(2)}u}^2
 =(\alpha_d^{(2)}Q_d)^2\left(1-\frac{L_d}{Q_d}\right)\frac{S_{d,2}^2}{L_d}.
\]
Independent single-index and pair samples have uncorrelated estimation errors, so their variances add.

\begin{theorem}[Unbiased double-sampling gradient]
\label{thm:double_sampling}
Set $\mathcal F=\sigma(\tau,y,\Theta)$ and $R=\Rcal_\tau[\hat u_\Theta](y)$. Assume conditional square integrability and
\[
 (\widehat R_1,\nabla_\Theta\widehat R_1)
 \perp(\widehat R_2,\nabla_\Theta\widehat R_2)\mid\mathcal F,
 \qquad
 \E[\widehat R_j\mid\mathcal F]=R,\quad
 \E[\nabla_\Theta\widehat R_j\mid\mathcal F]=\nabla_\Theta R.
\]
The sampling laws are independent of $\Theta$. Under these assumptions,
\begin{equation}
\label{eq:unbiased_gradient}
     \E\left[\widehat{g}\mid\mathcal F\right]
     =\nabla_\Theta\frac12\abs{R}^2.
\end{equation}
\end{theorem}

\begin{proof}
Write $G_j=\nabla_\Theta\widehat R_j$ and $\E_{\mathcal F}[\cdot]=\E[\cdot\mid\mathcal F]$. Conditional independence factors the two cross terms in Eq.~\eqref{eq:product_value_gradient}:
\[
 \E_{\mathcal F}[\widehat{g}]
 =\tfrac12\bigl(\E_{\mathcal F}[\widehat R_2]\E_{\mathcal F}[G_1]
 +\E_{\mathcal F}[\widehat R_1]\E_{\mathcal F}[G_2]\bigr)
 =R\nabla_\Theta R.\qedhere
\]
\end{proof}

For fixed task and point laws and a positive, parameter-independent scale $c_\tau$, an integrable local bound on the weighted loss gradient permits differentiation under the integral. Averaging over $\tau=(d,\bm\mu)$ and $y$ yields
\begin{equation}
 \E_{\tau,y,\mathcal I_1,\mathcal I_2}
 [c_\tau^{-2}\widehat{g}]=\nabla_\Theta\Jcal_c(\Theta).
\end{equation}
To separate the two sources of variance, set $Z=c_\tau^{-2}\widehat{g}$ and $m=\E[Z\mid\mathcal F]$. For square-integrable $Z$,
\begin{gather*}
 \E\inner{Z-m}{m-\E Z}
 =\E\inner{\E[Z-m\mid\mathcal F]}{m-\E Z}=0,\\
 \E\norm{Z-\E Z}^2
 =\E\norm{Z-m}^2+\E\norm{m-\E Z}^2.
\end{gather*}
Only the sampling variance depends on $K_d$. Full differentiation leaves the variance across tasks and points unchanged.

\subsection{Solution error and generalization}

For the periodic problem in Section~\ref{historical:sec:results}, the full residual bounds the solution error with a constant independent of $d$. Related estimates cover elliptic and parabolic PINNs~\citep{shin2020convergence,mishra2023estimates} and Kolmogorov equations~\citep{deryck2022error}.

\begin{proposition}[Periodic residual-to-solution stability]
\label{prop:periodic_stability}
Let $u,v\in H^2(\mathbb T^d)$, $-\Delta u+u=f$, $e=v-u$ and $r=-\Delta v+v-f$. With $dm_d=(2\pi)^{-d}dx$ on $\mathbb T^d=[-\pi,\pi)^d$,
\begin{equation}
\label{eq:periodic_stability}
 \norm{e}_{L^2}^2+\norm{\nabla e}_{L^2}^2
 =\inner{r}{e},\qquad
 \norm{e}_{L^2}\le\norm{r}_{L^2}.
\end{equation}
\end{proposition}

\begin{proof}
Test $-\Delta e+e=r$ against $e$. Periodicity cancels the boundary terms, so
\[
 \norm{e}_{L^2}^2\le \norm{\nabla e}_{L^2}^2+\norm{e}_{L^2}^2
 =\inner{r}{e}\le\norm{r}_{L^2}\norm{e}_{L^2}.
\]
Dividing by $\norm{e}_{L^2}$ for $e\ne0$ gives the bound; equality holds for constant errors.
\end{proof}

For a nonzero reference solution, the relative error satisfies
\[
 \frac{\norm{v-u}_{L^2}}{\norm{u}_{L^2}}
 \leq\frac{\norm{r}_{L^2}}{\norm{u}_{L^2}}.
\]

This bound requires the residual at the target dimension. Training residuals alone cannot determine the solution when the forcing varies independently across dimensions.

\begin{proposition}[No-free-lunch for unseen dimensions]
\label{thm:impossibility}
Let $\Dcal_{\rm tr}\subset\Dcal$ and $d_*\notin\Dcal_{\rm tr}$. Consider the operator $-\Delta+1$ on smooth bounded domains with Dirichlet conditions. The smooth forcing term may be chosen arbitrarily and independently in each dimension. Suppose the normed target space $\mathcal Y$ contains a nonzero $\varphi\in C_c^\infty(\Omega_{d_*})$. The solver sees only the training tasks and $(d_*,\bm\mu)$. For any $\delta_0>0$, two admissible families agree on all training tasks but satisfy
\begin{equation}
    \norm{u_{d_*}^{(0)}-u_{d_*}^{(1)}}_{\mathcal Y}=\delta_0.
\end{equation}
where $\mathcal Y$ is the target solution space. The worst-case expected error at $d_*$ is at least $\delta_0/2$.
\end{proposition}
The proof appears in Appendix~G.

For the common representation in Eq.~\eqref{eq:analysis_lifted_state}, define
\[
 D(\chi,\chi')=W_1(\nu,\nu')+|t-t'|+
 \norm{s-s'}+\norm{\widetilde{\bm\mu}-\widetilde{\bm\mu}'},
\]
where $W_1$ is the first Wasserstein distance on the common token space. Let the target depend only on $\chi$. Let the solution $U$ and predictor $\widehat U_\Theta$ be H\"older continuous in $D$ with common exponent $\alpha\in(0,1]$ and constants $L_U$ and $L_\Theta$, respectively. Set $\varepsilon_{\rm tr}=\max_j\norm{\widehat U_\Theta(\chi_j)-U(\chi_j)}$. For the nearest training state $\chi_k$ to $\chi_*$, we obtain
\[
\begin{aligned}
 \norm{\widehat U_\Theta(\chi_*)-U(\chi_*)}
 &\le \norm{\widehat U_\Theta(\chi_*)-\widehat U_\Theta(\chi_k)}
 +\varepsilon_{\rm tr}+\norm{U(\chi_k)-U(\chi_*)}.
\end{aligned}
\]
Applying the two continuity bounds yields
\begin{equation}
\label{eq:dimension_interpolation_bound}
 \norm{\widehat U_\Theta(\chi_*)-U(\chi_*)}
 \le \varepsilon_{\rm tr}+(L_U+L_\Theta)
 \min_j D(\chi_*,\chi_j)^\alpha.
\end{equation}
The first term measures the maximum error in the predicted solution at the training states rather than the physics loss. The second depends on the distance to a single training state. Write $D(\chi_*,\chi_j)=a_j+b_j$, where $a_j$ measures the scaled parameter distance and $b_j$ accounts for the state, time and dimension. The two distances satisfy
\[
 \min_j a_j+\min_j b_j\leq\min_j(a_j+b_j).
\]
Equality holds if and only if a common minimizer exists. Thus, even when $d_*$ and $\bm\mu_*$ each occur in training, no training state need be close to the target in both.

\setlength{\textfloatsep}{9pt plus 2pt minus 2pt}
\setlength{\floatsep}{8pt plus 2pt minus 2pt}
\setlength{\intextsep}{8pt plus 2pt minus 2pt}
\section{Experiments}
\label{sec:experiments}
\label{sec:results}

We train one P$^3$INN per equation family and initialization whose shared weights solve problems across varying physical parameters and dimensions. Our main comparison starts with an in-range task $(d,\bm\mu)$. We increase the dimension at fixed parameters and repeat the dimension sweep with parameters outside the training range. The difference between the two sweeps tells us whether a model that transfers well across dimensions at familiar parameters retains this accuracy at new parameters. We first study adjacent interactions, for which the number of terms and the parameters of a term can be varied separately.

\subsection{Cross-dimensional transfer at fixed parameters}
\label{sec:stde-definition}
\label{sec:stde-results}
\label{sec:ultra-high-dim-ablation}

We begin with the two-body Poisson, Allen--Cahn and sine--Gordon equations at fixed parameters. An additional component introduces one adjacent pair in the solution and one derivative term in the Laplacian. The network combines a variable number of contributions under an unchanged interaction between neighboring components.
For $d\ge2$, let $\Omega_d=\{x\in\mathbb R^d:\|x\|_2<1\}$. The manufactured solution is
\begin{equation}
\label{eq:stde-twobody}
u_d^*(x)=(1-\|x\|_2^2)\sum_{i=1}^{d-1}c_i
\sin\!\left(x_i+\cos x_{i+1}+x_{i+1}\cos x_i\right).
\end{equation}
The three equations are
\begin{equation}
\label{eq:stde-pde}
\Delta u+g(u)=f_d(x),\qquad u|_{\partial\Omega_d}=0,
\end{equation}
where $g(u)=0$ for Poisson, $g(u)=u-u^3$ for Allen--Cahn, and $g(u)=\sin u$ for sine--Gordon. Substitution of Eq.~\eqref{eq:stde-twobody} gives the forcing with the unnormalized Laplacian. Training uses only residuals; evaluation uses exact solutions.

We sample $x=rz/\|z\|_2$ with independent $r\sim\mathrm{Uniform}(0,1)$ and $z\sim\mathcal N(0,I_d)$. We draw one standard normal vector and retain its first $d-1$ entries at dimension $d$. At $d=1$ the pair sum is empty and the reference vanishes, so only the absolute error is defined.

\textbf{Pair encoding.}
We encode ordered pairs of adjacent variables using the three branches in Section~\ref{sec:methods}. For zero-based $i=0,\ldots,d-2$, $E_c$ receives $(x_i,x_{i+1},i/(d-1),(i+1)/(d-1),c_i)$; $E_d$ receives Eq.~\eqref{eq:dimension_features} with fixed $d_{\max}=10^6$; and $E_\mu$ receives a fixed equation descriptor. A shared multilayer perceptron decodes the four concatenated feature blocks. A parallel linear readout adds the parameter-weighted pooled tokens, bypassing the decoder's saturating nonlinearities. The derivative graph includes all occurrences of a sampled variable in overlapping groups and in the boundary multiplier $1-\|x\|_2^2$.

For comparison, an earlier model shared one local function across all adjacent pairs:
\begin{equation}
\label{eq:stde-edge-model}
\hat u_\theta(x)=(1-\|x\|_2^2)\Phi_\theta(x),\qquad
\Phi_\theta(x)=\sum_{i=1}^{d-1}c_i F_\theta(x_i,x_{i+1},x_ix_{i+1}),
\end{equation}
where the same trainable network acts on the pairs. This model prescribes the adjacency, the parameter-weighted sum and the boundary factor, leaving the local interaction to be learned.

We train on ten dimensions, $d\in\{2,3,4,6,8,10,16,32,64,100\}$. An update combines gradients from two distinct tasks, with derivative indices sampled separately for the two tasks. We reserve $\{9,30,75\}$ for interpolation and $\{150,256\}$ for extrapolation. The RMS of the forcing on the training samples sets the scale $c_\tau$ in the loss $\widehat R_1\widehat R_2/(2c_\tau^2)$.

For Eq.~\eqref{eq:stde-edge-model}, write $B=1-\|x\|_2^2$ and
\begin{equation}
q_j=B\partial_{jj}\Phi_\theta-4x_j\partial_j\Phi_\theta,
\qquad \Delta\hat u_\theta=\sum_{j=1}^{D}q_j-2D\Phi_\theta.
\end{equation}
An SDGD-style uniform subset $S$ of size $K_D=\min(K,D)$ gives
\begin{equation}
\label{eq:stde-sdgd}
\widehat{\Delta\hat u_\theta}
=\frac{D}{K_D}\sum_{j\in S}q_j-2D\Phi_\theta.
\end{equation}
Differentiating both factors of $\widehat R_1\widehat R_2/(2c_\tau^2)$ on independent index subsets yields the same parameter gradient as the equally normalized symmetric stop-gradient update in Eq.~\eqref{eq:double_sampling} used for \texttt{DI-HDCD-2M}. The forward values differ, so we compare solution errors.

\textbf{Evaluation setup.}
For each equation and seed, we evaluate one frozen network at all five withheld dimensions. At dimension $d$ and seed $s$, the relative root-mean-square (RMS) error is
\begin{equation}
\label{eq:evaluation_errors}
\epsilon_{d,s}=\left[
\frac{\sum_{n=1}^{N}(\hat u_{\theta_s}(x_n)-u_d^*(x_n))^2}
{\sum_{n=1}^{N}u_d^*(x_n)^2}\right]^{1/2},
\end{equation}
where we draw $N=512$ independent evaluation points using the same uniform-radius law.

\begin{figure}[pos=!htbp,abovecap=2pt]
\centering
\includegraphics[width=0.85\textwidth]{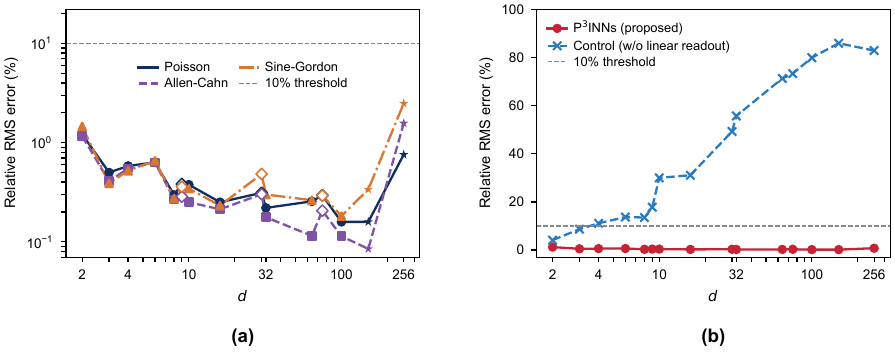}
\caption{Two-body equations: (a) relative RMS across dimensions and (b) Poisson readout with unequal budgets.}
\label{fig:stde-generalization}
\end{figure}

\textbf{Unseen dimensions.}
The five initializations in Table~\ref{tab:stde_benchmark_generalization} distinguish a change in average accuracy from a failure in a single run. We trained the three-encoder model with the linear readout for 30,000 updates using seeds 211--215. The Poisson control in Fig.~\ref{fig:stde-generalization} omitted the readout and used five seeds and 6,000 updates.

\begin{table}[pos=!htbp]
\centering
\caption{Two-body relative RMS errors (\%, five runs). The Poisson control omits the linear readout and uses 6,000 updates.}
\label{tab:stde_benchmark_generalization}
\label{tab:stde-evidence-status}
\PTableStyle
\begin{adjustbox}{max width=\linewidth}
\begin{tabular*}{\linewidth}{@{\extracolsep{\fill}}lccccc@{}}
\PTableRule
\PTHead \multirow{2}{*}[-2.2pt]{\textbf{Regime}} & \PTHead \multirow{2}{*}[-2.2pt]{\textbf{$d$}} &  \multicolumn{3}{c}{\PTHead \textbf{P$^3$INNs (mean $\pm$ s.d.)}} & \multicolumn{1}{c@{}}{\PTHead \textbf{Control}} \\
\cmidrule(lr){3-5}\cmidrule(l){6-6}
&& \PTHead \textbf{Poisson} & \PTHead \textbf{Allen--Cahn} & \PTHead \textbf{Sine--Gordon} & \PTHead \textbf{Poisson mean} \\
\PTableRule
\multirow{10}{*}{Training} & 2 & $1.21 \pm 0.52$& $1.16 \pm 0.42$ & $1.46 \pm 0.58$ & 4.10 \\
 & 3 & $0.50 \pm 0.18$& $0.41 \pm 0.23$ & $0.39 \pm 0.19$ & 8.66 \\
 & 4 & $0.58 \pm 0.11$& $0.55 \pm 0.16$ & $0.52 \pm 0.12$ & 11.10 \\
 & 6 & $0.63 \pm 0.24$& $0.63 \pm 0.20$ & $0.66 \pm 0.31$ & 13.71 \\
 & 8 & $0.30 \pm 0.02$& $0.27 \pm 0.09$ & $0.27 \pm 0.07$ & 13.50 \\
 & 10 & $0.38 \pm 0.16$& $0.25 \pm 0.11$ & $0.34 \pm 0.14$ & 29.99 \\
 & 16 & $0.25 \pm 0.07$& $0.21 \pm 0.02$ & $0.23 \pm 0.08$ & 31.10 \\
 & 32 & $0.22 \pm 0.10$& $0.18 \pm 0.07$ & $0.30 \pm 0.25$ & 55.73 \\
 & 64 & $0.26 \pm 0.09$& $0.11 \pm 0.02$ & $0.26 \pm 0.11$ & 71.31 \\
 & 100 & $0.16 \pm 0.09$& $0.11 \pm 0.06$ & $0.18 \pm 0.12$ & 79.94 \\
\midrule
\multirow{3}{*}{Interpolation} & 9 & $0.38 \pm 0.14$& $0.29 \pm 0.12$ & $0.36 \pm 0.15$ & 17.82 \\
 & 30 & $0.31 \pm 0.15$& $0.30 \pm 0.21$ & $0.48 \pm 0.42$ & 49.26 \\
 & 75 & $0.29 \pm 0.19$& $0.21 \pm 0.22$ & $0.29 \pm 0.23$ & 73.34 \\
\midrule
\multirow{2}{*}{Extrapolation} & 150 & $0.16 \pm 0.08$& $0.09 \pm 0.06$ & $0.34 \pm 0.34$ & 85.94 \\
 & 256 & $0.76 \pm 1.14$& $1.57 \pm 0.62$ & $2.48 \pm 2.88$ & 82.90 \\
\PTableRule
\end{tabular*}
\end{adjustbox}
\end{table}

Interpolation was as accurate on average as prediction at the training dimensions. Extrapolation exposed a weakness that the mean concealed: at the largest dimension, individual Poisson and sine--Gordon runs exceeded the tolerance under the shorter schedule. With longer training, both the individual errors and the upper confidence limits for the means fell below tolerance.

The Poisson control loses accuracy even within the training range (Fig.~\ref{fig:stde-generalization}). Its shorter training schedule makes it difficult to isolate the effect of removing the linear readout. We first examine the range of the decoder output and return to the readout under a common training budget in Section~\ref{sec:param-twobody-joint}.

\textbf{Exact interaction statistic.}
To distinguish a limitation of the local representation from saturation of the decoder, we trained at $d\in\{100,1{,}000,10{,}000\}$ and tested at intermediate and larger dimensions. The learned local interaction model (A) fits the training dimensions, but its error exceeds the tolerance at an intermediate dimension (Table~\ref{tab:stde_ultra_high_dim_ablation}). At this dimension, the interaction sum exceeds the decoder's output range of $\pm14$. The same bound applies when higher moments are included.

\begin{figure}[pos=!htbp,abovecap=2pt]
\centering
\includegraphics[width=0.85\textwidth]{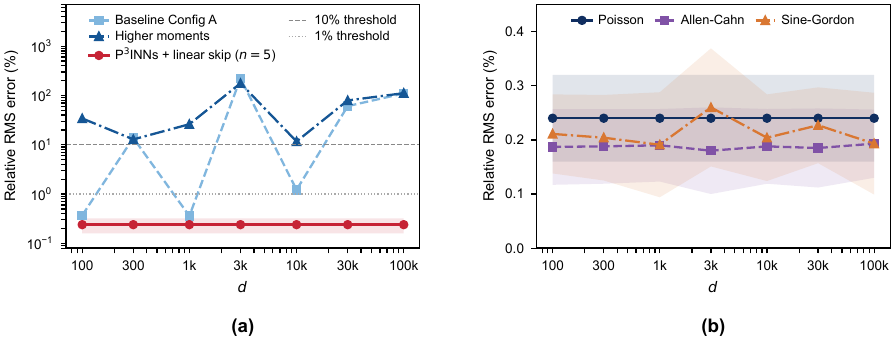}
\caption{Linear skip with the exact interior statistic: (a) Poisson controls and (b) transfer across three equations.}
\label{fig:stde-ultra-high-dim}
\end{figure}

We pass the exact interior sum $\sigma_{\rm raw}$ in Eq.~\eqref{eq:stde-twobody} through a linear skip (Fig.~\ref{fig:stde-ultra-high-dim}). With the boundary factor imposed exactly, this experiment tests whether the readout can reproduce a known statistic. We next vary the parameters inside the sum so that the network learns the dependence of the interactions on the parameters.

\begin{table}[pos=!htbp]
\centering
\caption{Two-body relative RMS errors (\%) to $d=10^5$. Only the linear skip uses $\sigma_{\rm raw}$; Poisson controls omit it.}
\label{tab:stde_ultra_high_dim_ablation}
\PTableStyle\setlength{\tabcolsep}{3pt}
\begin{adjustbox}{max width=\linewidth}
\begin{tabular*}{\linewidth}{@{\extracolsep{\fill}}clccccc@{}}
\PTableRule
\PTHead \multirow{2}{*}[-8.2pt]{\textbf{$d$}} & \PTHead \multirow{2}{*}[-8.2pt]{\textbf{Regime}} &  \multicolumn{2}{c}{\PTHead Poisson controls} & \multicolumn{3}{c}{\PTHead P$^3$INNs with linear skip (mean $\pm$ s.d., $n=5$)} \\
\cmidrule(lr){3-4} \cmidrule(lr){5-7}
&& \PTHead \makecell{\textbf{Config A}\\5-seed mean} & \PTHead \makecell{\textbf{Higher moments}\\seed 211} & \PTHead \textbf{Poisson} & \PTHead \textbf{Allen--Cahn} & \PTHead \textbf{Sine--Gordon} \\
\PTableRule
100     & Training & 0.37  & 34.27 & $0.240 \pm 0.080$& $0.187 \pm 0.070$ & $0.211 \pm 0.073$ \\
300     & Interpolation & 13.75 & 12.86 & $0.240 \pm 0.080$& $0.188 \pm 0.069$ & $0.204 \pm 0.079$ \\
1{,}000   & Training & 0.36  & 26.12 & $0.240 \pm 0.080$& $0.190 \pm 0.067$ & $0.191 \pm 0.097$ \\
3{,}000   & Interpolation & 221.63& 176.50& $0.240 \pm 0.080$& $0.180 \pm 0.080$ & $0.260 \pm 0.109$ \\
10{,}000  & Training & 1.22  & 11.68 & $0.240 \pm 0.080$& $0.188 \pm 0.069$ & $0.204 \pm 0.080$ \\
30{,}000  & Extrapolation & 60.77 & 79.27 & $0.240 \pm 0.080$& $0.185 \pm 0.073$ & $0.227 \pm 0.070$ \\
100{,}000 & Extrapolation & 110.21& 111.39& $0.240 \pm 0.080$& $0.193 \pm 0.063$ & $0.193 \pm 0.094$ \\
\PTableRule
\end{tabular*}
\end{adjustbox}
\end{table}

\textbf{Cross-dimensional benchmarks.}
Table~\ref{tab:fixed-seen} distinguishes interpolation at omitted dimensions from extrapolation beyond $d=100$ up to $d=1{,}024$, where the number of interactions exceeds the training range. Table~\ref{tab:fixed-large} extends the same frozen models to $10^6$ state variables without $\sigma_{\rm raw}$. Both comparisons share a 2,500-update budget, identical test points per task and mean relative RMS errors over five initializations. SL-PDE and XNNs are adapted from spatial models to variable-length state inputs.

\begin{table}[pos=!htbp]
\centering
\caption{Two-body relative RMS errors (\%) at seen and unseen state dimensions up to $d=1{,}024$ for fixed parameters (five runs).}
\label{tab:fixed-seen}
\PTableStyle
\begin{adjustbox}{max width=\linewidth}
\begin{tabular*}{\linewidth}{@{\extracolsep{\fill}}ll*{9}{c}@{}}
\PTableRule
\PTHead \multirow{2}{*}[-2.2pt]{\textbf{Equation}} & \PTHead \multirow{2}{*}[-2.2pt]{\textbf{Method}} & \multicolumn{3}{c}{\PTHead \textbf{Seen}} & \multicolumn{2}{c}{\PTHead \textbf{Unseen (int.)}} & \multicolumn{4}{c}{\PTHead \textbf{Unseen (ext.)}}\\
\cmidrule(lr){3-5}\cmidrule(lr){6-7}\cmidrule(l){8-11}
 & & \PTHead $16$ & \PTHead $64$ & \PTHead $100$ & \PTHead $30$ & \PTHead $75$ & \PTHead $150$ & \PTHead $256$ & \PTHead $512$ & \PTHead $1{,}024$\\
\midrule
\multirow{5}{*}{\textbf{Poisson}} & SL-PDE (adapted) & 82.39 & 92.97 & 95.25 & 87.84 & 93.45 & 96.60 & 95.86 & 97.41 & 97.36 \\
 & XNNs (adapted) & 11.04 & 64.98 & 75.70 & 36.64 & 67.62 & 83.08 & 79.42 & 87.15 & 87.07 \\
 & DeepSets & 62.98 & 87.51 & 91.44 & 76.45 & 88.74 & 94.14 & 93.69 & 96.19 & 96.35 \\
 & Set-TF & 27.89 & 73.63 & 81.70 & 50.93 & 75.93 & 87.39 & 87.58 & 92.81 & 94.17 \\
 & P$^3$INNs & \textbf{0.19} & \textbf{0.19} & \textbf{0.20} & \textbf{0.19} & \textbf{0.20} & \textbf{0.20} & \textbf{0.19} & \textbf{0.20} & \textbf{0.19} \\
\midrule
\multirow{5}{*}{\textbf{Allen--Cahn}} & SL-PDE (adapted) & 84.44 & 93.82 & 95.83 & 89.30 & 94.23 & 97.01 & 96.37 & 97.73 & 97.69 \\
 & XNNs (adapted) & 8.84 & 63.71 & 74.86 & 34.12 & 66.48 & 82.57 & 78.82 & 86.78 & 86.68 \\
 & DeepSets & 69.82 & 89.56 & 92.80 & 80.46 & 90.51 & 95.05 & 94.49 & 96.65 & 96.75 \\
 & Set-TF & 33.30 & 76.09 & 83.41 & 54.99 & 78.30 & 88.64 & 89.32 & 93.76 & 94.96 \\
 & P$^3$INNs & \textbf{0.12} & \textbf{0.12} & \textbf{0.12} & \textbf{0.12} & \textbf{0.12} & \textbf{0.12} & \textbf{0.12} & \textbf{0.12} & \textbf{0.12} \\
\midrule
\multirow{5}{*}{\textbf{Sine--Gordon}} & SL-PDE (adapted) & 82.25 & 92.91 & 95.21 & 87.74 & 93.39 & 96.57 & 95.83 & 97.39 & 97.34 \\
 & XNNs (adapted) & 10.42 & 65.02 & 75.78 & 36.42 & 67.69 & 83.12 & 79.48 & 87.21 & 87.15 \\
 & DeepSets & 63.34 & 87.60 & 91.49 & 76.63 & 88.80 & 94.17 & 93.70 & 96.19 & 96.35 \\
 & Set-TF & 29.41 & 74.18 & 82.11 & 52.14 & 76.45 & 87.67 & 87.83 & 92.94 & 94.26 \\
 & P$^3$INNs & \textbf{0.19} & \textbf{0.19} & \textbf{0.19} & \textbf{0.19} & \textbf{0.19} & \textbf{0.19} & \textbf{0.18} & \textbf{0.19} & \textbf{0.18} \\
\PTableRule
\end{tabular*}
\end{adjustbox}
\end{table}

\begin{table}[pos=!htbp]
\centering
\caption{Two-body relative RMS errors (\%) at unseen state dimensions up to one million for fixed parameters .}
\label{tab:fixed-large}
\PTableStyle
\begin{tabular*}{\linewidth}{@{\extracolsep{\fill}}llccccc@{}}
\PTableRule
\PTHead \multirow{2}{*}[-2.2pt]{\textbf{Method}} & \PTHead \multirow{2}{*}[-2.2pt]{\textbf{Equation}} & \multicolumn{5}{c}{\PTHead \textbf{Unseen dimensions (extrapolation)}}\\
\cmidrule(l){3-7}
 & & \PTHead $1{,}024$ & \PTHead $4{,}096$ & \PTHead $10{,}000$ & \PTHead $100{,}000$ & \PTHead $1{,}000{,}000$\\
\midrule
\multirow{3}{*}{SL-PDE (adapted)} & Poisson & 97.36 & 95.91 & 95.86 & 100.42 & 99.85 \\
 & Allen--Cahn & 97.69 & 96.42 & 96.38 & 100.37 & 99.87 \\
 & Sine--Gordon & 97.34 & 95.87 & 95.82 & 100.43 & 99.85 \\
\midrule
\multirow{3}{*}{XNNs (adapted)} & Poisson & 87.07 & 79.96 & 79.79 & 102.06 & 99.30 \\
 & Allen--Cahn & 86.68 & 79.29 & 79.09 & 102.13 & 99.27 \\
 & Sine--Gordon & 87.15 & 80.10 & 79.93 & 102.05 & 99.30 \\
\midrule
\multirow{3}{*}{DeepSets} & Poisson & 96.35 & 94.64 & 94.63 & 100.54 & 99.81 \\
 & Allen--Cahn & 96.75 & 95.14 & 95.13 & 100.49 & 99.83 \\
 & Sine--Gordon & 96.35 & 94.62 & 94.61 & 100.55 & 99.81 \\
\midrule
\multirow{3}{*}{P$^3$INNs} & Poisson & \textbf{0.19} & \textbf{0.19} & \textbf{0.22} & \textbf{0.24} & \textbf{0.18} \\
 & Allen--Cahn & \textbf{0.12} & \textbf{0.22} & \textbf{0.33} & \textbf{0.12} & \textbf{0.14} \\
 & Sine--Gordon & \textbf{0.18} & \textbf{0.23} & \textbf{0.28} & \textbf{0.24} & \textbf{0.19} \\
\PTableRule
\end{tabular*}
\end{table}
\subsection{Extrapolation in both dimension and parameters}
\label{sec:param-twobody-joint}

We next investigate how variations in physical parameters affect the interactions between adjacent components. Unlike the fixed-parameter test, accurate prediction at a larger $d$ now requires evaluating the new pairs at the prescribed $\bm\mu=(\mu_1,\mu_2)$. The three equations share the manufactured solution:
\begin{equation}
\label{eq:param-twobody-joint}
u_{d,\bm\mu}^*(x)=(1-\|x\|_2^2)\sum_{i=1}^{d-1}c_i\sin\!\big(\mu_1 x_i+\cos(\mu_2 x_{i+1})+x_{i+1}\cos x_i\big).
\end{equation}
This solution determines the forcing for parameterized Poisson ($\Delta u=f_{d,\bm\mu}$), Allen--Cahn ($\Delta u+\mu_1 u-\mu_2 u^3=f_{d,\bm\mu}$), and sine--Gordon ($\Delta u+\mu_1\sin(\mu_2 u)=f_{d,\bm\mu}$) on $\Omega_d=B_d(1)$.

\begin{figure}[pos=!htbp,abovecap=0pt]
\centering
\includegraphics[width=\linewidth]{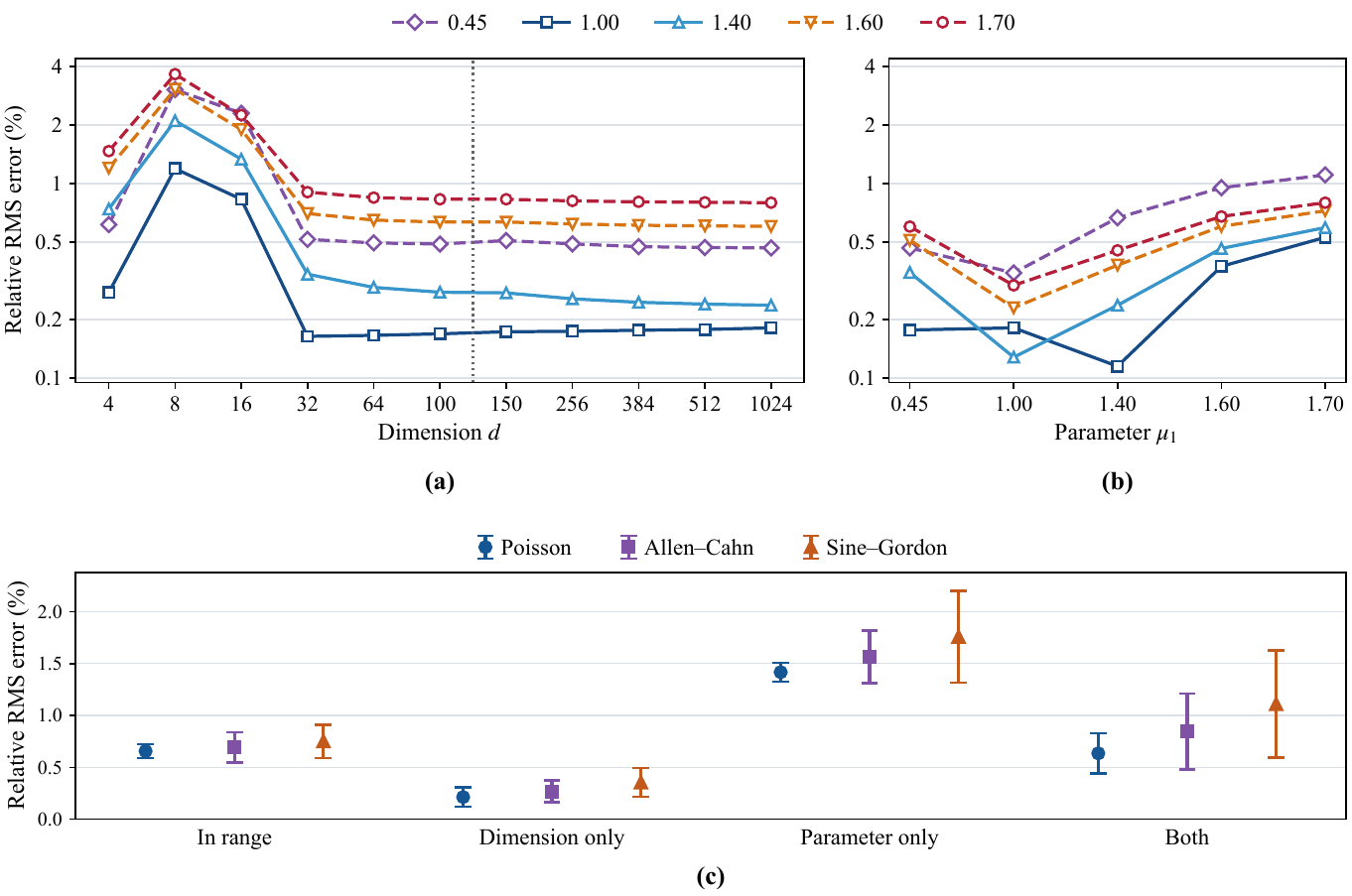}
\caption{Generalization over dimension and parameters (five runs). Poisson error versus (a) dimension at fixed $\mu_1=\mu_2=\mu$ and (b) $\mu_1$ at $d=1{,}024$; (c) errors and 95\% $t$ intervals by regime. Dashed: out-of-range; dotted: training boundary.}
\label{fig:param-twobody-joint}
\end{figure}

We trained five models per equation with seeds 101--105 at $d\in\{4,8,16,32,64,100\}$, sampling $(\mu_1,\mu_2)$ uniformly from $[0.6,1.4]^2$. The three-encoder model in Fig.~\ref{fig:param-twobody-joint} combines parameter-dependent linear input scaling with bounded residual modulation. All runs used 6,000 double-precision AdamW updates with $K=8+8$ sampled indices. We evaluated the frozen models at eleven dimensions, reusing the same 512 points per dimension for five values of $\mu_1=\mu_2=\mu$ to isolate the response to parameter changes (Fig.~\ref{fig:param-twobody-joint}a,c). For Poisson at $d=1{,}024$, we also varied $\mu_1$ and $\mu_2$ independently to probe combinations outside this diagonal sweep (Fig.~\ref{fig:param-twobody-joint}b).

\begin{figure}[pos=!htbp,abovecap=0pt]
\centering
\includegraphics[width=\linewidth]{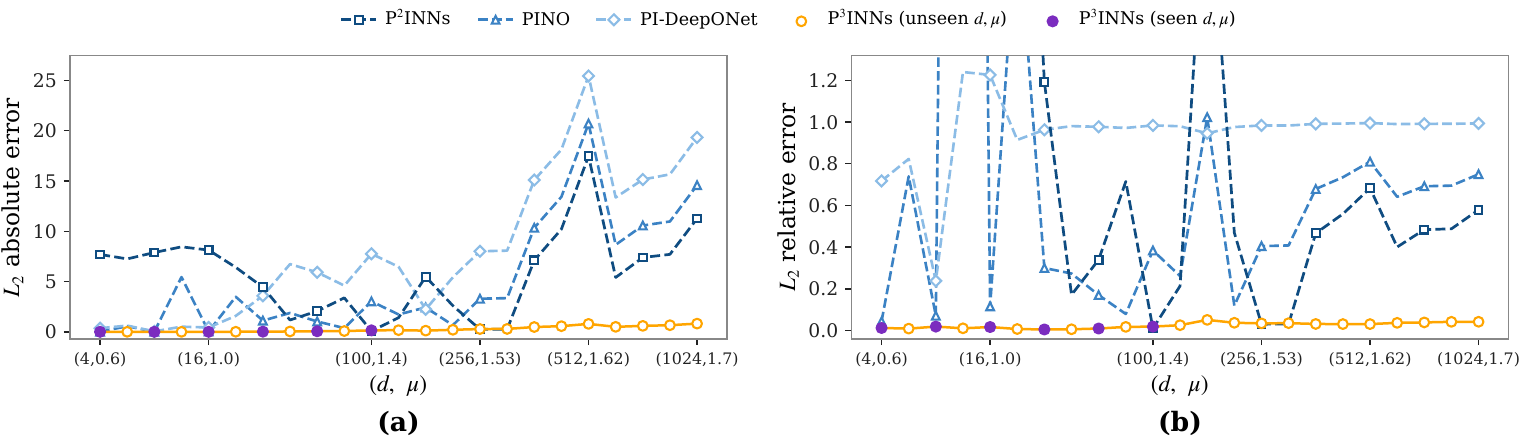}
\caption{Poisson (a) absolute and (b) relative $L_2$ errors at unseen dimensions and parameters ($\mu_1=\mu_2=\mu$).}
\label{fig:param-twobody-p2inn-style}
\end{figure}

\begin{figure}[pos=!htbp,abovecap=2pt]
\centering
\includegraphics[width=\linewidth]{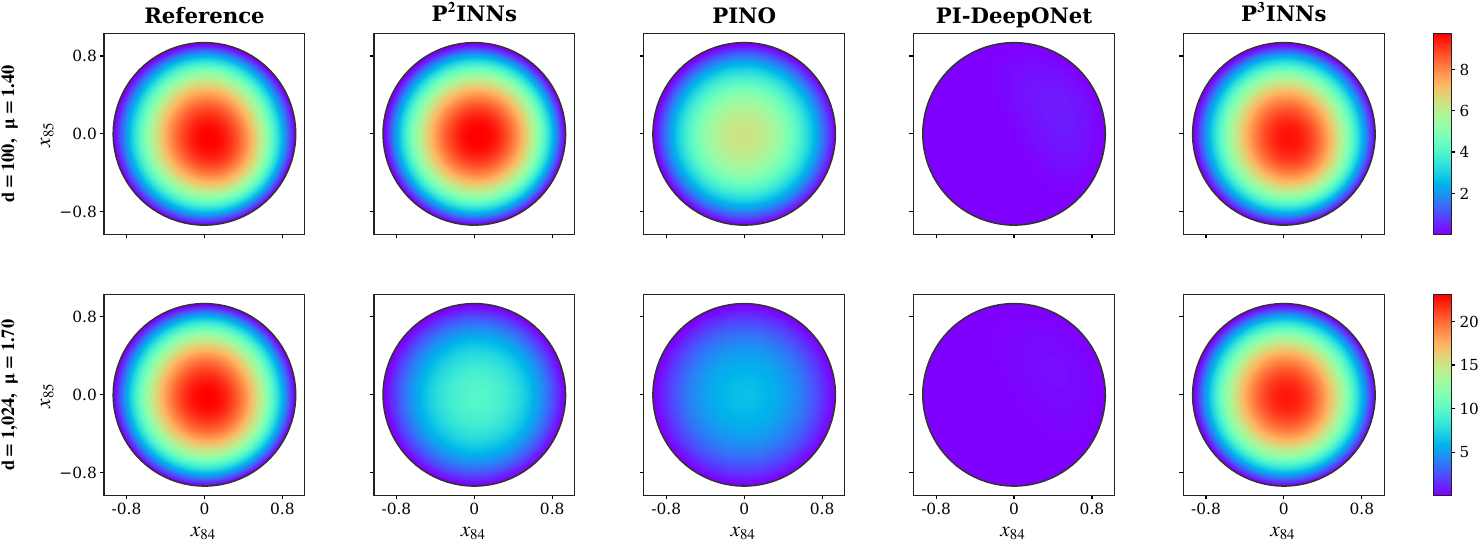}
\caption{Poisson slices in $(x_{84},x_{85})$: in range (top), both extrapolated (bottom); seed 101, $\|x_{-84,85}\|_2=0.35$.}
\label{fig:twobody-spatial-fields}
\end{figure}

\textbf{Parameter sensitivity.} For all three equations, moving the parameter outside the training range raises the error by nearly the same amount at the training and extrapolation dimensions (Table~\ref{tab:joint-method-grid}). The larger state adds little to the error associated with parameter extrapolation in this comparison. The regional means in Fig.~\ref{fig:param-twobody-joint}c appear farther apart because the parameter-only region includes a peak at $d=8$. At this dimension the Poisson reference field is weak: its RMS decreases more than the absolute prediction error, magnifying the relative error.

The diagonal sweep also misses the largest mean Poisson error at $d=1{,}024$. It occurs when $\mu_1$ is highest and $\mu_2$ is lowest (Fig.~\ref{fig:param-twobody-joint}b). The two parameters enter the phase in Eq.~\eqref{eq:param-twobody-joint} asymmetrically. Near the origin, changing $\mu_1$ perturbs the phase to first order in $x_i$, whereas changing $\mu_2$ inside the cosine perturbs it only to second order in $x_{i+1}$. Increasing both parameters together samples only part of the response to parameter variation.

\textbf{Intermediate dimensions.} The earlier 3,000-update models illustrate the risk of evaluating only the largest dimension. Low mean errors at $d=1{,}024$ and $\mu=1.70$ masked failures at the same parameter within the training range. At $d=16$, individual Poisson and sine--Gordon runs exceeded the spatial tolerance. We assess the 6,000-update models in Tables~\ref{tab:param-twobody-joint} and~\ref{tab:joint-method-grid} over the entire diagonal grid. All runs met the spatial criterion on this grid, which differs from the earlier one in both dimensions and parameter combinations.

\textbf{Parameter encoding and readout.} The two ablations in Table~\ref{tab:param-twobody-joint} expose different sources of error. Under uniform-radius sampling, typical components scale as $d^{-1/2}$. A given parameter change perturbs the local phases less as $d$ grows, which helps explain why the Poisson model lacking a parameter encoder remains accurate at the largest reported dimension yet exceeds tolerance elsewhere on the grid. The linear skip serves a different purpose: it carries the sum of the pair contributions. Removing it leads to large errors even at an in-range parameter, where parameter extrapolation cannot explain the loss of accuracy.

\begin{figure}[pos=!htbp,abovecap=2pt]
\centering
\includegraphics[width=0.94\linewidth]{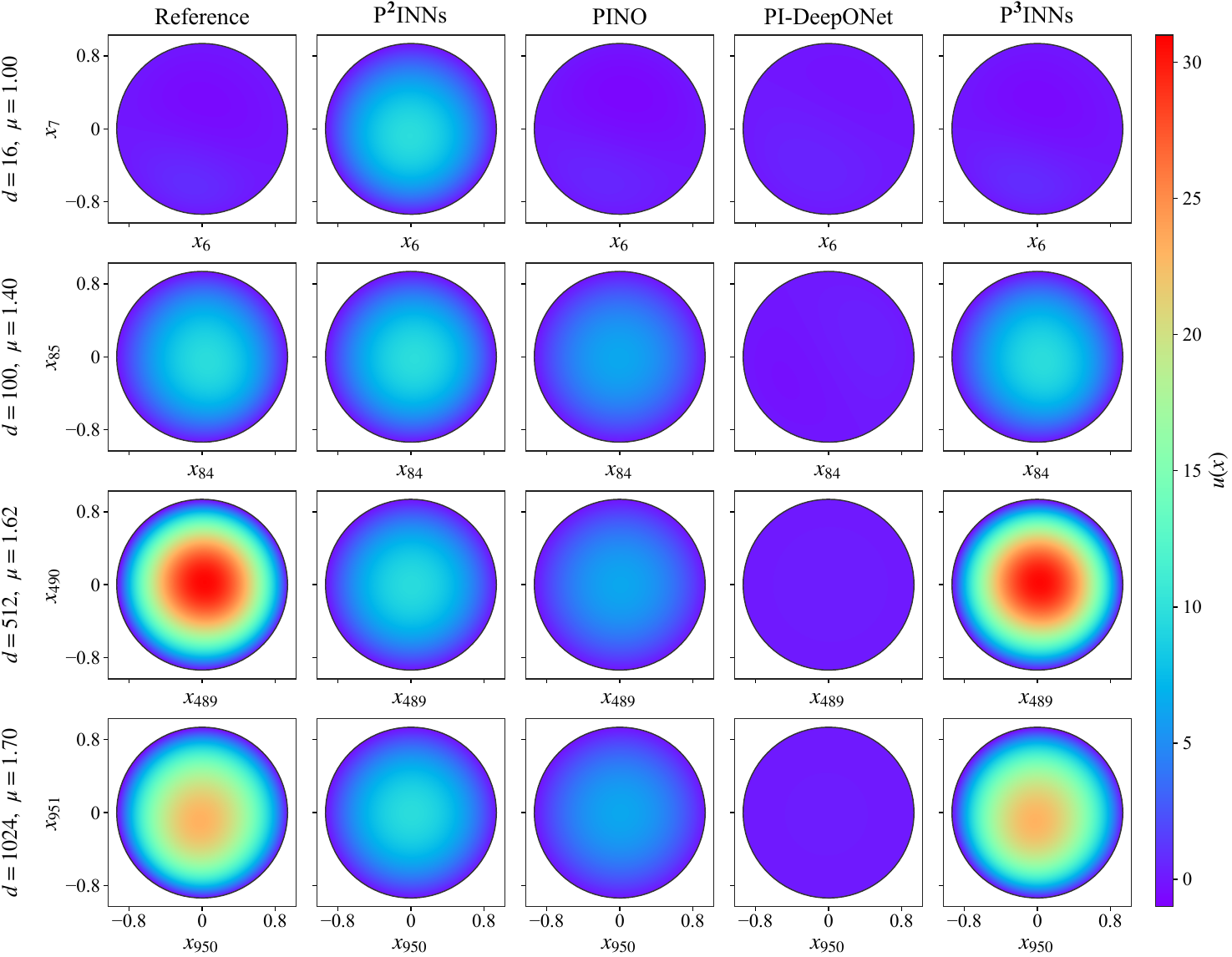}
\caption{Poisson solutions on adjacent-variable slices as $d$ and $\mu$ vary. All panels share one color scale.}
\label{fig:poisson-moving-pair}
\end{figure}

\textbf{Solver comparison.} Figure~\ref{fig:param-twobody-p2inn-style} compares solvers as $d$ and $\mu$ vary together, using five seeds, 3,000 double-precision updates and $K=8+8$ derivative samples per method. Figure~\ref{fig:param-twobody-joint} separates their effects. When the coefficients in Eq.~\eqref{eq:param-twobody-joint} nearly cancel, even a nearly constant prediction can have a small absolute error. Two sets of slices reveal how well the solvers capture spatial variation. On the fixed plane in Fig.~\ref{fig:twobody-spatial-fields}, P$^2$INNs~\citep{cho2024parameterized} and P$^3$INNs both resolve the field at the training dimension, but only P$^3$INNs retain this accuracy as the other pairs and their parameters change. When the slice moves to new components (Fig.~\ref{fig:poisson-moving-pair}), truncation removes both inputs from P$^2$INNs in the last two rows, leaving a nearly uniform prediction. P$^3$INNs capture the rise and fall of the reference peak, whereas PINO~\citep{Li_2024} underestimates the larger peak. Supplementary Table~S22 reports the slice errors, including those of PI-DeepONet~\citep{wang2021pideeponet}.

\begin{figure}[pos=!htbp,abovecap=2pt]
\centering
\includegraphics[width=\linewidth]{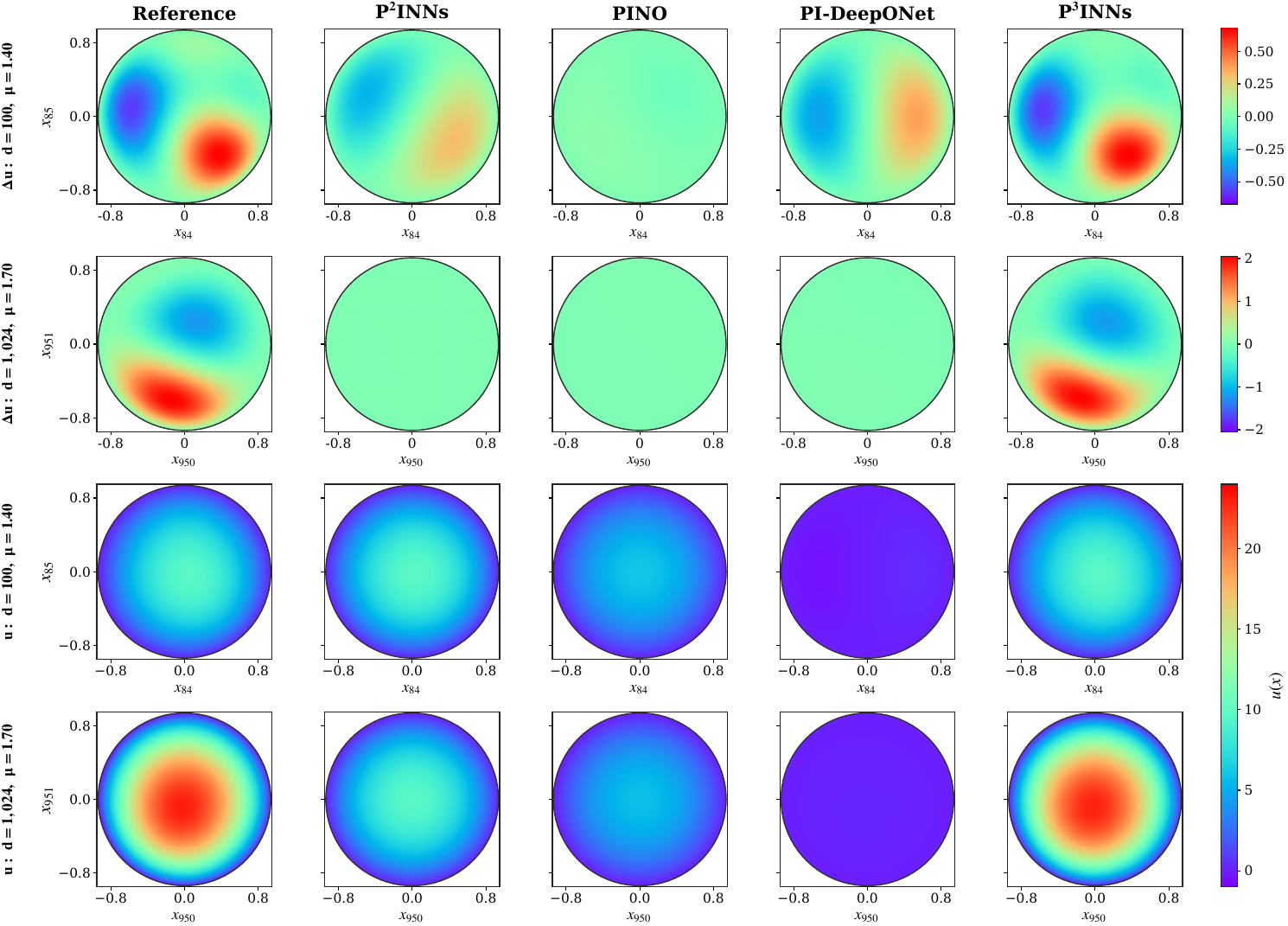}
\caption{Allen--Cahn local response $\Delta u$ (top) and full solution $u$ (bottom) on the same adjacent pairs. Component indices in the plots start at zero.}
\label{fig:ac-pair-collective}
\end{figure}

The dominant radial profile in the Allen--Cahn solution can conceal errors in the local interaction (Fig.~\ref{fig:ac-pair-collective}). We vary one adjacent pair, fix the remaining components at a vector of norm $0.35$ and subtract the least-squares projection of $u$ onto $1-\|x\|_2^2$ over the slice. The remainder $\Delta u$ changes sign and is harder to resolve than the full field. P$^3$INNs recover both lobes even when the dimension and parameter are unseen. All five runs meet the tolerance for both quantities. The supplementary material examines variations involving all components.

\begin{figure}[pos=!htbp,abovecap=2pt]
\centering
\includegraphics[width=\linewidth]{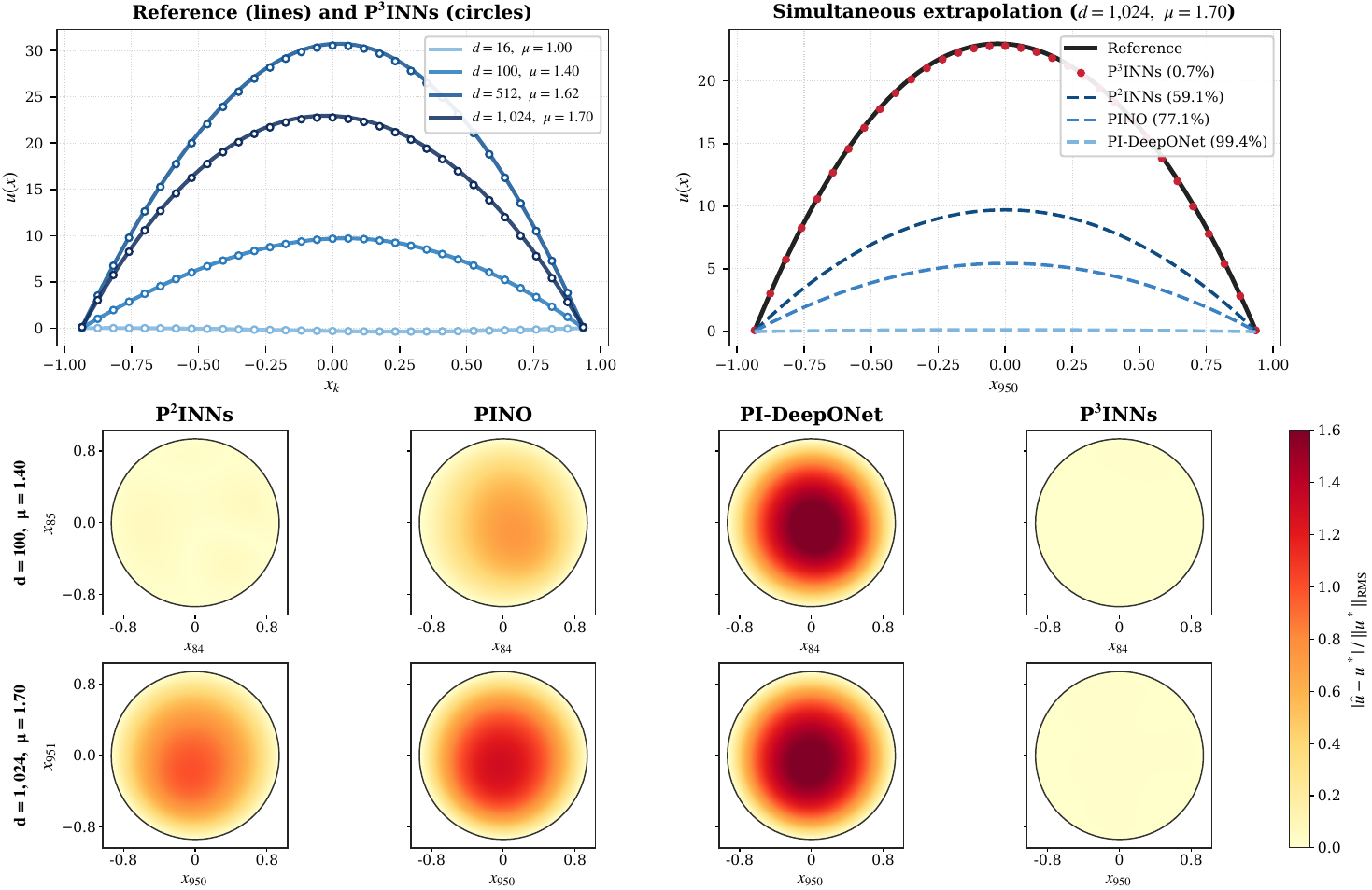}
\caption{Sine--Gordon solution profiles and absolute errors normalized by the reference RMS on all slices.}
\label{fig:sg-profiles-errors}
\end{figure}

For sine--Gordon, the profiles agree most closely near the boundary, where the boundary factor suppresses differences between predictions. The interior provides a sharper test: the baselines underestimate the peak along $x_{950}$, and the error maps show that the discrepancy extends beyond this line (Fig.~\ref{fig:sg-profiles-errors}). P$^3$INNs track the change in peak height across tasks.

\begin{table}[pos=!htbp]
\centering
\small
\caption{Two-body transfer and Poisson ablations over 55 tasks, omitting the encoder or linear skip.}
\label{tab:param-twobody-joint}
\PTableStyle
\begin{tabular*}{\linewidth}{@{\extracolsep{\fill}}llccccc@{}}
\PTableRule
\PTHead \multirow{2}{*}[-2.2pt]{\textbf{Test set}}&\PTHead \multirow{2}{*}[-2.2pt]{\textbf{Metric}}&\multicolumn{3}{c}{\PTHead \textbf{Poisson}}&\PTHead \textbf{Allen--Cahn}&\PTHead \textbf{Sine--Gordon}\\
\cmidrule(lr){3-5}\cmidrule(lr){6-6}\cmidrule(l){7-7}
&&\PTHead No $E_\mu$&\PTHead No skip&\PTHead Full&\PTHead Full&\PTHead Full\\
\midrule
\multirow{2}{*}{All 55 tasks}&Max. raw&0.2787&0.8254&\textbf{0.0438}&0.0435&0.0441\\
&Max. $U_t$&0.2874&0.8385&\textbf{0.0443}&0.0427&0.0442\\
\midrule
\multirow{4}{*}{$d=1{,}024$}&Mean, $\mu=0.45$&0.0147&0.7697&\textbf{0.0023}&0.0025&0.0025\\
&Mean, $\mu=1.00$&0.0136&0.7657&\textbf{0.0028}&0.0015&0.0023\\
&Mean, $\mu=1.70$&0.0146&0.7662&\textbf{0.0052}&0.0054&0.0060\\
&$U_t$, $\mu=1.70$&0.0295&0.7872&\textbf{0.0111}&0.0093&0.0122\\
\PTableRule
\end{tabular*}
\end{table}

Table~\ref{tab:joint-method-grid} compares full-state errors at the four combinations of dimension and parameter. The three baselines receive $(x,\bm\mu)$, whereas P$^3$INNs also receive the parameter $c_i$ of the local interactions. To separate the contribution of this information from that of the architecture, we vary access to $c_i$ in Table~\ref{tab:new-abl}.

\begin{table}[pos=!htbp]
\centering
\caption{Mean relative RMS errors for extrapolation in $d$, $\mu_1=\mu_2=\mu$, or both (P$^2$INNs, PINO, PI-DeepONet, P$^3$INNs).}
\label{tab:joint-method-grid}
\PTableStyle
\begin{tabular*}{\linewidth}{@{\extracolsep{\fill}}lccccccc@{}}
\PTableRule
\PTHead \textbf{Equation}&\PTHead $d$&\PTHead $\mu$&\PTHead \textbf{Setting}&\PTHead \textbf{P$^2$INNs}&\PTHead \textbf{PINO}&\PTHead \textbf{PI-DeepONet}&\PTHead \textbf{P$^3$INNs}\\
\midrule
\multirow{4}{*}{\textbf{Poisson}}&\multirow{2}{*}{100}&1.00&In-range&0.0044&0.3826&0.9836&\textbf{0.0021}\\
&&1.70&Parameter&0.0158&0.3984&0.9837&\textbf{0.0062}\\
\cmidrule{2-8}
&\multirow{2}{*}{1,024}&1.00&Dimension&0.5789&0.7424&0.9931&\textbf{0.0028}\\
&&1.70&Both&0.5788&0.7495&0.9932&\textbf{0.0052}\\
\midrule
\multirow{4}{*}{\textbf{Allen--Cahn}}&\multirow{2}{*}{100}&1.00&In-range&0.0045&0.3822&0.9845&\textbf{0.0014}\\
&&1.70&Parameter&0.0161&0.4168&0.9851&\textbf{0.0057}\\
\cmidrule{2-8}
&\multirow{2}{*}{1,024}&1.00&Dimension&0.5789&0.7417&0.9936&\textbf{0.0015}\\
&&1.70&Both&0.5788&0.7567&0.9939&\textbf{0.0054}\\
\midrule
\multirow{4}{*}{\textbf{Sine--Gordon}}&\multirow{2}{*}{100}&1.00&In-range&0.0043&0.3772&0.9839&\textbf{0.0020}\\
&&1.70&Parameter&0.0157&0.3832&0.9850&\textbf{0.0066}\\
\cmidrule{2-8}
&\multirow{2}{*}{1,024}&1.00&Dimension&0.5789&0.7401&0.9933&\textbf{0.0023}\\
&&1.70&Both&0.5789&0.7431&0.9938&\textbf{0.0060}\\
\PTableRule
\end{tabular*}
\end{table}

\begin{figure}[pos=!htbp,abovecap=0pt]
\centering
\includegraphics[width=\linewidth]{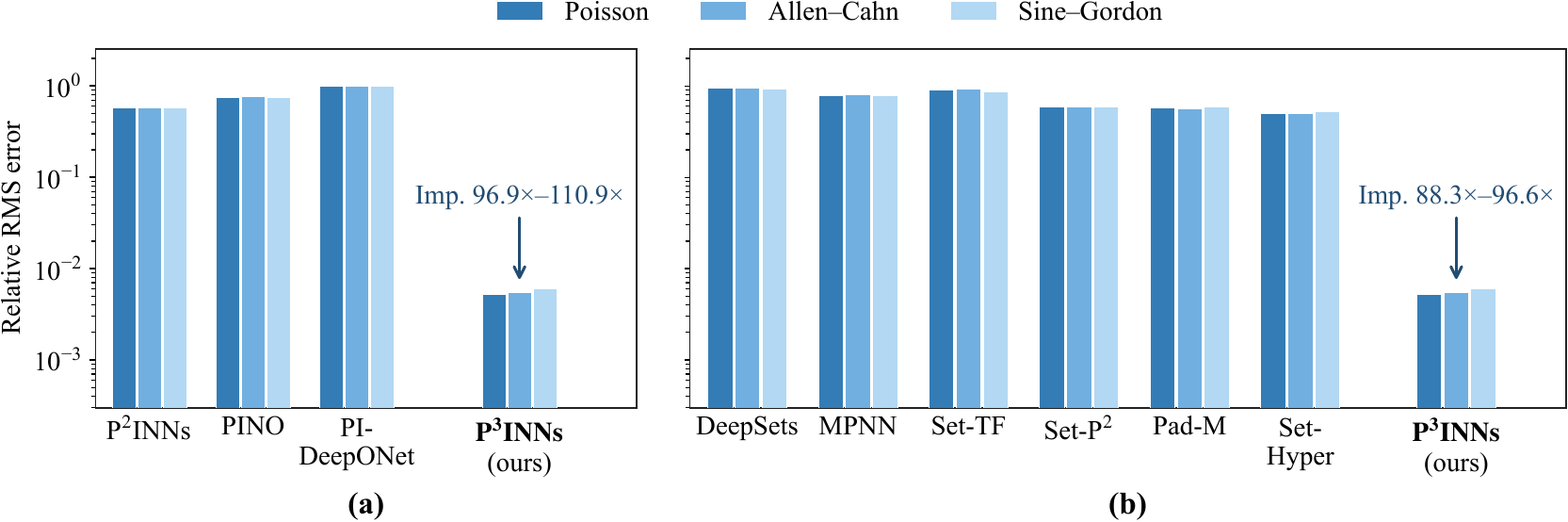}
\caption{Mean relative RMS errors over five runs at $(d,\mu)=(1{,}024,1.70)$: (a) fixed-width and operator models; (b) variable-size models. Imp. compares P$^3$INNs with the best baseline per equation.}
\label{fig:joint-bar-summary}
\end{figure}

The advantage of P$^3$INNs persists when the baselines receive the same local information and can process variable-size inputs (Fig.~\ref{fig:joint-bar-summary}). This comparison narrows the explanation for the gap in Table~\ref{tab:joint-method-grid}: access to the local coefficients alone is insufficient. Tables~\ref{tab:new-mean}--\ref{tab:new-sd} separate the effects of changing the dimension and the parameters.

\textbf{High-dimensional transfer.} To test whether the weak dependence on $d$ persists beyond the original grid, we froze all 15 models in Table~\ref{tab:param-twobody-joint}. We used the first 2,047 draws from seed 42 and appended standard normal draws from seed 43. For $\mu_1=\mu_2=\mu$, we used 128 points through $d=262{,}144$ and 64 at the two largest dimensions. Chunked double-precision inference used at most 2,735~MiB and agreed with direct evaluation to within $3.55\times10^{-15}$ at $d=1{,}024$.

Extending the dimension sweep reinforces the distinction between system size and parameter sensitivity (Table~\ref{tab:param-twobody-extreme-2m}). At fixed $\mu$, errors remain nearly constant even where cancellation weakens the reference field. Increasing $d$ adds more instances of the same local interaction, whereas extrapolating $\mu$ changes the response of the pairs themselves. Errors rise on either side of the training interval, but all 735 individual errors and the upper confidence limits for the means remain below tolerance. The largest upper limit is $0.0388$.

\begin{table}[pos=!htbp]
\centering
\caption{Mean relative RMS errors over five runs for the two-body equations at $d$ up to $2{,}097{,}152$ under parameters $\mu\in[0.25,3.00]$.}
\label{tab:param-twobody-extreme-2m}
\PTableStyle
\begin{tabular*}{\linewidth}{@{\extracolsep{\fill}}cccccccc@{}}
\PTableRule
\PTHead \multirow{2}{*}[-2.2pt]{$d$} & \multicolumn{2}{c}{\PTHead \textbf{Below range}}&\PTHead \textbf{In range}&\multicolumn{4}{c}{\PTHead \textbf{Above range}}\\
\cmidrule(lr){2-3}\cmidrule(lr){4-4}\cmidrule(l){5-8}
& \PTHead $\mu=0.25$ & \PTHead $0.45$ & \PTHead $1.00$ & \PTHead $1.70$ & \PTHead $2.00$ & \PTHead $2.50$ & \PTHead $3.00$\\
\midrule
\multicolumn{8}{l}{\textbf{Poisson}} \\
$1{,}024$      & 0.0044 & 0.0023 & 0.0028 & 0.0052 & 0.0102 & 0.0173 & 0.0223 \\
$4{,}096$      & 0.0042 & 0.0022 & 0.0030 & 0.0049 & 0.0098 & 0.0169 & 0.0218 \\
$16{,}384$     & 0.0041 & 0.0021 & 0.0032 & 0.0047 & 0.0096 & 0.0167 & 0.0216 \\
$65{,}536$     & 0.0040 & 0.0020 & 0.0033 & 0.0047 & 0.0094 & 0.0165 & 0.0215 \\
$262{,}144$    & 0.0041 & 0.0021 & 0.0034 & 0.0047 & 0.0093 & 0.0164 & 0.0213 \\
$1{,}048{,}576$& 0.0039 & 0.0020 & 0.0035 & 0.0046 & 0.0092 & 0.0162 & 0.0212 \\
$2{,}097{,}152$& 0.0039 & 0.0020 & 0.0035 & 0.0046 & 0.0091 & 0.0162 & 0.0211 \\
\midrule
\multicolumn{8}{l}{\textbf{Allen--Cahn}} \\
$1{,}024$      & 0.0049 & 0.0025 & 0.0015 & 0.0054 & 0.0100 & 0.0165 & 0.0212 \\
$4{,}096$      & 0.0048 & 0.0024 & 0.0016 & 0.0053 & 0.0098 & 0.0163 & 0.0209 \\
$16{,}384$     & 0.0047 & 0.0024 & 0.0016 & 0.0053 & 0.0098 & 0.0163 & 0.0210 \\
$65{,}536$     & 0.0047 & 0.0023 & 0.0017 & 0.0052 & 0.0098 & 0.0163 & 0.0209 \\
$262{,}144$    & 0.0049 & 0.0024 & 0.0017 & 0.0053 & 0.0098 & 0.0163 & 0.0209 \\
$1{,}048{,}576$& 0.0046 & 0.0023 & 0.0017 & 0.0052 & 0.0097 & 0.0162 & 0.0209 \\
$2{,}097{,}152$& 0.0046 & 0.0022 & 0.0017 & 0.0052 & 0.0097 & 0.0162 & 0.0208 \\
\midrule
\multicolumn{8}{l}{\textbf{Sine--Gordon}} \\
$1{,}024$      & 0.0052 & 0.0025 & 0.0023 & 0.0060 & 0.0109 & 0.0178 & 0.0225 \\
$4{,}096$      & 0.0050 & 0.0024 & 0.0024 & 0.0057 & 0.0107 & 0.0175 & 0.0222 \\
$16{,}384$     & 0.0049 & 0.0023 & 0.0024 & 0.0057 & 0.0106 & 0.0175 & 0.0222 \\
$65{,}536$     & 0.0047 & 0.0022 & 0.0024 & 0.0056 & 0.0105 & 0.0174 & 0.0221 \\
$262{,}144$    & 0.0049 & 0.0023 & 0.0024 & 0.0056 & 0.0105 & 0.0174 & 0.0220 \\
$1{,}048{,}576$& 0.0046 & 0.0022 & 0.0025 & 0.0055 & 0.0104 & 0.0173 & 0.0220 \\
$2{,}097{,}152$& 0.0046 & 0.0022 & 0.0025 & 0.0055 & 0.0104 & 0.0173 & 0.0219 \\
\PTableRule
\end{tabular*}
\end{table}

\subsection{Transfer across PDE families}
\label{sec:param-crossdim-summary}

The adjacent-pair experiments keep the local interaction law fixed as the system grows. We now consider families in which increasing $d$ changes a collective variable, the number of distinct pairs, or the size of a coupled dynamical system. Table~\ref{tab:arch_specializations} shows how the tokens represent these interactions. Table~\ref{tab:main_param_crossdim_summary} compares transfer within a given family, with one set of weights per initialization shared across the tasks of that family.

\textbf{Uncertainty estimates.} For a given task and training run, let $\mathbf r=\hat{\mathbf u}-\mathbf u^{\rm ref}$ on $n_e$ evaluation states. We assess how $e_{\rm rel}=\|\mathbf r\|_2/\|\mathbf u^{\rm ref}\|_2$ varies with the evaluation sample, the simulated oscillator reference and the training initialization, respectively:
\begin{equation}
\label{eq:uncertainty_gates}
\begin{aligned}
 U_B &= Q_{0.95}\!\left(\left\{\frac{\|\mathbf r_{\mathcal B_b}\|_2}{\|\mathbf u^{\rm ref}_{\mathcal B_b}\|_2}\right\}_{b=1}^{B}\right),\qquad
 U_{\rm MC} = \frac{\|\mathbf r\|_2+\delta}{\|\mathbf u^{\rm ref}\|_2-\delta}, \\
 U_t &= \bar e + t_{0.975,\,n_s-1}\,\frac{s_e}{\sqrt{n_s}},
\end{aligned}
\end{equation}
where $U_B$ is the 95th percentile of $B=4{,}096$ paired bootstrap errors. A paired resample $\mathcal B_b$ uses the same state indices, including repeats, in both norms. For oscillators, $U_{\rm MC}$ accounts for reference uncertainty through $\delta=q\|\mathbf s_{\rm MC}\|_2<\|\mathbf u^{\rm ref}\|_2$, with Monte Carlo standard errors $\mathbf s_{\rm MC}$ and two-sided Bonferroni factor $q=\Phi^{-1}(1-0.05/(2Mn_e))$ across $M$ cells with $n_e$ states per cell.

Across $n_s$ independent runs, $U_t$ is the upper endpoint of the two-sided 95\% Student-$t$ interval for the cellwise mean error, with sample mean $\bar e$, sample standard deviation $s_e$ and $t_{0.975,4}=2.7764$ for five runs. Although $U_t$ stayed below $0.1$, two individual runs exceeded this threshold: $U_B$ for three-body seed 434 at $d=9$, and both $U_B$ and $U_{\rm MC}$ for oscillator seed 345 at $(N,k,t)=(64,1.4,0)$.

Odd projection for the three-body problem and a stiffness secant for the oscillator corrected the two exceedances on the samples used to choose these rules. On fresh samples, the uncorrected predictions from the original checkpoints met the same criteria (see the supplementary analysis of coupled oscillators and three-body transfer). The additional benefit of correction on fresh samples remains uncertain. Replacing group position features with shift-invariant periodic tokens reduced the worst three-body error by more than a factor of three. The uncorrected predictions met the criteria in all 225 cells over five seeds and 12{,}000 updates.

Table~\ref{tab:main_param_crossdim_summary} counts cells with $e_{\rm rel}$ and $U_B$ below $0.1$ in each run and, for oscillators, $U_{\rm MC}<0.1$. The factor $\times$ is the ratio of the largest test dimension to the largest training dimension. For oscillators, the table lists $N$ rather than the state dimension $2N$. The two-body results cover a subset of Table~\ref{tab:param-twobody-extreme-2m}. The extreme scan excludes $d=262{,}144$ and $\mu>2$.

\begin{table}[pos=!htbp]
\centering
\caption{Largest relative RMS means and upper confidence limits across 15 equation families.}
\label{tab:main_param_crossdim_summary}
\PTableStyle
\setlength{\tabcolsep}{1pt}
\begin{tabular*}{\linewidth}{@{\extracolsep{\fill}}lcccccc@{}}
\PTableRule
\PTHead \multirow{2}{*}[-2.2pt]{\textbf{Family or model}} & \multicolumn{3}{c}{\PTHead \textbf{Dimension}} & \PTHead \multirow{2}{*}[-2.2pt]{\textbf{Setting}} & \multicolumn{2}{c}{\PTHead \textbf{Relative RMS}}\\
\cmidrule(lr){2-4}\cmidrule(l){6-7}
& \PTHead \textbf{Train} & \PTHead \textbf{Test} & \PTHead $\boldsymbol{\times}$ & & \PTHead \textbf{Mean} & \PTHead $\boldsymbol{U_t}$\\
\midrule
\multicolumn{7}{@{}l}{\textbf{Two-body equations (1--3)}}\\
Fixed parameters & $2$--$100$ & $2$--$256$ & $2.6$ & Poisson / AC / SG & $0.0248$ & $0.0606$\\
Parameterized (1--3p) & \multirow{2}{*}{$4$--$100$} & $4$--$1024$ & $10.2$ & $\mu_{1,2}\in[0.6,1.4]\to[0.45,1.70]$ & $0.0393$ & $0.0443$\\
Extreme scan & & $1\text{k}$--$2\text{M}$ & $20{,}971$ & $\mu\in[0.25,2.00]$ & $0.0109$ & $0.0199$\\
\midrule
\textbf{Parametric HJB (4)} & $9$--$256$ & $9$--$256$ & --- & $\mu\in\{0.75,1,1.25\}$ & $0.0110$ & $0.0197$\\
\midrule
\multicolumn{7}{@{}l}{\textbf{Three-body equation (5, shift-invariant v2)}}\\
Original & \multirow{4}{*}{$9$--$256$} & \multirow{4}{*}{$9$--$384$} & \multirow{4}{*}{$1.5$} & \multirow{2}{*}{64-vector bank $\to$ fresh} & $0.0230$ & $0.0263$\\
Odd projection & & & & & $0.0213$ & $0.0233$\\
\cmidrule(lr){1-1}\cmidrule(l){5-7}
Original & & & & \multirow{2}{*}{New draws} & $0.0121$ & $0.0148$\\
Odd projection & & & & & $0.0104$ & $0.0116$\\
\midrule
\multicolumn{7}{@{}l}{\textbf{Periodic equations (6--9)}}\\
Moment (6) & \multirow{2}{*}{$\{16,64,256\}$} & \multirow{2}{*}{$16$--$1024$} & \multirow{2}{*}{$4$} & \multirow{2}{*}{$\mu\in\{0.6,1,1.4\}\to1.6$} & $0.0438$ & $0.0598$\\
Pair (7) & & & & & $0.0435$ & $0.0723$\\
\cmidrule(lr){1-7}
CLT-scaled unary (8) & \multirow{2}{*}{$16$--$256$} & $16$--$512$ & $2$ & $\mu\in[0.7,1.3]\to1.45$ & $0.0487$ & $0.0799$\\
Mixed-derivative pair (9) & & $16$--$448$ & $1.75$ & $\mu\in[0.7,1.3]\to1.40$ & $0.0389$ & $0.0456$\\
\midrule
\multicolumn{7}{@{}l}{\textbf{Oscillator BK equation (10)}}\\
Original & \multirow{4}{*}{$N=4$--$32$} & \multirow{4}{*}{$4$--$64$} & \multirow{4}{*}{---} & \multirow{2}{*}{$k\in[0.8,1.2]\to1.4$} & $0.0602$ & $0.0838$\\
Logit secant & & & & & $0.0602$ & $0.0741$\\
\cmidrule(lr){1-1}\cmidrule(l){5-7}
Original & & & & \multirow{2}{*}{New states + MC} & $0.0408$ & $0.0719$\\
Logit secant & & & & & $0.0387$& $0.0529$\\
\midrule
\multicolumn{7}{@{}l}{\textbf{TR-5 equations (11--15)}}\\
HDConv (11) & \multirow{4}{*}{$16$--$256$} & $41,\,256$ & --- & $\beta\in\{1,10.5,20\}$ & $0.0018$ & $0.0035$\\
HDReac (12) & & \multirow{3}{*}{$16$--$65{,}536$} & \multirow{3}{*}{$256$} & $\rho\in[1,5]\to7$ & $0.00077$ & $0.0011$\\
HDCD (13) & & & & $(\beta,\nu)\to(30,0.32)$ & $0.0207$ & $0.0382$\\
HDRD/CDR (14--15) & & & & Both $(0.32,7)/(2,0.4,2)$ & $0.00497$ & $0.0061$\\
\PTableRule
\end{tabular*}
\end{table}

\begin{table}[pos=!htbp]
\centering
\caption{State representations for the 16 equation families: local component features, pooling statistics and dimension readouts.}
\label{tab:arch_specializations}
\PTableStyle
\begin{tabular*}{\linewidth}{@{\extracolsep{\fill}}lll@{}}
\PTableRule
\PTHead \textbf{Family (ID)} & \PTHead \textbf{State input} & \PTHead \textbf{Aggregation}\\
\midrule
Two-body (1--3) & Adjacent pairs & Mean, variance, weighted sum\\
HJB and three-body (4--5) & Pairs or triplets & Mean, variance, weighted sum\\
\midrule
Periodic (6--7) & $(\sin x_i,\cos x_i)$ & CLT or U-statistic\\
Unary and mixed (8--9) & $(\sin x_i,\cos x_i,a_i)$ & CLT or kernel\\
\midrule
Oscillator (10) & $(q_i,p_i)$ & Mean, variance, RMS\\
TR-5 (11--15) & $(x_i,\sin,\cos,\tanh)$ & Gauss--Hermite CLT\\
DI-HDCD-2M (16) & $(x_i,\sin,\cos,\tanh)$ & Chunked CLT\\
\PTableRule
\end{tabular*}
\end{table}

\begin{figure}[pos=!htbp,abovecap=0pt]
\centering
\includegraphics[width=0.9\linewidth]{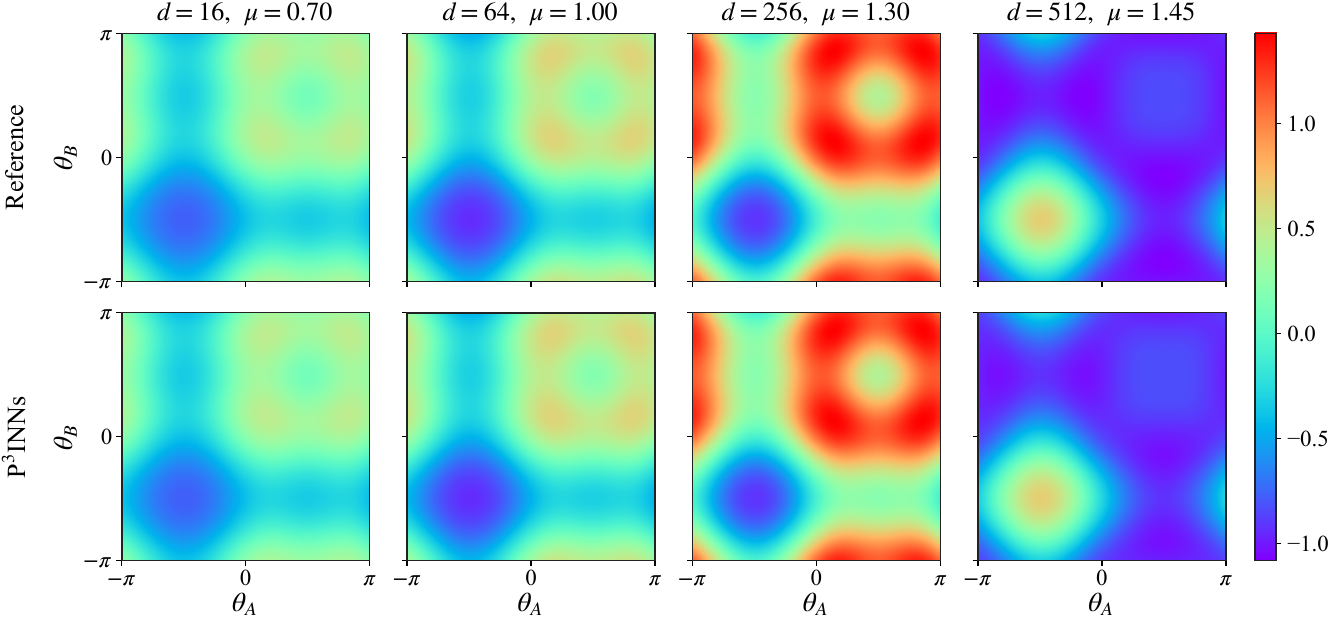}
\caption{Periodic solutions with unary terms across physical parameters and dimensions.}
\label{fig:periodic-group-fields}
\end{figure}

\begin{figure}[pos=!htbp,abovecap=0pt]
\centering
\includegraphics[width=0.9\linewidth]{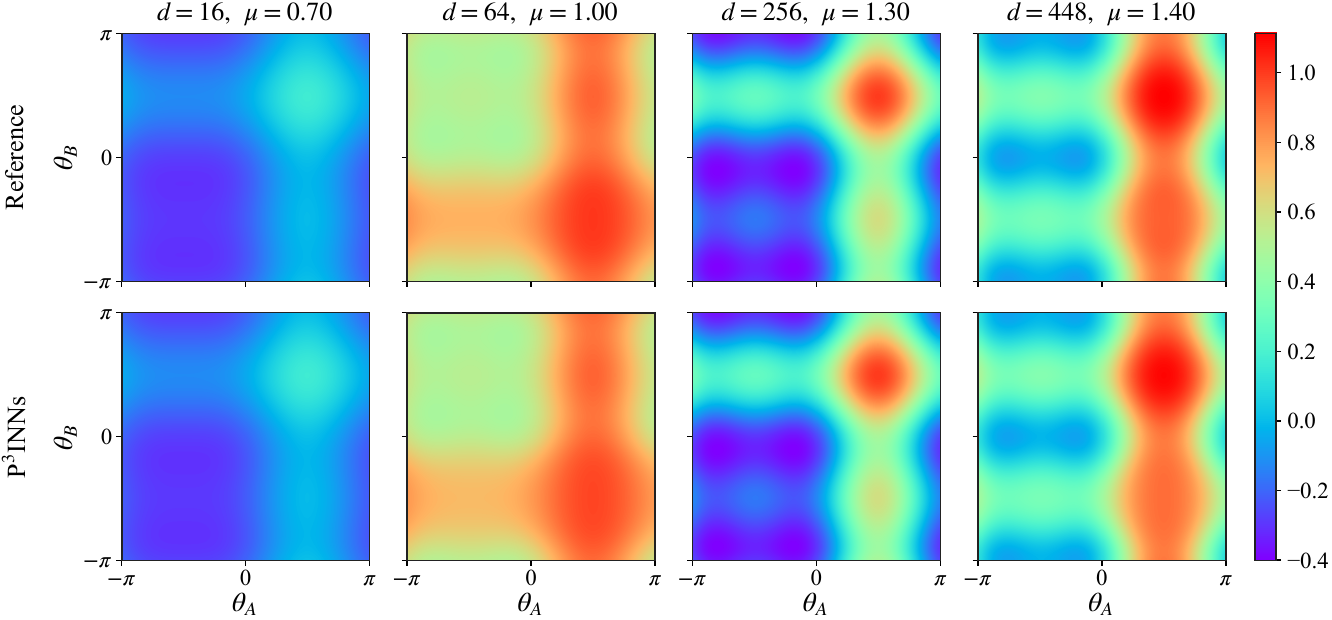}
\caption{Periodic solutions with pair interactions across physical parameters and dimensions.}
\label{fig:periodic-pair-fields}
\end{figure}

\textbf{Solution profiles.} For the periodic unary and mixed-derivative equations (families 8 and 9 in Table~\ref{tab:main_param_crossdim_summary}), we vary two groups of components at angles $\theta_A$ and $\theta_B$ and fix the remaining components. We assign approximately $0.55\sqrt{d}$ components per group so that both contributions remain visible after normalization by $\sqrt{d}$. Under simultaneous extrapolation, P$^3$INNs capture the shift in the reference peak from two negative angles in the unary case (last column of Fig.~\ref{fig:periodic-group-fields}) to two positive angles with pair interactions (Fig.~\ref{fig:periodic-pair-fields}). Color scales differ.

\subsection{High-dimensional convection--diffusion}
\label{sec:beyond-1m-set-sdgd}

In the two-body equations, individual components shrink as $d$ increases under uniform-radius sampling. For convection--diffusion (\texttt{DI-HDCD-2M}), we instead keep the distribution of the collective variable fixed. This isolates the need to recover a dimension-dependent amplitude from the need to predict transport and diffusion:
\begin{equation}
\label{eq:di-hdcd-2m}
\partial_t u + \beta\,\mathscr{D}_d u - \nu\,\Delta u = 0, \qquad
u^*(x,t;d,\beta,\nu)=A(d)\,e^{-\nu t}\sin(r_d-\beta t), \qquad
A(d)=1 + 2d^{-1/2} + (1+\log_{10}d)^{-1},
\end{equation}
where $r_d=d^{-1/2}\sum_{i=1}^d x_i$, $\mathscr{D}_d=d^{-1/2}\sum_{i=1}^d\partial_{x_i}$, and $\Delta=\sum_{i=1}^d\partial_{x_i x_i}$. Under standard Gaussian sampling, $r_d$ is standard normal for every $d$. Its distribution gives no indication of the amplitude $A(d)$. The network pools $(x_i,\sin x_i,\cos x_i,\tanh x_i)$ through centered Gauss--Hermite statistics and encodes $d$ separately as $\mathbf{e}_d=(d^{-1/2}, d^{-1}, (1+\log_{10}d)^{-1})$. Neither $r_d$ nor the analytic phase is an input. We impose $u(x,0;d)=A(d)\sin(r_d)$ via a penalty.

We estimate $\mathscr{D}_d u$ and $\Delta u$ by differentiating with respect to randomly sampled components in $I\subset\{1,\dots,d\}$, $K=4$ per subset. Two independent draws ($I_1\perp I_2$) give $8$ sampled indices per update, counting overlaps. The $O(K)$ count refers to the sampled derivatives. The parameter gradient $\nabla_\theta$ of the sampled loss includes all $d$ components.

We train at $d_{\rm train}\in\{16,64,256,1{,}024,4{,}096\}$ with $\beta\sim\mathcal{U}[1,20]$, $\nu\sim\mathcal{U}[0.08,0.24]$, and $t\in[0,1]$. An interior collocation batch splits 50:50 between standard Gaussian draws $x\sim\mathcal{N}(0,I_d),\,t\sim\mathcal{U}[0,1]$ and characteristic-shifted diffusive states along the advection--diffusion flow. We weight the residual and initial condition at $t=0$ equally in $\mathcal L=\mathcal L_{\rm PDE}+\mathcal L_{\rm IC}$, using $\frac12\mathrm{MSE}$ for both terms. Training runs for $20{,}000$ Adam updates in \texttt{float64} with a cosine learning-rate schedule from $10^{-3}$ to $10^{-5}$, a gradient-norm clip of $5.0$, and batch size $32$ for $d\le1{,}024$ and $16$ at $d=4{,}096$.

We evaluate the same five parameter pairs at all 14 dimensions, under $x\sim\mathcal N(0,I_d)$ and $t\sim\mathcal U[0,1]$, with 512 states per case through $d=65{,}536$ and 256 thereafter. Besides the five training dimensions, the set includes four intermediate dimensions and five beyond the training maximum, up to $d=2{,}097{,}152$. Two pairs lie within the training ranges. Starting from $(10.5,0.16)$, we increase $\beta$ to 30, $\nu$ to 0.32, or both. This design separates the effect of increasing dimension from the effects of faster transport and stronger diffusion. Processing 65,536 components at a time keeps inference memory below 300~MiB at the largest dimension.

\begin{figure}[pos=!htbp,abovecap=2pt]
\centering
\includegraphics[width=\linewidth]{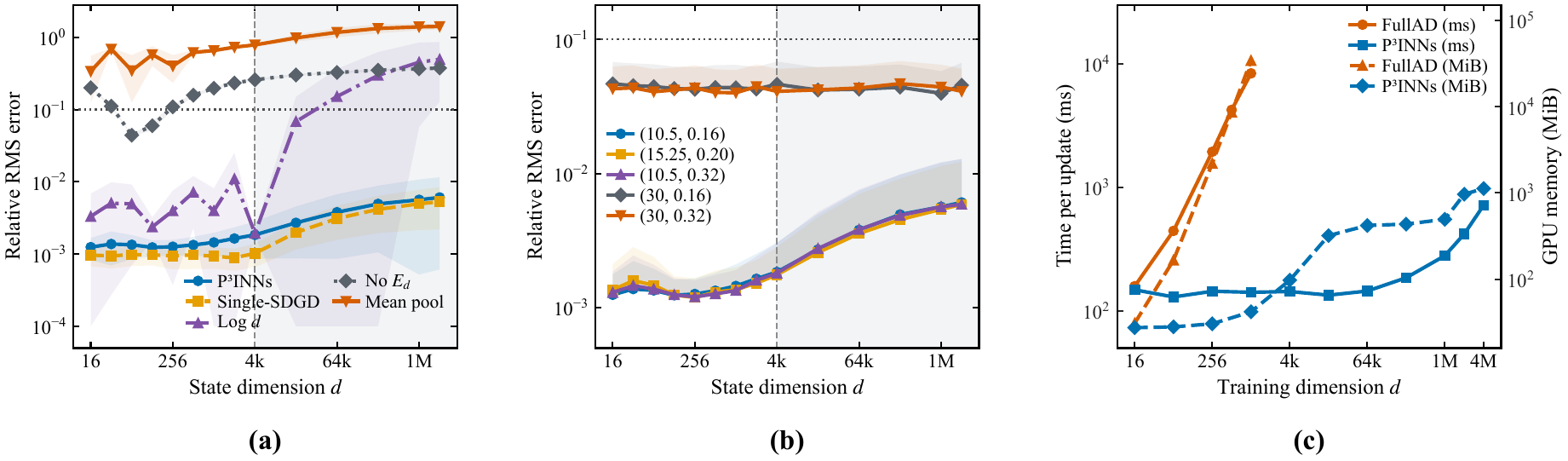}
\caption{Convection--diffusion: (a) mean $\pm$ s.d. at $(\beta,\nu)=(10.5,0.16)$, (b) bands from the mean to $U_t$ by parameter pair and (c) update time and GPU memory. Gray shading marks dimension extrapolation.}
\label{fig:di_hdcd_2m_scaling}
\end{figure}

At fixed parameters, the error varies gradually with $d$. Increasing $\beta$, by contrast, separates the error curves even at training dimensions (Fig.~\ref{fig:di_hdcd_2m_scaling}b). In Eq.~\eqref{eq:di-hdcd-2m}, an error in transport speed accumulates as a phase shift over time, whereas diffusion attenuates the wave. The individual errors, spatial bounds and upper endpoints for the seed means remain below tolerance even when $d$, $\beta$ and $\nu$ all exceed their training ranges.

\textbf{Pooling and dimension encoding.} Mean pooling gives large errors even at training dimensions. Under Gaussian sampling, the standard deviation of $\bar x$ falls as $d^{-1/2}$, while the wave depends on $r_d=\sqrt d\,\bar x$, whose variance is one; rescaling the mean restores the fluctuation scale (Fig.~\ref{fig:di_hdcd_2m_scaling}a and Table~\ref{tab:di_hdcd_2m_ablations}). Predicting the amplitude $A(d)$ still requires dimension information, and unbounded polynomials in $\log_{10}d$ underperform bounded features at a million dimensions.

\textbf{Residual sampling.} Independent draws remove gradient bias by Theorem~\ref{thm:double_sampling}, but the benefit depends on sampling variability. At a budget of eight indices, a single draw gives a slightly lower mean error than two draws of four. Both meet the raw tolerance. The smaller maximum $U_t$ for double sampling should be interpreted in light of different sample sizes: five seeds for the full model and three for the controls. In a separate ten-seed unary experiment with higher residual variance, the geometric error ratio for double versus single sampling was $0.759$, with a 95\% interval of $[0.616,0.935]$.

\begin{table}[pos=!htbp]
\centering
\caption{Convection--diffusion ablations at a fixed budget for $(\beta,\nu)=(10.5,0.16)$ and $(30,0.32)$; bold marks the best per row.}
\label{tab:di_hdcd_2m_ablations}
\PTableStyle
\begin{tabular*}{\linewidth}{@{\extracolsep{\fill}}lclccc|cc@{}}
\PTableRule
\PTHead \multirow{2}{*}[-8.2pt]{$(\beta,\nu)$} & \PTHead \multirow{2}{*}[-8.2pt]{$d$} & \PTHead \multirow{2}{*}[-8.2pt]{\textbf{Metric}} &  \multicolumn{3}{c|}{\PTHead \textbf{Architecture ablations}} & \multicolumn{2}{c@{}}{\PTHead \textbf{P$^3$INN variants}}\\
\cmidrule(lr){4-6}\cmidrule(l){7-8}
&&&\PTHead \makecell{\textbf{Unbounded}\\$\log d$}&\PTHead \textbf{No $E_d$}&\PTHead \makecell{\textbf{Mean}\\\textbf{pooling}}&\PTHead \makecell{\textbf{P$^3$INN}\\\textbf{(1-draw)}}&\PTHead \makecell{\textbf{P$^3$INN}\\\textbf{(2-draw)}}\\
\midrule
\multicolumn{3}{@{}l}{Independent runs}&3&3&3&3&5\\
\midrule
\multicolumn{8}{@{}l}{\textit{Relative RMS error by parameter pair and dimension}}\\
\multirow{6}{*}{$(10.5,0.16)$}&Seen&Mean&$0.0036$&$0.1622$&$0.5069$&$\mathbf{0.0010}$&$0.0014$\\
&Interp.&Mean&$0.0064$&$0.1407$&$0.6550$&$\mathbf{0.0009}$&$0.0014$\\
\cmidrule{2-8}
&\multirow{2}{*}{1M}&Mean&0.4528&0.3668&1.4004&$\mathbf{0.0050}$&0.0056\\
&&S.d.&0.3951&0.0094&0.1496&\textbf{0.0028}&0.0051\\
\cmidrule{2-8}
&\multirow{2}{*}{2M}&Mean&0.4962&0.3764&1.4180&$\mathbf{0.0053}$&0.0061\\
&&S.d.&0.3668&0.0099&0.1208&\textbf{0.0031}&0.0055\\
\midrule
\multirow{4}{*}{$(30,0.32)$}&\multirow{2}{*}{1M}&Mean&0.4667&0.3715&1.2106&$\mathbf{0.0368}$&0.0441\\
&&S.d.&0.3859&0.0088&0.0582&0.0184&\textbf{0.0166}\\
\cmidrule{2-8}
&\multirow{2}{*}{2M}&Mean&0.5079&0.3853&1.2128&$\mathbf{0.0347}$&0.0410\\
&&S.d.&0.3598&0.0100&0.0700&0.0176&\textbf{0.0156}\\
\midrule
\multicolumn{3}{@{}l}{\textit{All pairs};\ Max.\ $U_t$}&1.4355&0.4248&1.7947&0.0926&\textbf{0.0688}\\
\PTableRule
\end{tabular*}
\end{table}

\textbf{Cost per update.} FullAD evaluates the terms in the Laplacian, so its update time grows with $d$ (Fig.~\ref{fig:di_hdcd_2m_scaling}c). P$^3$INNs sample $K=8+8$ indices, keeping the initial cost nearly constant. At larger dimensions, pooling and backpropagation still process the full state. Table~\ref{tab:sdgd_4m_scaling} tracks this cost beyond the accuracy tests, with chunked pooling and gradient checkpointing above $d=16{,}384$. At $d=64$, both implementations matched residuals and parameter gradients to reported precision. On the 80~GB A100, FullAD ran out of memory (OOM) at $d=2{,}048$ and $d=4{,}096$.

\begin{table}[pos=!htbp]
\centering
\caption{Update time and GPU memory for full differentiation and differentiation with random sampling .}
\label{tab:sdgd_4m_scaling}
\PTableStyle
\begin{tabular*}{\linewidth}{@{\extracolsep{\fill}}ccccccc@{}}
\PTableRule
\PTHead \multirow{2}{*}[-2.2pt]{$d$} &  \multicolumn{2}{c}{\PTHead \textbf{Full AD}} & \multicolumn{2}{c}{\PTHead \textbf{P$^3$INNs}} & \multicolumn{2}{c@{}}{\PTHead \textbf{Full AD / P$^3$INNs}}\\
\cmidrule(lr){2-3}\cmidrule(lr){4-5}\cmidrule(l){6-7}
& \PTHead \textbf{Time (ms)} & \PTHead \textbf{VRAM (MiB)} & \PTHead \textbf{Time (ms)} & \PTHead \textbf{VRAM (MiB)} & \PTHead \textbf{Speedup} & \PTHead \textbf{VRAM ratio}\\
\midrule
16 & 158.28 & 31.0 & \textbf{148.06}& \textbf{27.5}& $1.1\times$ & $1.1\times$ \\
64 & 444.44 & 166.3 & \textbf{129.55}& \textbf{28.1}& $3.4\times$ & $5.9\times$ \\
256 & 1{,}944.56 & 2{,}198.9 & \textbf{144.03}& \textbf{30.5}& $13.5\times$ & $72.1\times$ \\
512 & 4{,}248.52 & 8{,}617.7 & \textbf{148.71}& \textbf{32.2}& $28.6\times$ & $267.6\times$ \\
1{,}024 & 8{,}400.39 & 34{,}178.1 & \textbf{141.38}& \textbf{42.0}& $59.4\times$ & $813.8\times$ \\
\midrule
4{,}096 & OOM & $>80$~GiB & 143.37 & 97.7 & -- & -- \\
65{,}536 & OOM & $>80$~GiB & 144.68 & 420.4 & -- & -- \\
262{,}144 & OOM & $>80$~GiB & 185.23 & 435.4 & -- & -- \\
1{,}048{,}576 ($1\text{M}$) & OOM & $>80$~GiB & {279.85} & {495.4} & -- & -- \\
2{,}097{,}152 ($2\text{M}$) & OOM & $>80$~GiB & {419.54} & {966.1} & -- & -- \\
4{,}194{,}304 ($4\text{M}$) & OOM & $>80$~GiB & {716.84} & {1{,}126.1} & -- & -- \\
\PTableRule
\end{tabular*}\par
\end{table}

\begin{figure}[pos=!htbp,abovecap=2pt]
\centering
\includegraphics[width=\linewidth]{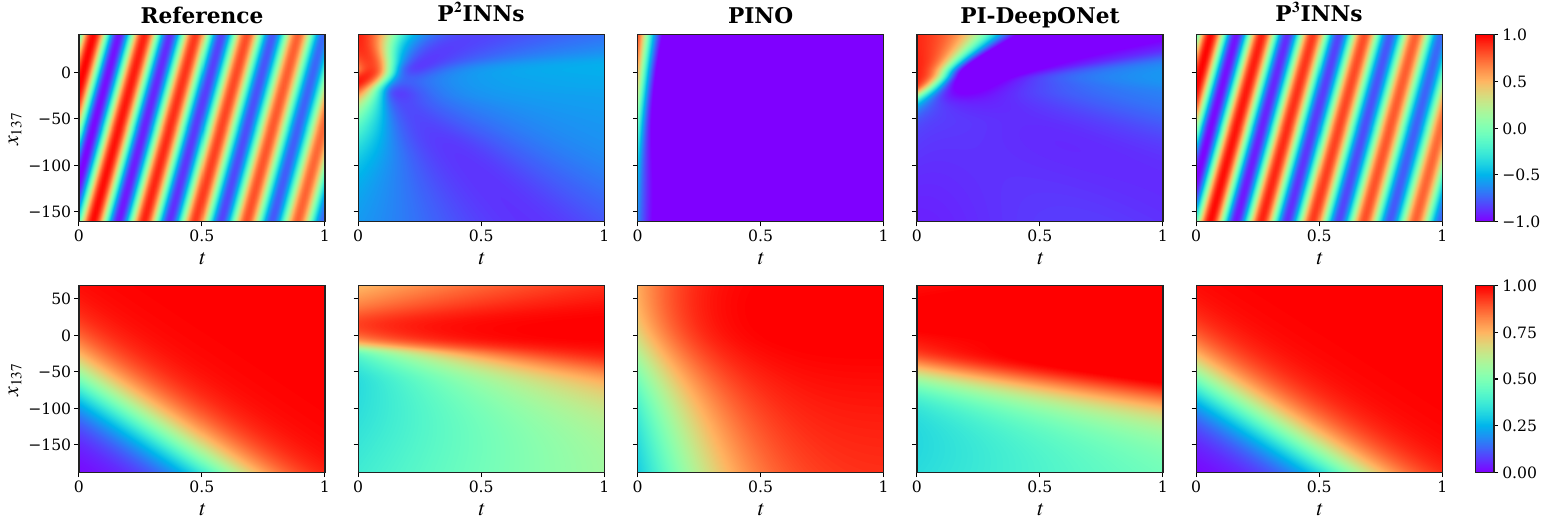}
\caption{Convection--diffusion (top) and reaction (bottom) on $(t,x_{137})$ slices at unseen $d=1{,}024$.}
\label{fig:hd-field-modes}
\end{figure}

\textbf{Traveling-wave and reaction profiles.} Figure~\ref{fig:hd-field-modes} compares the separate TR-5 models trained through $d=256$ at a test dimension of $d=1{,}024$. We vary $x_{137}$, visible to all models including P$^2$INNs, and fix the other components at one Gaussian draw. For convection--diffusion at $(\beta,\nu)=(30,0.32)$, P$^3$INNs track the traveling wave that the baselines lose shortly after the initial time. At a reaction rate of $7$, the models differ mainly in the location and shape of the transition layer. PINO meets the tolerance on Gaussian test states but exceeds it on the slice through this steep transition. Supplementary Table~S22 reports both errors and the training budgets.

\begin{figure}[pos=!htbp,abovecap=2pt]
\centering
\includegraphics[width=\linewidth]{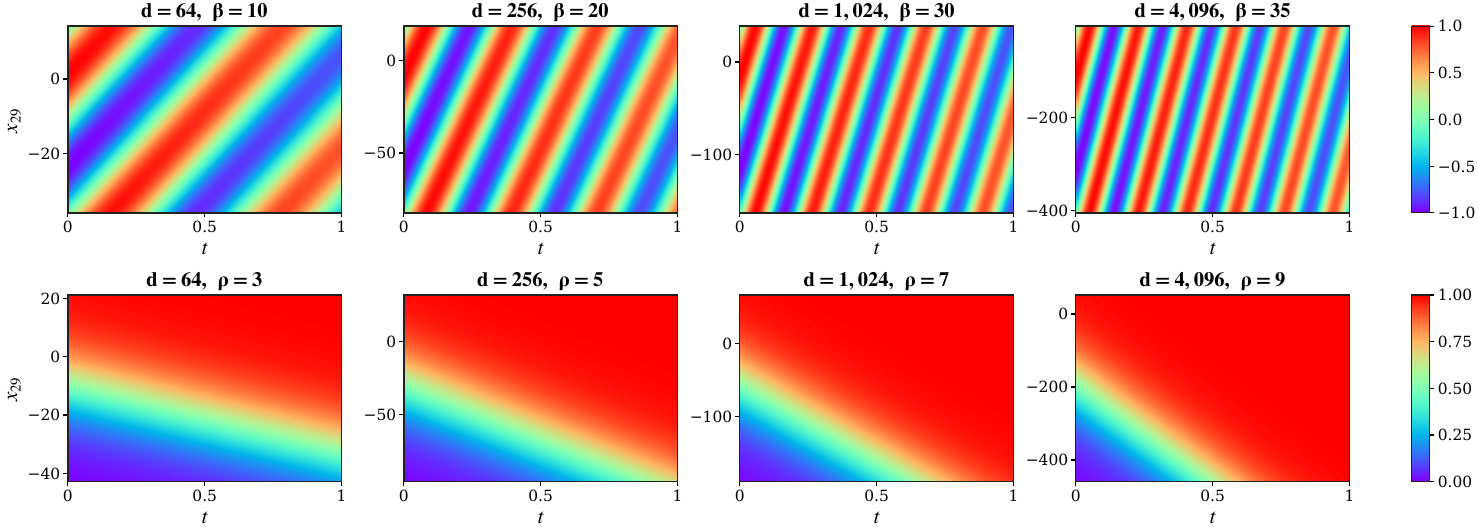}
\caption{P$^3$INN transfer across $d$ and $\mu$ on $(t,x_{29})$ slices: convection--diffusion (top) and reaction (bottom).}
\label{fig:hd-crossdim-gallery}
\end{figure}

\begin{figure}[pos=!htbp,abovecap=2pt]
\centering
\includegraphics[width=\linewidth]{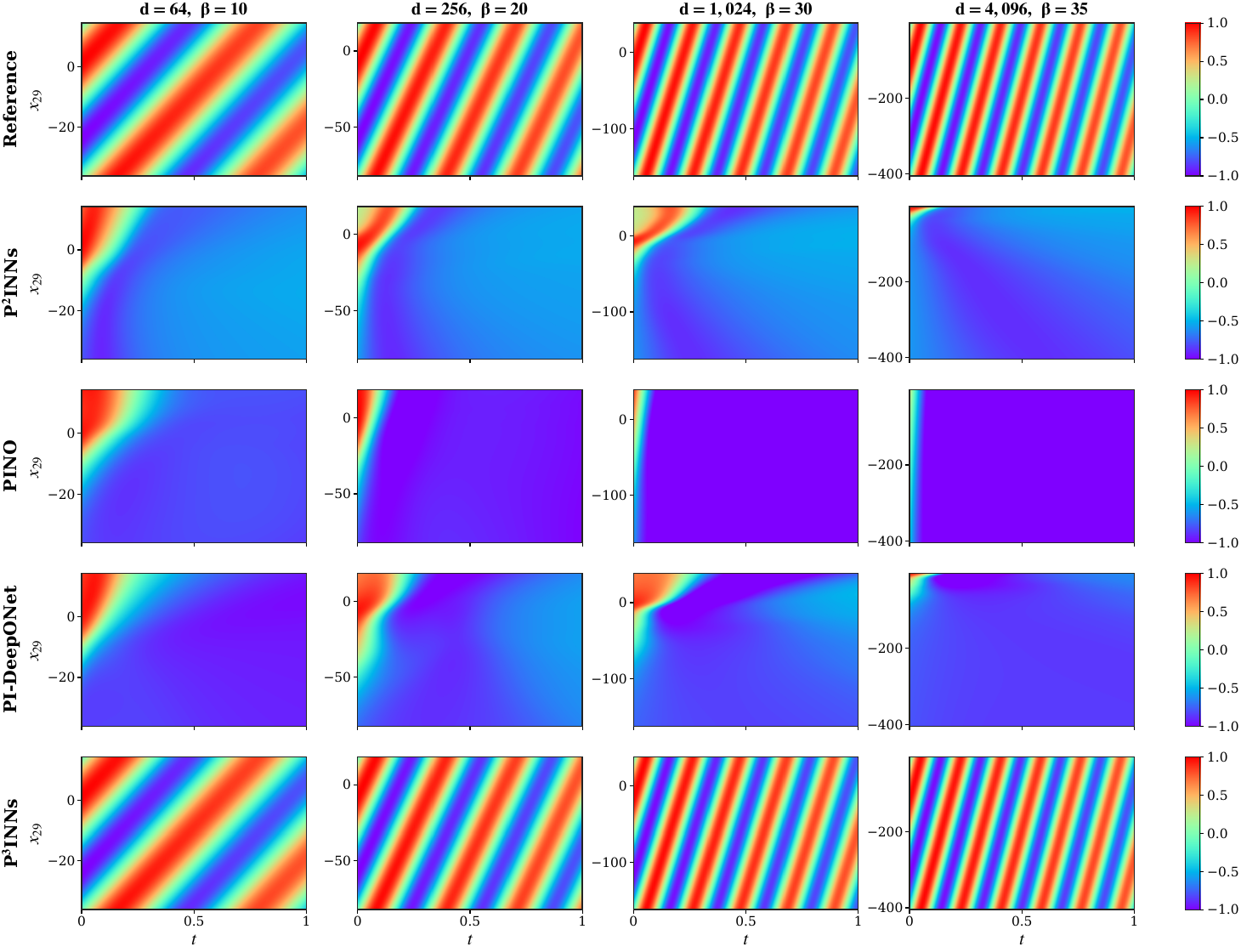}
\caption{Increasing dimension and advection at $\nu=0.24$. From top: reference, P$^2$INNs, PINO, PI-DeepONet and P$^3$INNs.}
\label{fig:hd-baseline-progression}
\end{figure}

To follow the onset of these discrepancies, we vary $x_{29}$, which all models can observe at all dimensions. As dimension and parameters increase together, the P$^2$INN, PINO and PI-DeepONet fields flatten; P$^3$INNs keep the faster oscillations and the steeper reaction transition (Figs.~\ref{fig:hd-crossdim-gallery} and~\ref{fig:hd-baseline-progression}; Supplementary Table~S23). Since $x_{29}$ remains visible, the plotted component keeps its information and the flattening comes from the prediction. The fixed-dimension comparisons in Fig.~\ref{fig:di_hdcd_2m_scaling}b show how much the transport error changes when only the parameters vary.

\subsection{Periodic equations}
\label{historical:sec:experiments}
\label{historical:sec:results}
\label{sec:joint-factorial}

The two-body model showed similar sensitivity to parameter changes across dimensions. To test whether this pattern persists on the torus, we compare a solution defined by component moments with one coupling all distinct pairs. For both equations, we train on $d\in\{16,64,256\}$ and $\mu\in\{0.6,1.0,1.4\}$. We first evaluate the final checkpoint at $d\in\{16,32,64,128,256,512,1024\}$ and $\mu\in\{0.6,0.8,1.0,1.2,1.4,1.6\}$. P$^3$INN--3E denotes the three-encoder model of Section~\ref{sec:method}. We keep the original baseline names and budget of 3,000 updates per run over five seeds.

For $n_e$ evaluation points, let $u_n^{\rm ref}$ be the analytic or Monte Carlo reference, $e_n=\hat u_n-u_n^{\rm ref}$, $E_{\rm err}=\sum_ne_n^2$, and $E_{\rm ref}=\sum_n(u_n^{\rm ref})^2$. We report sampled absolute and relative RMS:
\begin{equation}
\label{historical:eq:evaluation_errors}
 e_{\rm abs}=\sqrt{E_{\rm err}/n_e},\qquad
 e_{\rm rel}=\sqrt{E_{\rm err}/E_{\rm ref}},\quad E_{\rm ref}>0.
\end{equation}
We pair task means by initialization seed. An error-ratio interval containing one is consistent with equal errors.

\textbf{Single and paired components.}
We consider the following elliptic equation on the $d$-dimensional torus $\mathbb T^d$:
\begin{equation}
 -\Delta u_{d,\mu}(x)+u_{d,\mu}(x)=f_{d,\mu}(x),
 \qquad x\in[-\pi,\pi)^d,
\label{historical:eq:periodic_pde}
\end{equation}
where the forcing $f_{d,\mu}$ is obtained by applying $-\Delta+1$ to both non-radial, permutation-invariant solutions:
\begin{align}
 u^{\rm mom}_{d,\mu}(x)
 &=\sin(\mu a_d)+0.3b_d+0.2a_db_d,
 &a_d&=d^{-1}\sum_i\sin x_i,
 &b_d&=d^{-1}\sum_i\cos(2x_i),\label{historical:eq:periodic_moment}\\
 u^{\rm pair}_{d,\mu}(x)
 &=\sin(\mu p_d)+0.2m_d,
 &p_d&=\frac{d c_d^2-s_d}{d-1},
 &m_d&=d^{-1}\sum_i\sin x_i,\label{historical:eq:periodic_pair}
\end{align}
where $c_d=d^{-1}\sum_i\cos x_i$ and $s_d=d^{-1}\sum_i\cos^2x_i$. For $d\ge2$, $p_d$ is the average of $\cos x_i\cos x_j$ over distinct pairs. Unlike a radial norm, the two moments in Eq.~\eqref{historical:eq:periodic_pair} determine this U-statistic. We test whether supplying it explicitly improves accuracy at fixed budget.

Sine and cosine tokens impose periodicity. We train on the residual alone, without solution labels or a radial boundary factor. To estimate the unnormalized Laplacian with $\alpha_d=1$, we sample $K_d=\min(K,d)$ components uniformly and multiply their contribution by $d/K_d$ as in Eq.~\eqref{eq:unary_estimator}.

The original comparison used five initializations, 3,000 updates, a batch size of 32 and $K=8$ per method. We compared a dimension-blind mean encoder, a dimension-conditioned FiLM mean encoder, a mean--variance model (P$^3$INN-direct), a finite-size decoder and a model with explicit pair features. We also trained separate encoders at prescribed $(d,\mu)$ values to estimate the accuracy of task-specific models.

\begin{figure}[pos=!htbp,abovecap=2pt]
\centering
\includegraphics[width=0.98\textwidth]{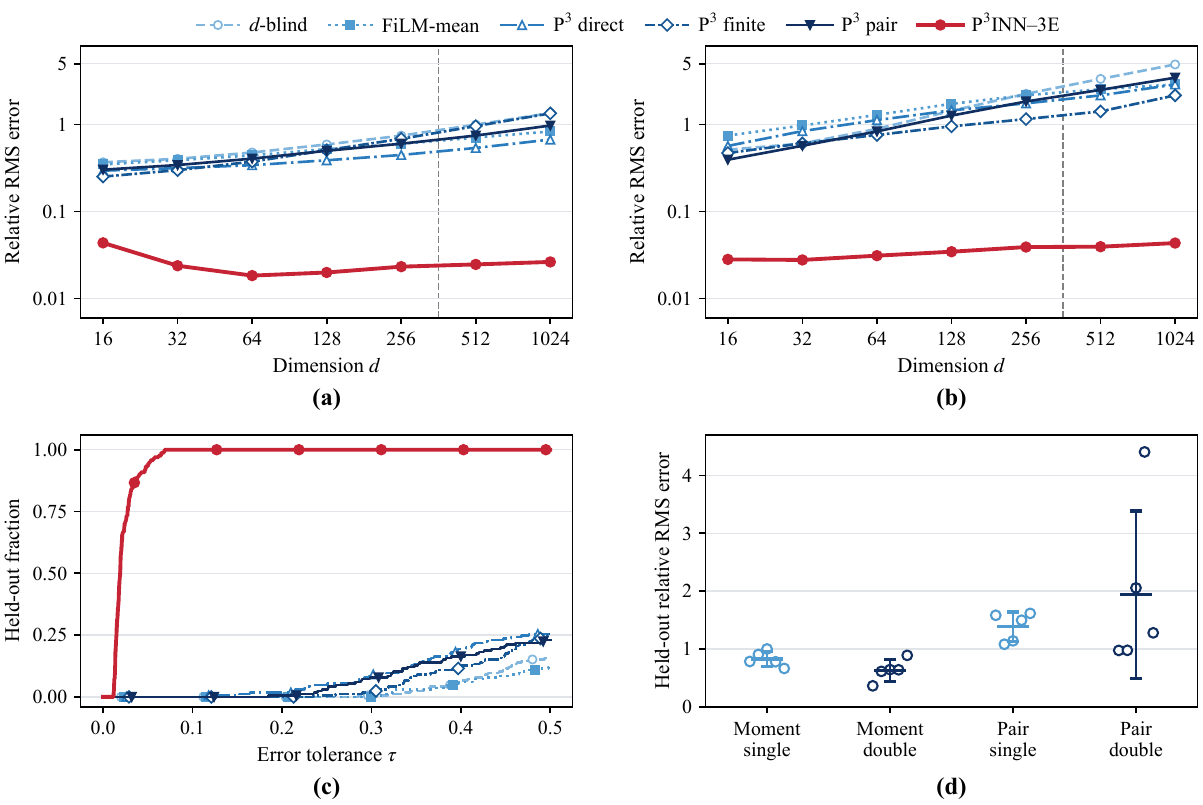}
\caption{Periodic equations: (a) moment and (b) pair errors at $\mu=1.6$, (c) held-out pair coverage and (d) sampling objectives for the original pair encoder (runs and mean $\pm$ s.d.).}
\label{historical:fig:periodic-transfer}
\end{figure}

Under simultaneous extrapolation, all five original models incur larger errors on the pair equation than on the moment equation (Fig.~\ref{historical:fig:periodic-transfer}a,b and Table~\ref{historical:tab:periodic-transfer}). Even the model supplied with the pair statistic loses accuracy beyond the training dimensions. With double sampling, its errors also vary more across initializations on the pair equation.

P$^3$INN--3E reduces the error beyond the training dimensions. The gain extends across held-out tasks: at a given small tolerance, a larger fraction of pair predictions falls below that tolerance (Fig.~\ref{historical:fig:periodic-transfer}c). The pair statistic, parameter encoder and training schedule vary together in this comparison. The gain thus applies to the full configuration, with the contribution of the pair statistic alone still undetermined.

\begin{table}[pos=!htbp]
\centering
\caption{Computational results for periodic transfer at $d>256$ and $\mu=1.6$ for $d$-blind, FiLM-mean and P$^3$INN variants.}
\label{historical:tab:periodic-transfer}
\small
\PTableStyle
\begin{tabular*}{\linewidth}{@{\extracolsep{\fill}}llcccccc@{}}
\PTableRule
\PTHead \textbf{Family}&\PTHead \textbf{Metric}&\PTHead $d$-blind&\PTHead FiLM-mean&\PTHead P$^3$ direct&\PTHead P$^3$ finite&\PTHead P$^3$ pair&\PTHead P$^3$INN--3E\\
\midrule
\multirow{2}{*}{Moment}&Mean&1.178&0.772&0.606&1.154&0.862&\textbf{0.026}\\
&S.d.&0.815&0.549&0.285&0.678&0.612&\textbf{0.014}\\
\midrule
\multirow{2}{*}{Pair}&Mean&4.133&2.724&2.530&1.794&2.986&\textbf{0.042}\\
&S.d.&2.885&1.484&1.411&1.087&2.795&\textbf{0.023}\\
\PTableRule
\end{tabular*}
\end{table}

\textbf{Dimension and parameter effects.}
An equation family and seed uses one network across all dimensions. In all 12{,}000 AdamW updates we drew $d$ uniformly from $\{16,64,256\}$ and, independently, $\mu$ uniformly from $\{0.6,1.0,1.4\}$. Two independent index subsets supplied the residual factors, both normalized by the estimated RMS forcing for that task. Both families used centered moments and diagonal-excluded pair features. The parameter encoder is affine in $\mu-1$; the decoder is nonlinear.

Moving from $(d,\mu)=(32,0.8)$ to $(512,1.6)$ changes both variables from interpolation to extrapolation, so an increase in error could arise from the parameter change alone. To distinguish the two effects, we tested the ten frozen networks on the combinations in Table~\ref{tab:joint-factorial}. Only $d=64$ and $\mu=1.0$ appeared in training; all other values were new to both training and evaluation. All networks and parameter values shared one set of 512 new uniform points on the torus per dimension.

\begin{table}[pos=!htbp]
\centering
\caption{Periodic transfer by $(d,\mu)$ split, seen (S), interpolated (I) or extrapolated (E), reporting mean, worst, spatial and $U_t$ errors.}
\label{tab:joint-factorial}
\small
\PTableStyle
\setlength{\tabcolsep}{8pt}
\begin{tabular}{ccc cccc cccc}
\PTableRule
\multicolumn{3}{c}{\PTHead Test setting}&\multicolumn{4}{c}{\PTHead Moment}&\multicolumn{4}{c}{\PTHead Pair}\\
\cmidrule(lr){1-3}\cmidrule(lr){4-7}\cmidrule(lr){8-11}
\PTHead $d$ &\PTHead $\mu$ &\PTHead Split &\PTHead Mean &\PTHead Max &\PTHead Spatial &\PTHead $U_t$ &\PTHead Mean &\PTHead Max &\PTHead Spatial &\PTHead $U_t$\\
\PTableRule
\multirow{3}{*}{48} & 0.9 & II & 0.0114 & 0.0142 & 0.0152 & 0.0140 & 0.0155 & 0.0180 & 0.0193 & 0.0184 \\
 & 1.0 & IS & 0.0113 & 0.0134 & 0.0143 & 0.0128 & 0.0172 & 0.0206 & 0.0222 & 0.0205 \\
 & 1.7 & IE & 0.0210 & 0.0323 & 0.0347 & 0.0304 & 0.0342 & 0.0592 & 0.0631 & 0.0552 \\
\cmidrule{1-11}
\multirow{3}{*}{64} & 0.9 & SI & 0.0115 & 0.0154 & 0.0165 & 0.0145 & 0.0150 & 0.0180 & 0.0194 & 0.0176 \\
 & 1.0 & SS & 0.0113 & 0.0152 & 0.0162 & 0.0142 & 0.0166 & 0.0210 & 0.0227 & 0.0200 \\
 & 1.7 & SE & 0.0195 & 0.0278 & 0.0293 & 0.0279 & 0.0327 & 0.0568 & 0.0611 & 0.0534 \\
\cmidrule{1-11}
\multirow{3}{*}{768} & 0.9 & EI & 0.0180 & 0.0211 & 0.0224 & 0.0217 & 0.0148 & 0.0172 & 0.0180 & 0.0172 \\
 & 1.0 & ES & 0.0173 & 0.0242 & 0.0249 & 0.0232 & 0.0166 & 0.0199 & 0.0210 & 0.0202 \\
 & 1.7 & EE & 0.0278 & 0.0469 & 0.0479 & 0.0458 & 0.0471 & 0.0760 & 0.0802 & 0.0789 \\
\cmidrule{1-11}
\multirow{3}{*}{2048} & 0.9 & EI & 0.0190 & 0.0242 & 0.0254 & 0.0243 & 0.0151 & 0.0184 & 0.0193 & 0.0183 \\
 & 1.0 & ES & 0.0185 & 0.0260 & 0.0268 & 0.0249 & 0.0170 & 0.0199 & 0.0207 & 0.0214 \\
 & 1.7 & EE & 0.0299 & 0.0523 & 0.0534 & 0.0504 & 0.0499 & 0.0788 & 0.0832 & 0.0837 \\
\PTableRule
\end{tabular}
\end{table}

The periodic pair equation reveals an interaction that was weak in the two-body benchmarks (Table~\ref{tab:joint-factorial}). At the familiar parameter, the pair error changes little with dimension and eventually falls below the moment error. At the extrapolated parameter, it rises faster and the ranking reverses. A dimension sweep at the familiar parameter alone would miss this sensitivity, even though both models satisfy the raw, spatial and seed-mean criteria on all tasks.

\subsection{Shared versus per-dimension training}
\label{sec:fixed-cost}
\label{sec:discussion}

We next measure the additional training required at a target dimension. For fixed-parameter Poisson (Section~\ref{sec:stde-definition}), $d=9$ tests interpolation and $d\in\{150,256,512\}$ test extrapolation. The dimensions $9$, $150$ and $256$ were held out from shared training in Table~\ref{tab:stde_benchmark_generalization}, while $d=512$ extends further beyond the training maximum of $d=100$. We freeze five shift-invariant P$^3$INN models (matching Table~\ref{tab:fixed-large}) after 2,500 shared updates. Since the fixed-width PINNs have $64\times d$ input matrices, we train three sets of networks from scratch at the target dimensions.

\textbf{Estimator controls.} We reimplement the Laplacian estimators of HTE~\citep{hu2024hte}, SDGD~\citep{hu2024tackling} and STDE~\citep{shi2024stochastic} in a common implementation. A fixed-dimensional network has two hidden layers of 64 $\tanh$ units and the same hard boundary factor $1-\|x\|_2^2$. HTE averages four Rademacher quadratic forms $v^\top H v$, where $H$ is the input Hessian of the prediction. SDGD samples four distinct components uniformly and multiplies their mean diagonal Hessian entry by $d$. We compute both using reverse-mode Hessian--vector products. Sparse STDE propagates first and second directional derivatives through the layers with initial directions $\sqrt d\,e_i$ and zero second tangents. Using the same indices as SDGD gives the same stochastic trace in exact arithmetic. The two rows compare implementations of this estimator.

We run the comparison with seeds 211--215. Within a given dimension and seed, all three solvers start from identical weights and see identical batches of 64 points drawn uniformly in radius. An update uses two independent four-probe estimates. We minimize the half-product of the residuals divided by the batch mean squared forcing, with Adam at $0.002$ for 2,500 updates. Only the forcing enters training. We evaluate the relative RMS error on a separate 512-point validation set every 100 steps. We record the first error below $0.1$ and its timing and continue to the full training budget. For the final comparison we evaluate all solvers on the same 512 new points per dimension, with the original parameter prefix. The P$^3$INN results in Table~\ref{tab:stde_benchmark_generalization} are based on the original sample.

\begin{table}[pos=!htbp]
\centering
\caption{Two-body Poisson: relative RMS error (\%) and median target-dimension time over five runs; P$^3$INNs require zero target updates (512-point inference reported).}
\label{tab:fixed-poisson}
\small
\PTableStyle
\begin{adjustbox}{max width=\linewidth}
\begin{tabular}{clcccccc}
\PTableRule
\PTHead \multirow{2}{*}[-2.2pt]{$d$} & \PTHead \multirow{2}{*}[-2.2pt]{Model} &  \multicolumn{4}{c}{\PTHead Relative RMS (\%)} & \multicolumn{2}{c}{\PTHead Target-dimension time} \\
\cmidrule(lr){3-6}\cmidrule(lr){7-8}
&&\PTHead Mean $\pm$ s.d. &\PTHead Raw max &\PTHead Spatial max &\PTHead $U_t$ &\PTHead First $<10\%$ (ms) &\PTHead Full solve (s) \\
\PTableRule
\multirow{4}{*}{\textbf{9}} & HTE & 2.028 $\pm$ 0.751 & 2.750 & 2.831 & 2.961 & 1,457.0 & 36.602 \\
 & SDGD & 2.317 $\pm$ 1.741 & 5.150 & 5.196 & 4.479 & 1,542.5 & 38.685 \\
 & STDE & 2.317 $\pm$ 1.741 & 5.150 & 5.196 & 4.479 & 848.1 & 21.159 \\
 & P$^3$INNs & \textbf{0.218 $\pm$ 0.120} & \textbf{0.368} & \textbf{0.378} & \textbf{0.366} & \textbf{0.888} & \textbf{0.00089} \\
\midrule
\multirow{4}{*}{\textbf{150}} & HTE & 0.561 $\pm$ 0.066 & 0.666 & 0.717 & 0.643 & 4,377.4 & 37.646 \\
 & SDGD & 0.518 $\pm$ 0.083 & 0.653 & 0.703 & 0.621 & 4,627.3 & 38.515 \\
 & STDE & 0.518 $\pm$ 0.083 & 0.653 & 0.703 & 0.621 & 2,541.2 & 21.416 \\
 & P$^3$INNs & \textbf{0.198 $\pm$ 0.153} & \textbf{0.401} & \textbf{0.403} & \textbf{0.387} & \textbf{0.929} & \textbf{0.00093} \\
\midrule
\multirow{4}{*}{\textbf{256}} & HTE & 0.518 $\pm$ 0.018 & 0.540 & 0.588 & 0.541 & 2,918.9 & 35.663 \\
 & SDGD & 0.494 $\pm$ 0.042 & 0.559 & 0.605 & 0.546 & 3,095.3 & 38.673 \\
 & STDE & 0.494 $\pm$ 0.042 & 0.559 & 0.605 & 0.546 & 1,694.7 & 21.368 \\
 & P$^3$INNs & \textbf{0.195 $\pm$ 0.156} & \textbf{0.402} & \textbf{0.404} & \textbf{0.388} & \textbf{1.037} & \textbf{0.00104} \\
\midrule
\multirow{4}{*}{\textbf{512}} & HTE & 0.728 $\pm$ 0.004 & 0.733 & 0.783 & 0.733 & 4,376.7 & 36.502 \\
 & SDGD & 0.724 $\pm$ 0.004 & 0.729 & 0.779 & 0.729 & 4,615.4 & 38.624 \\
 & STDE & 0.724 $\pm$ 0.004 & 0.729 & 0.779 & 0.729 & 2,558.4 & 21.441 \\
 & P$^3$INNs & \textbf{0.197 $\pm$ 0.155} & \textbf{0.404} & \textbf{0.405} & \textbf{0.389} & \textbf{1.338} & \textbf{0.00134} \\
\PTableRule
\end{tabular}
\end{adjustbox}
\end{table}
Table~\ref{tab:fixed-poisson} separates the cost of differentiation from the cost of fitting a new solver. SDGD and sparse STDE estimate the same trace from the same indices, which explains their close agreement in accuracy. Forward-mode STDE reduces the time per update relative to reverse-mode SDGD. All three fixed-width solvers meet the accuracy and uncertainty criteria after retraining. Frozen P$^3$INNs achieve lower mean and worst-run errors and tighter upper bounds across the tested dimensions. The comparison includes a difference in physical information: the shared model uses a parameter-weighted readout, whereas the fixed networks receive only $x$.

We timed all four dimensions in single precision on one 96~GB workstation GPU with graph capture disabled. After warm-up we reset the weights and optimizer. Timings include sampling, forcing, updates and scheduled validation but exclude warm-up, final evaluation and file output. For the fixed-width solvers, target time includes 2,500 training updates. For P$^3$INNs, both target-time columns report median inference time on 512 points. The shared fit costs a median of 165.5~s over seeds 211--215 for 2,500 updates. Reusing this fit across dimensions spreads the initial cost over successive predictions.

\subsection{Baseline comparisons and ablation studies}
\textbf{Variable-size inputs.}
To distinguish accepting a longer input from predicting the contributions of new pairs, we compare P$^3$INNs with six architectures that accept both input sizes in Table~\ref{tab:joint-method-grid}. We freeze model weights across the four tasks. DeepSets pools adjacent pairs with their local parameters, while the message-passing network (MPNN) assigns these parameters to edges. Set-TF, Set-P$^2$ and Set-Hyper denote the Set Transformer, set-based P$^2$INN and set-based HyperPINN, respectively. Pad-M uses a fixed input capacity, a mask and the dimension.

Changing the dimension alone separates the variable-input solvers most clearly (Table~\ref{tab:new-mean}). Pad-M and Set-Hyper lose accuracy at the larger dimension even with the parameter fixed inside the training range. The small spread across Pad-M runs indicates a systematic discrepancy rather than an isolated poor fit (Table~\ref{tab:new-sd}). All six controls are more sensitive to dimension than to parameter changes across the three equations, including DeepSets and MPNN with local coefficients. P$^3$INNs show the reverse pattern. The ablations below examine how the pooled features enter the prediction as the number of pairs grows.

\begin{table}[pos=!htbp]
\centering
\caption{Mean relative RMS errors for set- and graph-based controls across dimensions and parameters, with five runs per equation.}\label{tab:new-mean}
\PTableStyle
\setlength{\tabcolsep}{2pt}
\begin{tabular*}{\linewidth}{@{\extracolsep{\fill}}lccccccccc@{}}
\PTableRule
\PTHead \textbf{Equation} & \PTHead \textbf{$d$} & \PTHead \textbf{$\mu$} & \PTHead \textbf{DeepSets} & \PTHead \textbf{MPNN} & \PTHead \textbf{Set-TF} & \PTHead \textbf{Set-P$^2$} & \PTHead \textbf{Pad-M} & \PTHead \textbf{Set-Hyper} & \PTHead \textbf{P$^3$INNs}\\
\midrule
\multirow{4}{*}{\textbf{Poisson}}&\multirow{2}{*}{100}&1.00 & 0.5994 & 0.4687 & 0.6248 & 0.1049 & 0.0517 & 0.0616 & \textbf{0.0021}\\
&&1.70 & 0.5993 & 0.4728 & 0.6242 & 0.1012 & 0.0457 & 0.1004 & \textbf{0.0062}\\
&\multirow{2}{*}{1,024}&1.00 & 0.9343 & 0.7830 & 0.8931 & 0.5917 & 0.5818 & 0.4964 & \textbf{0.0028}\\
&&1.70 & 0.9366 & 0.7880 & 0.8934 & 0.5924 & 0.5807 & 0.5045 & \textbf{0.0052}\\
\midrule
\multirow{4}{*}{\textbf{Allen--Cahn}}&\multirow{2}{*}{100}&1.00 & 0.6318 & 0.4897 & 0.6827 & 0.1030 & 0.0261 & 0.0683 & \textbf{0.0014}\\
&&1.70 & 0.6330 & 0.4948 & 0.6819 & 0.1128 & 0.0424 & 0.1173 & \textbf{0.0057}\\
&\multirow{2}{*}{1,024}&1.00 & 0.9501 & 0.7963 & 0.9155 & 0.5828 & 0.5601 & 0.4852 & \textbf{0.0015}\\
&&1.70 & 0.9518 & 0.8025 & 0.9157 & 0.5852 & 0.5587 & 0.5045 & \textbf{0.0054}\\
\midrule
\multirow{4}{*}{\textbf{Sine--Gordon}}&\multirow{2}{*}{100}&1.00 & 0.5646 & 0.4631 & 0.5701 & 0.1031 & 0.0644 & 0.0626 & \textbf{0.0020}\\
&&1.70 & 0.5646 & 0.4653 & 0.5693 & 0.0996 & 0.0554 & 0.1039 & \textbf{0.0066}\\
&\multirow{2}{*}{1,024}&1.00 & 0.9256 & 0.7760 & 0.8667 & 0.5912 & 0.5876 & 0.5147 & \textbf{0.0023}\\
&&1.70 & 0.9282 & 0.7794 & 0.8671 & 0.5920 & 0.5867 & 0.5274 & \textbf{0.0060}\\
\PTableRule
\end{tabular*}
\end{table}

\begin{table}[pos=!htbp]
\centering
\caption{Standard deviations of the relative RMS errors across five runs for the set- and graph-based controls in Table~\ref{tab:new-mean}.}\label{tab:new-sd}
\PTableStyle
\setlength{\tabcolsep}{2pt}
\begin{tabular*}{\linewidth}{@{\extracolsep{\fill}}lccccccccc@{}}
\PTableRule
\PTHead \textbf{Equation} & \PTHead \textbf{$d$} & \PTHead \textbf{$\mu$} & \PTHead \textbf{DeepSets} & \PTHead \textbf{MPNN} & \PTHead \textbf{Set-TF} & \PTHead \textbf{Set-P$^2$} & \PTHead \textbf{Pad-M} & \PTHead \textbf{Set-Hyper} & \PTHead \textbf{P$^3$INNs}\\
\midrule
\multirow{4}{*}{\textbf{Poisson}}&\multirow{2}{*}{100}&1.00 & 0.0591 & 0.0330 & 0.0705 & 0.0047 & 0.0130 & 0.0183 & \textbf{0.0010}\\
&&1.70 & 0.0591 & 0.0335 & 0.0705 & 0.0081 & 0.0111 & 0.0252 & \textbf{0.0044}\\
&\multirow{2}{*}{1,024}&1.00 & 0.0144 & 0.0163 & 0.0271 & 0.0058 & 0.0041 & 0.0447 & \textbf{0.0015}\\
&&1.70 & 0.0137 & 0.0179 & 0.0268 & 0.0055 & 0.0044 & 0.0406 & \textbf{0.0047}\\
\midrule
\multirow{4}{*}{\textbf{Allen--Cahn}}&\multirow{2}{*}{100}&1.00 & 0.0568 & 0.0316 & 0.1059 & 0.0049 & 0.0013 & 0.0079 & \textbf{0.0008}\\
&&1.70 & 0.0568 & 0.0292 & 0.1059 & 0.0106 & 0.0048 & 0.0186 & \textbf{0.0029}\\
&\multirow{2}{*}{1,024}&1.00 & 0.0146 & 0.0225 & 0.0421 & 0.0088 & 0.0011 & 0.0214 & \textbf{0.0010}\\
&&1.70 & 0.0141 & 0.0234 & 0.0419 & 0.0091 & 0.0009 & 0.0177 & \textbf{0.0031}\\
\midrule
\multirow{4}{*}{\textbf{Sine--Gordon}}&\multirow{2}{*}{100}&1.00 & 0.0550 & 0.0304 & 0.0635 & 0.0086 & 0.0130 & 0.0032 & \textbf{0.0007}\\
&&1.70 & 0.0557 & 0.0299 & 0.0636 & 0.0095 & 0.0137 & 0.0247 & \textbf{0.0049}\\
&\multirow{2}{*}{1,024}&1.00 & 0.0115 & 0.0138 & 0.0322 & 0.0042 & 0.0046 & 0.0223 & \textbf{0.0010}\\
&&1.70 & 0.0117 & 0.0134 & 0.0320 & 0.0032 & 0.0051 & 0.0225 & \textbf{0.0050}\\
\PTableRule
\end{tabular*}
\par\smallskip\raggedright\footnotesize Bold indicates the smallest standard deviation among models with mean error below $0.1$.
\end{table}

\textbf{Accuracy and cost.} P$^3$INNs reuse the state features $\phi(x)$ for both derivative draws and recompute intermediate quantities in chunks. This avoids storing two full computation graphs while preserving the double-sampling gradient to machine precision. Table~\ref{tab:new-cost} shows the lowest peak memory across all four dimensions and the highest throughput among models meeting the tolerance. At $d=1{,}024$, Set-Hyper and Pad-M process more updates per second but miss the accuracy target. As in Table~\ref{tab:design-b2}, bold entries compare methods with mean relative error below $0.1$. Time to a common accuracy also depends on the number of updates required.

The four representative tasks miss the largest Poisson error. Over the full grid, the spatial bound in Table~\ref{tab:new-bounds} comes closer to the tolerance than either the worst individual error or the upper limit for the seed mean in Table~\ref{tab:param-twobody-joint}. Even this bound stays below half the tolerance. The broader test thus supports the accuracy observed at the representative tasks while identifying spatial sampling as the more restrictive check.

\begin{table}[pos=!htbp]
\centering
\caption{Two-body Poisson: training speed, peak memory and relative RMS error at $\mu=1.70$ for $d=100$--$1{,}024$, one model per $d$.}\label{tab:new-cost}
\PTableStyle
\setlength{\tabcolsep}{2pt}
\begin{tabular*}{\linewidth}{@{\extracolsep{\fill}}lccccc@{}}
\PTableRule
\PTHead \textbf{Method} & \PTHead \textbf{Metric} & \PTHead \textbf{100 D} & \PTHead \textbf{256 D} & \PTHead \textbf{512 D} & \PTHead \textbf{1024 D}\\
\midrule
\multirow{3}{*}{DeepSets} & Speed (it/s) & 11.7 & 5.2 & 2.9 & 1.5\\
 & Peak memory (MiB) & 489.7 & 1212.7 & 2390.9 & 4761.7\\
 & Error $\pm$ s.d. & $0.5993\pm0.0591$ & $0.8298\pm0.0367$ & $0.9205\pm0.0146$ & $0.9366\pm0.0137$\\
\midrule
\multirow{3}{*}{MPNN} & Speed (it/s) & 5.4 & 2.6 & 1.4 & 0.7\\
 & Peak memory (MiB) & 796.3 & 1983.9 & 3937.0 & 7850.6\\
 & Error $\pm$ s.d. & $0.4728\pm0.0335$ & $0.5207\pm0.0412$ & $0.8347\pm0.0118$ & $0.7880\pm0.0179$\\
\midrule
\multirow{3}{*}{Set-TF} & Speed (it/s) & 2.5 & 1.2 & 0.7 & 0.3\\
 & Peak memory (MiB) & 809.3 & 2002.3 & 3888.6 & 7728.8\\
 & Error $\pm$ s.d. & $0.6242\pm0.0705$ & $0.7166\pm0.0660$ & $0.8998\pm0.0221$ & $0.8934\pm0.0268$\\
\midrule
\multirow{3}{*}{Set-P$^2$} & Speed (it/s) & 16.8 & 9.2 & 5.2 & 2.8\\
 & Peak memory (MiB) & 333.0 & 805.8 & 1577.6 & 3131.3\\
 & Error $\pm$ s.d. & $0.1012\pm0.0081$ & $0.0857\pm0.0065$ & $0.6934\pm0.0044$ & $0.5924\pm0.0055$\\
\midrule
\multirow{3}{*}{Pad-M} & Speed (it/s) & 22.7 & 23.0 & 23.7 & 25.1\\
 & Peak memory (MiB) & 59.3 & 59.9 & 61.0 & 63.1\\
 & Error $\pm$ s.d. & $0.0457\pm0.0111$ & $0.0451\pm0.0082$ & $0.6852\pm0.0036$ & $0.5807\pm0.0044$\\
\midrule
\multirow{3}{*}{Set-Hyper} & Speed (it/s) & 43.1 & 40.2 & 38.2 & 26.2\\
 & Peak memory (MiB) & 142.1 & 331.6 & 617.2 & 1218.3\\
 & Error $\pm$ s.d. & $0.1004\pm0.0252$ & $0.0775\pm0.0237$ & $0.6411\pm0.0257$ & $0.5045\pm0.0406$\\
\midrule
\multirow{3}{*}{P$^3$INNs} & Speed (it/s) & \textbf{54.6} & \textbf{45.8} & \textbf{34.7} & \textbf{23.8}\\
 & Peak memory (MiB) & \textbf{49.5} & \textbf{49.5} & \textbf{49.6} & \textbf{49.7}\\
 & Error $\pm$ s.d. & $\mathbf{0.0062\pm0.0044}$& $\mathbf{0.0057\pm0.0046}$ & $\mathbf{0.0054\pm0.0047}$& $\mathbf{0.0052\pm0.0047}$\\
\PTableRule
\end{tabular*}
\par\smallskip\raggedright\footnotesize Bold compares models with mean error below $0.1$.
\end{table}

\begin{table}[pos=!htbp]
\centering
\caption{Maximum raw error and spatial and model-level upper bounds across 55 Poisson tasks.}
\label{tab:new-bounds}
\PTableStyle
\setlength{\tabcolsep}{2pt}
\begin{tabular*}{\linewidth}{@{\extracolsep{\fill}}lccc@{}}
\PTableRule
\PTHead \textbf{Method} & \PTHead \textbf{Raw max.} & \PTHead \textbf{Spatial max.} & \PTHead \textbf{Max. $U_t$}\\
\midrule
DeepSets & 0.9538 & 0.9538 & 0.9536\\
MPNN & 0.8462 & 0.8463 & 0.8493\\
Set-TF & 0.9331 & 0.9331 & 0.9275\\
Set-P$^2$ & 0.6988 & 0.6989 & 0.6989\\
Pad-M & 0.6909 & 0.6910 & 0.6910\\
Set-Hyper & 0.7890 & 0.8136 & 0.7900\\
P$^3$INNs & \textbf{0.0438}& \textbf{0.0483}& \textbf{0.0443}\\
\PTableRule
\end{tabular*}

\end{table}

\textbf{Encoder and readout ablations.} The local coefficients and the readout play complementary roles (Table~\ref{tab:new-abl}). Withholding $c_i$ degrades both DeepSets and P$^3$INNs. For DeepSets, replacing the mean by a scaled sum partly compensates for the changing number of pairs, but the error remains above tolerance. For P$^3$INNs, retaining $c_i$ while removing the linear skip also produces large errors. These comparisons suggest that the gain depends on how the solver combines local contributions as well as on the information it receives. Separate encoders outperform direct concatenation on all three equations. Removing the parameter encoder raises errors at the simultaneous extrapolation target and produces much larger discrepancies elsewhere on the grid (Table~\ref{tab:param-twobody-joint}).

\textbf{Gradient and solution errors.} Reusing one draw avoids a second residual evaluation and gives the highest throughput at a fixed derivative budget (Table~\ref{tab:new-grad}). The independent product has the smallest estimated gradient bias at the common Poisson checkpoint, although its advantage over the shared square is small relative to the reported variability. The shared square achieves the lowest final solution error. These rankings measure different properties: Theorem~\ref{thm:double_sampling} concerns the expected gradient at fixed weights, whereas final accuracy depends on the training trajectory.

\textbf{State dependence.} Could concentration at large $d$ make the state unnecessary for accurate prediction? In Table~\ref{tab:new-conc}, predictors that depend only on the dimension, parameters or time have relative errors close to one, comparable to predicting zero. Equation~\eqref{eq:di-hdcd-2m} explains why: while $\bar x$ concentrates near zero, the phase depends on $\sqrt d\,\bar x$, which retains unit variance. Supplying the first two moments together with the conditions makes this argument recoverable, but the fitted moment model still gives large errors. The pooling ablation in Fig.~\ref{fig:di_hdcd_2m_scaling}a shows the rescaling benefit.

\begin{table}[pos=!htbp]
\centering
\caption{Two-body ablations under simultaneous extrapolation at $(d,\mu)=(1024,1.70)$ across input, encoder, pooling and readout.}\label{tab:new-abl}
\PTableStyle
\setlength{\tabcolsep}{2pt}
\begin{tabular*}{\linewidth}{@{\extracolsep{\fill}}lcccc@{}}
\PTableRule
\PTHead \textbf{Component} & \PTHead \textbf{Variant} & \PTHead \textbf{Poisson} & \PTHead \textbf{Allen--Cahn} & \PTHead \textbf{Sine--Gordon}\\
\midrule
\multirow{2}{*}{Input} & DeepSets without $c_i$ & 1.0117 & 1.0126 & 1.0107\\
 & P$^3$INNs without $c_i$ & 7.5096 & 6.3957 & 8.1708\\
\midrule
\multirow{4}{*}{Encoder} & Direct concatenation & 0.1833 & 0.1664 & 0.1829\\
 & No explicit $d$ & 0.0342 & 0.0345 & 0.0406\\
 & Unscaled $d$ & 0.0320 & 0.0335 & 0.0386\\
 & No parameter encoder & 0.0103 & 0.0124 & 0.0111\\
\midrule
\multirow{3}{*}{DeepSets pooling} & Mean & 0.9366 & 0.9518 & 0.9282\\
 & Sum & 0.8778 & 0.9130 & 0.8948\\
 & Scaled sum & 0.7025 & 0.6933 & 0.7026\\
\midrule
\multirow{1}{*}{Readout} & No linear skip & 0.7867 & 0.7851 & 0.7966\\
\midrule
Full model & P$^3$INNs & \textbf{0.0052} & \textbf{0.0054} & \textbf{0.0060}\\
\PTableRule
\end{tabular*}
\end{table}

\begin{table}[pos=!htbp]
\centering
\caption{Poisson residual sampling at equal derivative cost, comparing gradient estimates at a common checkpoint with full AD.}\label{tab:new-grad}
\PTableStyle
\setlength{\tabcolsep}{2pt}
\begin{tabular*}{\linewidth}{@{\extracolsep{\fill}}lccccc@{}}
\PTableRule
\PTHead \textbf{Estimator} & \PTHead \textbf{Draws} & \PTHead \textbf{Speed (it/s)} & \PTHead \textbf{Peak (MiB)} & \PTHead \textbf{Gradient bias} & \PTHead \textbf{Total error}\\
\midrule
Independent product & $8+8$ & 42.8 & 182.9 & $\mathbf{0.0232\pm0.0232}$& 0.0422\\
Shared square & $16$ & \textbf{84.5}& \textbf{170.8}& $0.0263\pm0.0214$ & \textbf{0.0284}\\
Mean of two squares & $8+8$ & 59.0 & 183.6 & $0.0568\pm0.0231$ & 0.0346\\
\PTableRule
\end{tabular*}

\end{table}

\begin{table}[pos=!htbp]
\centering
\caption{Convection--diffusion errors with restricted inputs, testing whether low-order moments explain transfer on the original grid.}\label{tab:new-conc}
\PTableStyle
\setlength{\tabcolsep}{2pt}
\begin{tabular*}{\linewidth}{@{\extracolsep{\fill}}lcccc@{}}
\PTableRule
\PTHead \textbf{Input} & \PTHead \textbf{In-range} & \PTHead \textbf{Parameter} & \PTHead \textbf{Dimension} & \PTHead \textbf{Both}\\
\midrule
Constant & 1.0004 & 1.0001 & 1.0004 & 1.0003\\
$d$ only & 1.0001 & 1.0000 & 1.0001 & 1.0001\\
$(\beta,\nu,t)$ & 1.0000 & 1.0003 & 1.0000 & 1.0006\\
$(d,\beta,\nu,t)$ & 1.0001 & 1.0001 & 1.0002 & 1.0002\\
Conditions and two moments & 1.0606 & 1.1174 & 1.0028 & 1.0591\\
P$^3$INNs (full) & \textbf{0.0014} & \textbf{0.0416} & \textbf{0.0046} & \textbf{0.0435}\\
\PTableRule
\end{tabular*}

\end{table}

\textbf{Zero-shot generalization.} The fixed-width Poisson networks in Table~\ref{tab:new-native} yield small errors at both parameter values. For a given state, their predictions are identical across the two values, showing that low error here is compatible with a parameter-independent prediction. Changing $d$ has a different consequence: the input no longer fits the first layer, so no error can be evaluated. The successful fits in Table~\ref{tab:fixed-poisson} show that this restriction is specific to the chosen network.

The specialized solvers meet the spatial tolerance on their respective equations (Table~\ref{tab:new-special}). Under the same single-equation training budget, P$^3$INNs achieve lower error with less peak memory on all four tasks. This advantage is already present when the solvers are fitted separately. Table~\ref{tab:new-mean} addresses the additional question of whether a single fit remains accurate as the dimension and parameters change.

\begin{table}[pos=!htbp]
\centering
\caption{Zero-shot Poisson predictions from a model trained at $(100,1.00)$, where dashes denote incompatible input width.}\label{tab:new-native}
\PTableStyle
\setlength{\tabcolsep}{2pt}
\begin{tabular*}{\linewidth}{@{\extracolsep{\fill}}lcccc@{}}
\PTableRule
\PTHead \textbf{Method} & \PTHead \textbf{Source} & \PTHead \textbf{Parameter} & \PTHead \textbf{Dimension} & \PTHead \textbf{Both}\\
\midrule
PINNs & 0.0261 & 0.0374 & --- & ---\\
HTE & 0.0053 & 0.0171 & --- & ---\\
SDGD & 0.0052 & 0.0170 & --- & ---\\
STDE & 0.0051 & 0.0169 & --- & ---\\
P$^3$INNs & \textbf{0.0028} & \textbf{0.0166} & \textbf{0.0163} & \textbf{0.0179}\\
\PTableRule
\end{tabular*}
\end{table}

\begin{table}[pos=!htbp]
\centering
\caption{Specialized solvers and matched P$^3$INNs on diffusion, symmetric HJB and two- and three-body PDEs .}\label{tab:new-special}
\PTableStyle
\setlength{\tabcolsep}{2pt}
\begin{tabular*}{\linewidth}{@{\extracolsep{\fill}}lccccc@{}}
\PTableRule
\PTHead \textbf{Method} & \PTHead \textbf{Equation} & \PTHead \textbf{Speed (it/s)} & \PTHead \textbf{Peak (MiB)} & \PTHead \textbf{Error} & \PTHead \textbf{Spatial upper}\\
\midrule
SPINN & Diffusion & 32.5 & 25.2 & 0.0714 & 0.0878\\
DeepSets-Derivative & Symmetric HJB & 12.8 & 319.8 & 0.0249 & 0.0458\\
Shared CNN & Two-body & \textbf{18.7} & 370.4 & 0.0246 & 0.0275\\
Hypergraph network & Three-body & 14.5 & 309.8 & 0.0521 & 0.0955\\
\midrule
\multirow{4}{*}{P$^3$INNs} & Diffusion & \textbf{87.5} & \textbf{22.8} & \textbf{0.0077} & \textbf{0.0105}\\
 & Symmetric HJB & \textbf{27.6} & \textbf{44.9} & \textbf{0.0073} & \textbf{0.0106}\\
 & Two-body & 17.0 & \textbf{107.0} & \textbf{0.0055} & \textbf{0.0065}\\
 & Three-body & \textbf{25.7} & \textbf{139.8} & \textbf{0.0053} & \textbf{0.0069}\\
\PTableRule
\end{tabular*}

\end{table}

\textbf{Fine-tuning.}
Table~\ref{tab:parameter-adaptation} isolates parameter generalization by fixing $d=100$ during training and evaluation. The comparison uses five seeds (371--375), the same training range $\beta\in[1,5]$ and matched evaluation points. We distinguish direct predictions from solutions obtained after 100 target updates. The latter include latent adaptation (MAD-L~\citep{NEURIPS2022_94855277}), latent and weight adaptation (MAD-LM~\citep{NEURIPS2022_94855277}), and singular-value updates (SVD-PINNs~\citep{gao2022svd}).

\begin{table}[pos=!htbp]
\centering
\caption{Gaussian-ridge convection at $d=100$: mean relative $L_2$ error over five runs (bold marks the best in each update block).}
\label{tab:parameter-adaptation}
\PTableStyle
\begin{tabular*}{\linewidth}{@{\extracolsep{\fill}}llccc@{}}
\PTableRule
\PTHead \textbf{Method} & \PTHead \textbf{Target update} & \PTHead \textbf{Steps} & \PTHead $\beta=3$ \textbf{(in range)} & \PTHead $\beta=8$ \textbf{(unseen)}\\
\midrule
HyperPINN & None & 0 & 0.0140 & 0.6384\\
Hyper-LR-PINNs & None & 0 & 0.0136 & 0.4464\\
P$^2$INNs & None & 0 & 0.0087 & 0.2974\\
P$^3$INNs & None & 0 & \textbf{0.0021} & \textbf{0.0470}\\
\midrule
Hyper-LR-PINNs & Low-rank factors & 100 & 0.0140 & 0.1408\\
MAD-L & Latent vector & 100 & 0.0120 & 0.5645\\
MAD-LM & Latent vector and weights & 100 & 0.0432 & 0.1488\\
SVD-PINNs & Singular values & 100 & 0.4461 & 1.0429\\
P$^2$INNs + SVD & Singular values & 100 & 0.0087 & 0.3223\\
P$^3$INNs + SVD & Singular values & 100 & \textbf{0.0019} & \textbf{0.0153}\\
\PTableRule
\end{tabular*}
\end{table}

Table~\ref{tab:variable-adaptation} extends the comparison to unseen dimensions. The Set variants adapt the baselines to variable-size inputs. Comparing the two single-factor tests with simultaneous extrapolation shows how a change in dimension affects parameter generalization before and after fine-tuning.

\begin{table}[pos=!htbp]
\centering
\caption{Mean relative $L_2$ errors over five runs for Gaussian-ridge convection at unseen values of $d$, $\beta$ or both (bold marks the best in each update block).}
\label{tab:variable-adaptation}
\PTableStyle
\begin{tabular*}{\linewidth}{@{\extracolsep{\fill}}llccc@{}}
\PTableRule
\PTHead \textbf{Method} & \PTHead \textbf{Updates} &
\PTHead \shortstack{Parameter\\$(100,8)$} &
\PTHead \shortstack{Dimension\\$(1{,}024,3)$} &
\PTHead \shortstack{Both\\$(1{,}024,8)$}\\
\midrule
Set-HyperPINN & 0 & 0.7419 & 0.4794 & 0.8019\\
Set-Hyper-LR-PINNs & 0 & 0.7472 & 0.4832 & 0.7430\\
Set-P$^2$INNs & 0 & 0.7848 & 0.5111 & 0.8422\\
P$^3$INNs & 0 & \textbf{0.0455} & \textbf{0.0049} & \textbf{0.0463}\\
\midrule
Set-MAD-L & 100 & 0.8594 & 0.4317 & 0.9257\\
Set-MAD-LM & 100 & 0.1046 & 0.1155 & 0.1607\\
Set-SVD-PINNs & 100 & 1.1448 & 0.4233 & 0.8687\\
Set-P$^2$INNs + SVD & 100 & 0.3407 & 0.4677 & 0.8923\\
P$^3$INNs + SVD & 100 & \textbf{0.0126} & \textbf{0.0046} & \textbf{0.0134}\\
\PTableRule
\end{tabular*}
\end{table}

\begin{figure}[pos=!htbp,abovecap=2pt]
\centering
\includegraphics[width=0.96\linewidth]{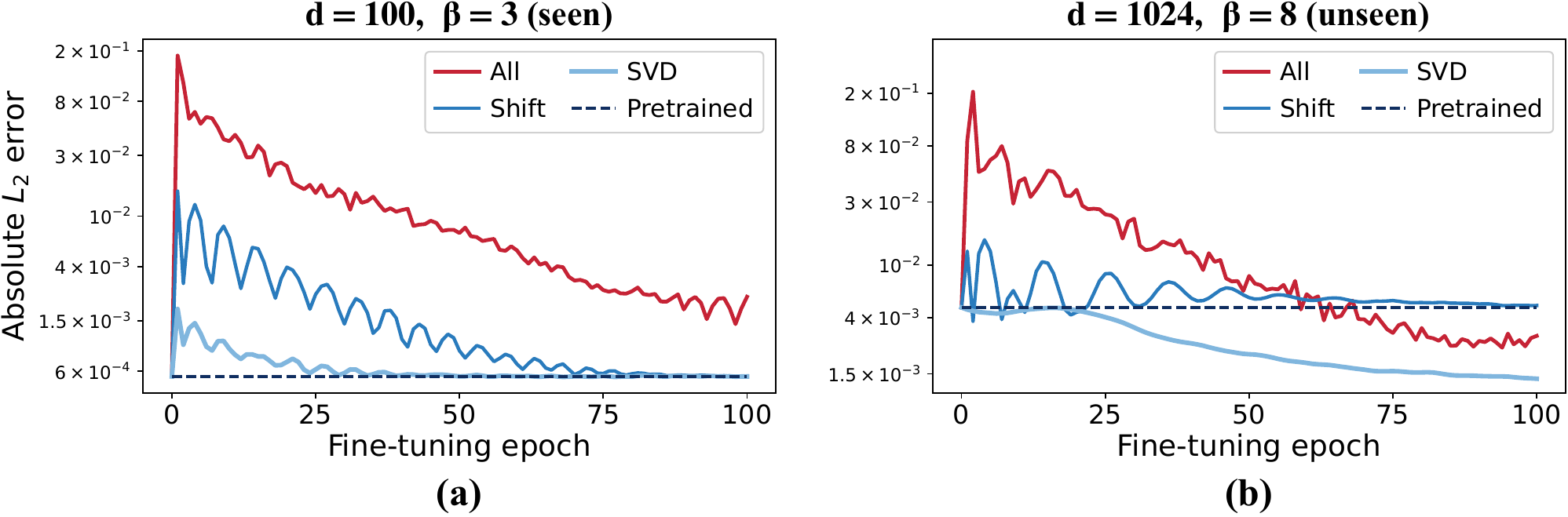}
\caption{Fine-tuning absolute $L_2$ error curves for Gaussian-ridge convection at (a) seen $(100,3)$ and (b) unseen $(1{,}024,8)$.}
\label{fig:p3inn-modulation}
\end{figure}

We compare the adaptation methods in Section~\ref{sec:target-adaptation} on Gaussian-ridge convection. Since $\beta$ affects the evolution but leaves the initial profile unchanged, we replace $h_\mu$ in Fig.~\ref{fig:decoder-svd} with $t h_\mu$ to enforce independence from $\beta$ at $t=0$. We pretrain five networks with seeds 371--375 on $d\in\{4,8,16,32,64,100\}$ and $\beta\in[1,5]$. Figure~\ref{fig:p3inn-modulation} tracks absolute error over 100 updates. At $d=100$ and $\beta=3$, the pretrained model already resolves the ridge. Both \textit{Shift} and \textit{SVD} preserve this accuracy, whereas updating all weights increases the error and its variability across runs.

When both the dimension and the transport speed exceed the training ranges, \textit{SVD} improves on the frozen prediction more consistently than \textit{Shift}. A bias shift changes the activation offsets but leaves the decoder matrices fixed. Updating their singular values rescales the learned directions while preserving the bases. The mean relative $L_2$ error falls from $0.0463$ to $0.0134$. Even the worst \textit{SVD} run improves on the mean error of both \textit{All} and \textit{Shift}.

\begin{figure}[pos=!htbp,abovecap=2pt]
\centering
\includegraphics[width=\linewidth]{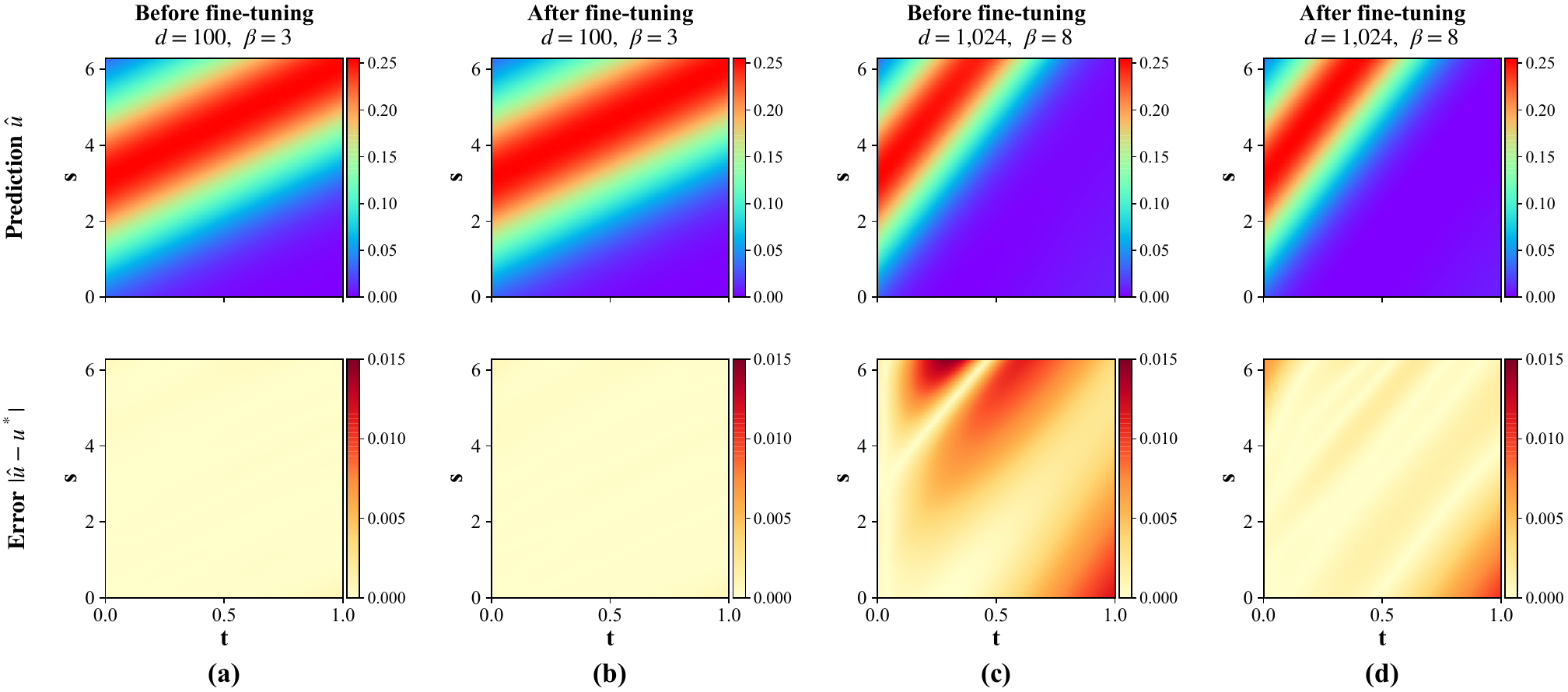}
\caption{Gaussian-ridge convection from Fig.~\ref{fig:p3inn-modulation} (seed~371) before and after SVD fine-tuning (top: predicted field $\hat{u}$; bottom: pointwise error $|\hat{u}-u^*|$): (a,b) seen $(d,\beta)=(100,3)$ and (c,d) unseen $(1{,}024,8)$ along $s=d^{-1/2}\sum_i x_i\in[0,2\pi]$.}
\label{fig:p3inn-finetuning-fields}
\end{figure}

Figure~\ref{fig:p3inn-finetuning-fields} shows where the improvement occurs for seed 371 along the collective slice $s=d^{-1/2}\sum_i x_i\in[0,2\pi]$. SVD leaves the in-range field nearly unchanged. At the extrapolation target it removes the undershoot behind the ridge, reducing the slice error from $0.0479$ to $0.0200$. The error on random states also falls from $0.0456$ to $0.0132$, indicating that the improvement extends beyond the plotted slice.

\section{Conclusions}
\label{sec:conclusion}

We introduced P$^3$INNs to solve families of partial differential equations in which both the state dimension and the physical parameters vary. A family has its own network, trained across dimensions and parameter values. For systems with local interactions, the encoder processes neighboring components together before pooling. All groups contribute to the prediction, even when the network differentiates with respect to only a subset of components. Under the stated sampling conditions, independent residual estimates yield an unbiased gradient of the residual loss.
The distinction between separate and simultaneous extrapolation depends on the interaction law. In the two-body equations, a given parameter change produced similar increases in error at the largest training dimension and at a much larger unseen dimension. In the periodic pair equation, the error grew with dimension at an unseen parameter but remained nearly constant at a familiar one.

In the convection--diffusion benchmark, the state dimension increases while the solution depends on a single collective variable. The stability estimate applies to the periodic elliptic problem, whereas the evidence for generalization in nonlinear evolution equations is empirical. Natural extensions include testing P$^3$INNs on problems in which solution complexity grows with dimension and extending the stability analysis to nonlinear evolution equations. Future work will also examine adaptive collocation~\citep{wu2023comprehensive} across dimensions and parameter values and compare the total cost of shared and separate models at matched accuracy as the number of target problems grows.

\printcredits

\section*{Declaration of competing interest}
The authors declare that they have no known competing financial interests or personal relationships that could have appeared to influence the work reported in this paper.

\section*{Acknowledgment}
The authors express their sincere thanks to the Exploration Foundation of the Key Laboratory of CNC Equipment Reliability, Ministry of Education and the National Key Laboratory of Automotive Chassis Integration and Bionics, School of Mechanical and Aerospace Engineering, Jilin University.

\section*{Funding}
This work was supported by the National Natural Science Foundation of China [grant number 12572138]. The funder had no role in study design, data collection and analysis, decision to publish, or preparation of this article.

\section*{Data availability}
All benchmark specifications, trained checkpoints, and evaluation logs supporting the findings of this study are available from the corresponding author upon reasonable request and will be made publicly available upon publication.

\section*{Code availability}
The P$^3$INN implementation, training scripts, and independent evaluation utilities will be released at \url{https://github.com/liangzhangyong/P3INN} upon publication.

\bibliographystyle{cas-model2-names}
\bibliography{p3inn_references}

\FloatBarrier
\section*{Appendix B. Extended benchmark results}
\makeatletter
\setlength{\@fptop}{0pt}
\setlength{\@fpsep}{10pt}
\makeatother
\renewcommand{\PTableStyle}{\normalsize\setlength{\tabcolsep}{2pt}\renewcommand{\arraystretch}{0.92}\setlength{\aboverulesep}{1pt}\setlength{\belowrulesep}{1pt}}
\label{sec:original-benchmarks}
This appendix groups the benchmark results by method and evaluation setting. Tables~\ref{tab:design-b1}--\ref{tab:design-b3} cover simultaneous transfer, computational cost and uncertainty. The remaining comparisons examine the architecture, derivative sampling and the performance of fixed-width or equation-specific solvers. Unless otherwise stated, errors are relative RMS ratios.
\setcounter{table}{0}
\renewcommand{\thetable}{B\arabic{table}}
\renewcommand{\theHtable}{design.\arabic{table}}
The four settings in Table~\ref{tab:joint-method-grid} isolate dimension and parameter effects. Tables~\ref{tab:new-mean} and~\ref{tab:new-sd} give means and standard deviations. Table~\ref{tab:design-b1} crosses $d\in\{100,1024\}$ with $\mu_1=\mu_2\in\{1.00,1.70\}$. Methods share ordered pairs, $c_i$, dimension and parameters, with five fits per equation. For Table~\ref{tab:design-b2}, we time synchronized updates on a model copy after warm-up, holding hardware, batch size, precision and derivative draws fixed. Bold compares models with mean error below $0.1$.
\begin{table}[pos=!htbp]\centering
\caption{Two-body errors under separate and simultaneous extrapolation.}\label{tab:design-b1}
\PTableStyle
\begin{tabular*}{\linewidth}{@{\extracolsep{\fill}}lccccc@{}}
\toprule
\PTHead Method & \PTHead Equation & \PTHead In-range & \PTHead Parameter & \PTHead Dimension & \PTHead Both\\\midrule
\multirow{3}{*}{DeepSets-Pair-C-$d$} & Poisson & 0.5994 & 0.5993 & 0.9343 & 0.9366\\
 & Allen--Cahn & 0.6318 & 0.6330 & 0.9501 & 0.9518\\
 & Sine--Gordon & 0.5646 & 0.5646 & 0.9256 & 0.9282\\
\midrule
\multirow{3}{*}{MPNN-PINN} & Poisson & 0.4687 & 0.4728 & 0.7830 & 0.7880\\
 & Allen--Cahn & 0.4897 & 0.4948 & 0.7963 & 0.8025\\
 & Sine--Gordon & 0.4631 & 0.4653 & 0.7760 & 0.7794\\
\midrule
\multirow{3}{*}{Set Transformer-PINN} & Poisson & 0.6248 & 0.6242 & 0.8931 & 0.8934\\
 & Allen--Cahn & 0.6827 & 0.6819 & 0.9155 & 0.9157\\
 & Sine--Gordon & 0.5701 & 0.5693 & 0.8667 & 0.8671\\
\midrule
\multirow{3}{*}{Set-P$^2$INN{}} & Poisson & 0.1049 & 0.1012 & 0.5917 & 0.5924\\
 & Allen--Cahn & 0.1030 & 0.1128 & 0.5828 & 0.5852\\
 & Sine--Gordon & 0.1031 & 0.0996 & 0.5912 & 0.5920\\
\midrule
\multirow{3}{*}{P$^2$INN{}-Pad-Mask-$d$} & Poisson & 0.0517 & 0.0457 & 0.5818 & 0.5807\\
 & Allen--Cahn & 0.0261 & 0.0424 & 0.5601 & 0.5587\\
 & Sine--Gordon & 0.0644 & 0.0554 & 0.5876 & 0.5867\\
\midrule
\multirow{3}{*}{Set-HyperPINN} & Poisson & 0.0616 & 0.1004 & 0.4964 & 0.5045\\
 & Allen--Cahn & 0.0683 & 0.1173 & 0.4852 & 0.5045\\
 & Sine--Gordon & 0.0626 & 0.1039 & 0.5147 & 0.5274\\
\midrule
\multirow{3}{*}{P$^3$INN{}--3E} & Poisson & \textbf{0.0021} & \textbf{0.0062} & \textbf{0.0028} & \textbf{0.0052}\\
 & Allen--Cahn & \textbf{0.0014} & \textbf{0.0057} & \textbf{0.0015} & \textbf{0.0054}\\
 & Sine--Gordon & \textbf{0.0020} & \textbf{0.0066} & \textbf{0.0023} & \textbf{0.0060}\\
\bottomrule\end{tabular*}
\end{table}

\textbf{Cost and uncertainty.} Tables~\ref{tab:new-cost} and~\ref{tab:new-bounds} report computational cost and worst-case errors. The design separates the cost of a training step from inference with frozen weights.
\begin{table}[pos=!htbp]\centering
\caption{Training cost and simultaneous extrapolation at $\mu=1.70$ (Poisson).}\label{tab:design-b2}
\PTableStyle
\begin{tabular*}{\linewidth}{@{\extracolsep{\fill}}lccccc@{}}
\toprule
\PTHead Method & \PTHead Metric & \PTHead $100$ D & \PTHead $256$ D & \PTHead $512$ D & \PTHead $1024$ D\\\midrule
\multirow{3}{*}{DeepSets-Pair-C-$d$} & Speed (it/s) & 11.7 & 5.2 & 2.9 & 1.5\\
 & Peak (MiB) & 489.7 & 1212.7 & 2390.9 & 4761.7\\
 & Error $\pm$ s.d. & $0.5993\pm0.0591$ & $0.8298\pm0.0367$ & $0.9205\pm0.0146$ & $0.9366\pm0.0137$\\
\midrule
\multirow{3}{*}{MPNN-PINN} & Speed (it/s) & 5.4 & 2.6 & 1.4 & 0.7\\
 & Peak (MiB) & 796.3 & 1983.9 & 3937.0 & 7850.6\\
 & Error $\pm$ s.d. & $0.4728\pm0.0335$ & $0.5207\pm0.0412$ & $0.8347\pm0.0118$ & $0.7880\pm0.0179$\\
\midrule
\multirow{3}{*}{Set Transformer-PINN} & Speed (it/s) & 2.5 & 1.2 & 0.7 & 0.3\\
 & Peak (MiB) & 809.3 & 2002.3 & 3888.6 & 7728.8\\
 & Error $\pm$ s.d. & $0.6242\pm0.0705$ & $0.7166\pm0.0660$ & $0.8998\pm0.0221$ & $0.8934\pm0.0268$\\
\midrule
\multirow{3}{*}{Set-P$^2$INN{}} & Speed (it/s) & 16.8 & 9.2 & 5.2 & 2.8\\
 & Peak (MiB) & 333.0 & 805.8 & 1577.6 & 3131.3\\
 & Error $\pm$ s.d. & $0.1012\pm0.0081$ & $0.0857\pm0.0065$ & $0.6934\pm0.0044$ & $0.5924\pm0.0055$\\
\midrule
\multirow{3}{*}{P$^2$INN{}-Pad-Mask-$d$} & Speed (it/s) & 22.7 & 23.0 & 23.7 & 25.1\\
 & Peak (MiB) & 59.3 & 59.9 & 61.0 & 63.1\\
 & Error $\pm$ s.d. & $0.0457\pm0.0111$ & $0.0451\pm0.0082$ & $0.6852\pm0.0036$ & $0.5807\pm0.0044$\\
\midrule
\multirow{3}{*}{Set-HyperPINN} & Speed (it/s) & 43.1 & 40.2 & 38.2 & 26.2\\
 & Peak (MiB) & 142.1 & 331.6 & 617.2 & 1218.3\\
 & Error $\pm$ s.d. & $0.1004\pm0.0252$ & $0.0775\pm0.0237$ & $0.6411\pm0.0257$ & $0.5045\pm0.0406$\\
\midrule
\multirow{3}{*}{P$^3$INN{}--3E} & Speed (it/s) & \textbf{54.6} & \textbf{45.8} & \textbf{34.7} & \textbf{23.8}\\
 & Peak (MiB) & \textbf{49.5} & \textbf{49.5} & \textbf{49.6} & \textbf{49.7}\\
 & Error $\pm$ s.d. & $\mathbf{0.0062\pm0.0044}$ & $\mathbf{0.0057\pm0.0046}$ & $\mathbf{0.0054\pm0.0047}$ & $\mathbf{0.0052\pm0.0047}$\\
\bottomrule\end{tabular*}
\end{table}

\begin{table}[pos=!htbp]\centering
\caption{Worst errors over the 55 tasks per equation (Poisson panel).}\label{tab:design-b3}
\PTableStyle
\begin{tabular*}{\linewidth}{@{\extracolsep{\fill}}lcccc@{}}
\toprule
\PTHead Method & \PTHead Raw max & \PTHead Spatial max & \PTHead Max $U_t$ & \PTHead Tasks below $0.1$ / 55\\\midrule
DeepSets-Pair-C-$d$ & 0.9538 & 0.9538 & 0.9536 & 1/55\\
MPNN-PINN & 0.8462 & 0.8463 & 0.8493 & 2/55\\
Set Transformer-PINN & 0.9331 & 0.9331 & 0.9275 & 1/55\\
Set-P$^2$INN{} & 0.6988 & 0.6989 & 0.6989 & 10/55\\
P$^2$INN{}-Pad-Mask-$d$ & 0.6909 & 0.6910 & 0.6910 & 19/55\\
Set-HyperPINN & 0.7890 & 0.8136 & 0.7900 & 8/55\\
P$^3$INN{}--3E & \textbf{0.0438} & \textbf{0.0483} & \textbf{0.0443} & \textbf{55/55}\\
\bottomrule\end{tabular*}
\par\smallskip\raggedright\footnotesize All five errors, their spatial bounds and the upper limit for the mean must be finite and below $0.1$.
\end{table}

\textbf{Controlled ablations.} Tables~\ref{tab:new-abl}--\ref{tab:new-conc} report the input, gradient and concentration controls. The four columns in Table~\ref{tab:design-b4} follow the Poisson settings in Table~\ref{tab:design-b1}.
\begin{table}[pos=!htbp]\centering
\caption{Architecture and input information (Poisson panel).}\label{tab:design-b4}
\PTableStyle
\begin{tabular*}{\linewidth}{@{\extracolsep{\fill}}lccccc@{}}
\toprule
\PTHead Model & \PTHead Change & \PTHead In-range & \PTHead Parameter & \PTHead Dimension & \PTHead Both\\\midrule
DeepSets & Pair, no $c_i$ & 1.0275 & 1.0269 & 1.0119 & 1.0117\\
DeepSets & Pair with $c_i$ & 0.5994 & 0.5993 & 0.9343 & 0.9366\\
P$^3$INNs & Mask $c_i$ & 0.3018 & 0.3175 & 7.4293 & 7.5096\\
P$^3$INNs & Full & \textbf{0.0021} & \textbf{0.0062} & \textbf{0.0028} & \textbf{0.0052}\\
\midrule
P$^3$INNs & Concatenate $d,\mu$ & 0.0185 & 0.1805 & 0.0220 & 0.1833\\
P$^3$INNs & Omit explicit $d$ & 0.0050 & 0.0287 & 0.0064 & 0.0342\\
P$^3$INNs & Raw $d$ encoding & 0.0053 & 0.0275 & 0.0052 & 0.0320\\
P$^3$INNs & No parameter encoder & 0.0061 & 0.0146 & 0.0089 & 0.0103\\
P$^3$INNs & No linear skip & 0.4420 & 0.4421 & 0.7824 & 0.7867\\
\midrule
DeepSets & Mean & 0.5994 & 0.5993 & 0.9343 & 0.9366\\
DeepSets & Sum & 0.3423 & 0.3414 & 0.8777 & 0.8778\\
DeepSets & Scaled sum & 0.3157 & 0.3156 & 0.7019 & 0.7025\\
\bottomrule\end{tabular*}
\par\smallskip\raggedright\footnotesize Masking affects only the input $c_i$; scaled pooling multiplies the pair sum by $(d-1)^{-1/2}$.
\end{table}

\begin{table}[pos=!htbp]\centering
\caption{Residual sampling at equal derivative cost. Bias uses the full gradient at a shared checkpoint ($M=2{,}048$).}\label{tab:design-b5}
\PTableStyle
\begin{tabular*}{\linewidth}{@{\extracolsep{\fill}}lccccc@{}}
\toprule
\PTHead Estimator & \PTHead Draws & \PTHead Speed (it/s) & \PTHead Peak (MiB) & \PTHead Gradient bias & \PTHead Total error\\\midrule
Independent product & $8+8$ & 42.8 & 182.9 & $\mathbf{0.0232\pm0.0232}$ & 0.0422\\
Shared square & $16$ & \textbf{84.5} & \textbf{170.8} & $0.0263\pm0.0214$ & \textbf{0.0284}\\
Mean of two squares & $8+8$ & 59.0 & 183.6 & $0.0568\pm0.0231$ & 0.0346\\
\bottomrule\end{tabular*}
\end{table}

\begin{table}[pos=!htbp]\centering
\caption{Convection--diffusion concentration controls on the original grid with the same error denominator.}\label{tab:design-b6}
\PTableStyle
\begin{tabular*}{\linewidth}{@{\extracolsep{\fill}}lcccc@{}}
\toprule
\PTHead Input & \PTHead In-range & \PTHead Parameter & \PTHead Dimension & \PTHead Both\\\midrule
Constant & 1.0004 & 1.0001 & 1.0004 & 1.0003\\
$d$ only & 1.0001 & 1.0000 & 1.0001 & 1.0001\\
$(\beta,\nu,t)$ & 1.0000 & 1.0003 & 1.0000 & 1.0006\\
$(d,\beta,\nu,t)$ & 1.0001 & 1.0001 & 1.0002 & 1.0002\\
Conditions + first two component moments & 1.0606 & 1.1174 & 1.0028 & 1.0591\\
P$^3$INNs{} (full) & \textbf{0.0014} & \textbf{0.0416} & \textbf{0.0046} & \textbf{0.0435}\\
\bottomrule\end{tabular*}
\end{table}

\textbf{Fixed-width networks and specialized solvers.} Tables~\ref{tab:new-native} and~\ref{tab:new-special} compare direct transfer and specialized solvers.
\begin{table}[pos=!htbp]\centering
\caption{Direct transfer from $(100,1.00)$ without retraining or resizing. Parameter changes affect only the reference; dashes indicate incompatible input widths.}\label{tab:design-b7}
\PTableStyle
\begin{tabular*}{\linewidth}{@{\extracolsep{\fill}}lccccc@{}}
\toprule
\PTHead Neural PDE solver & \PTHead Source & \PTHead New parameter & \PTHead New dimension & \PTHead Both & \PTHead Trained on both\\\midrule
PINNs & 0.0261 & 0.0374 & --- & --- & ---\\
HTE & 0.0053 & 0.0171 & --- & --- & ---\\
SDGD & 0.0052 & 0.0170 & --- & --- & ---\\
STDE & 0.0051 & 0.0169 & --- & --- & ---\\
P$^3$INN{}--3E & \textbf{0.0028} & \textbf{0.0166} & \textbf{0.0163} & \textbf{0.0179} & \textbf{0.0052}\\
\bottomrule\end{tabular*}
\par\medskip
\begin{minipage}{\linewidth}
\par\noindent\textbf{B8. Fixed-dimension retraining.} Table~\ref{tab:fixed-poisson} reports the separate fits at $d=9$, $150$, $256$ and $512$ alongside the shared model. Unlike direct transfer in Table B7, a fixed-width network is trained at its target dimension.
\end{minipage}
\end{table}
\stepcounter{table}

\begin{table}[pos=!htbp]\centering
\caption{Equation-specific solvers and matched P$^3$INNs. Bold indicates the better value per equation.}\label{tab:design-b9}
\PTableStyle
\begin{tabular*}{\linewidth}{@{\extracolsep{\fill}}lccccc@{}}
\toprule
\PTHead Method & \PTHead Test & \PTHead Speed (it/s) & \PTHead Peak (MiB) & \PTHead Error & \PTHead Spatial upper\\\midrule
SPINN & Fixed-$d$ diffusion & 32.5 & 25.2 & 0.0714 & 0.0878\\
DeepSets-Derivative & Symmetric HJB & 12.8 & 319.8 & 0.0249 & 0.0458\\
Shared CNN & Two-body & \textbf{18.7} & 370.4 & 0.0246 & 0.0275\\
Hypergraph network & Three-body & 14.5 & 309.8 & 0.0521 & 0.0955\\\midrule
\multirow{4}{*}{P$^3$INNs} & Fixed-$d$ diffusion & \textbf{87.5} & \textbf{22.8} & \textbf{0.0077} & \textbf{0.0105}\\
 & Symmetric HJB & \textbf{27.6} & \textbf{44.9} & \textbf{0.0073} & \textbf{0.0106}\\
 & Two-body & 17.0 & \textbf{107.0} & \textbf{0.0055} & \textbf{0.0065}\\
 & Three-body & \textbf{25.7} & \textbf{139.8} & \textbf{0.0053} & \textbf{0.0069}\\
\bottomrule\end{tabular*}
\end{table}

\end{document}